\documentclass[letterpaper]{article} 
\pdfoutput=1
\usepackage{aaai2027}  
\usepackage[hyphens]{url}  
\usepackage{graphicx} 
\usepackage{natbib}  
\usepackage{algorithm}
\usepackage{algorithmic}

\usepackage{amsmath}
\usepackage{amssymb}
\usepackage{mathtools}
\usepackage{amsthm}

\usepackage{multirow}
\usepackage{tabularx}
\usepackage{makecell}
\usepackage{caption}
\usepackage[table]{xcolor}
\definecolor{Gray1}{gray}{0.9}

\newcommand{\figref}[1]{Fig.~\ref{#1}}
\newcommand{\tabref}[1]{Tab.~\ref{#1}}
\newcommand{\eqnref}[1]{Eq.~(\ref{#1})}
\newcommand{\secref}[1]{Sec.~\ref{#1}}

\newcommand{\Tabref}[1]{Table~\ref{#1}}
\newcommand{\Figref}[1]{Figure~\ref{#1}}
\newcommand{\ie}{\textit{i.e.}}

\usepackage{newfloat}
\usepackage{listings}
\DeclareCaptionStyle{ruled}{labelfont=normalfont,labelsep=colon,strut=off} 
\floatstyle{ruled}
\newfloat{listing}{tb}{lst}{}
\floatname{listing}{Listing}

\usepackage{booktabs}

\title{3D-GIFs: 3D Gaussian Infrared Fields for Multisensory Scene Reconstruction}
\author{
    Janghyun Kim\textsuperscript{\rm 1},
    Minseong Kweon\textsuperscript{\rm 2},
    Ukcheol Shin\textsuperscript{\rm 3}\footnotemark[1],
    Jinsun Park\textsuperscript{\rm 4}\footnote{Corresponding authors.}
}
\affiliations{
    \textsuperscript{\rm 1}Department of Information Convergence Engineering, Pusan National University\\
    \textsuperscript{\rm 2}Minnesota Robotics Institute (MnRI), University of Minnesota\\
    \textsuperscript{\rm 3}School of Energy Engineering and Institute for Energy AI, Korea Institute of Energy Technology\\
    \textsuperscript{\rm 4}School of Computer Science and Engineering, Pusan National University\\
    jangjoa41@pusan.ac.kr, kweon021@umn.edu, ushin@kentech.ac.kr, jspark@pusan.ac.kr
}

\begin{document}

\maketitle

\begin{abstract}
Joint RGB-thermal 3D reconstruction requires a shared representation that explains two physically distinct imaging processes.
However, existing multi-modal rendering methods do not jointly constrain spatial temperature interactions and their coupling to scene geometry, resulting in incoherent temperature fields and weak geometric cues.
We propose 3D-GIFs, an RGB-thermal 3D Gaussian Splatting framework built on two physics-inspired priors.
First, a voxel-based Fourier heat-conduction module aggregates thermal attributes into a structured voxel field and applies a fixed finite-difference operator, allowing neighboring regions to interact before rasterization and emulating real-world heat exchange.
Second, a depth-aware radiation prior, motivated by the Stefan-Boltzmann and inverse-square relations, couples thermal appearance with rendered depth.
This prior is enforced through an uncertainty-aware structural loss that improves supervision in textureless thermal regions.
Experiments on the ThermalGaussian and ThermoScenes benchmarks show that 3D-GIFs improves thermal reconstruction while preserving high-fidelity RGB rendering.
The project page is available at \url{https://janghyun41.github.io/3D-GIFs}.
\end{abstract}

\section{Introduction}
\label{sec:Introduction}

Neural Radiance Fields (NeRFs)~\cite{mildenhall2021nerf} and 3D Gaussian Splatting (3DGS)~\cite{kerbl20233d} have substantially advanced novel-view synthesis for visible-light scenes.
Recently, thermal scene reconstruction has attracted attention because RGB-based methods often struggle in low-light and degraded environments~\cite{lee2024crossformer, kim2024exploiting, shin2025bridging}.
NeRF-based~\cite{xu2024leveraging} and 3DGS-based~\cite{chen2024thermal3dgs, liu2025thermalgs, yang2025ntr} methods address thermal scene rendering, while multi-modal NeRFs~\cite{hassan2024thermonerf, lin2024thermalnerf} jointly reconstruct RGB and thermal modalities.
Nevertheless, representing both modalities in a unified 3D scene remains challenging because RGB appearance and thermal radiation arise from distinct imaging processes.

\begin{figure}
  \centering
  \includegraphics[width=\linewidth]{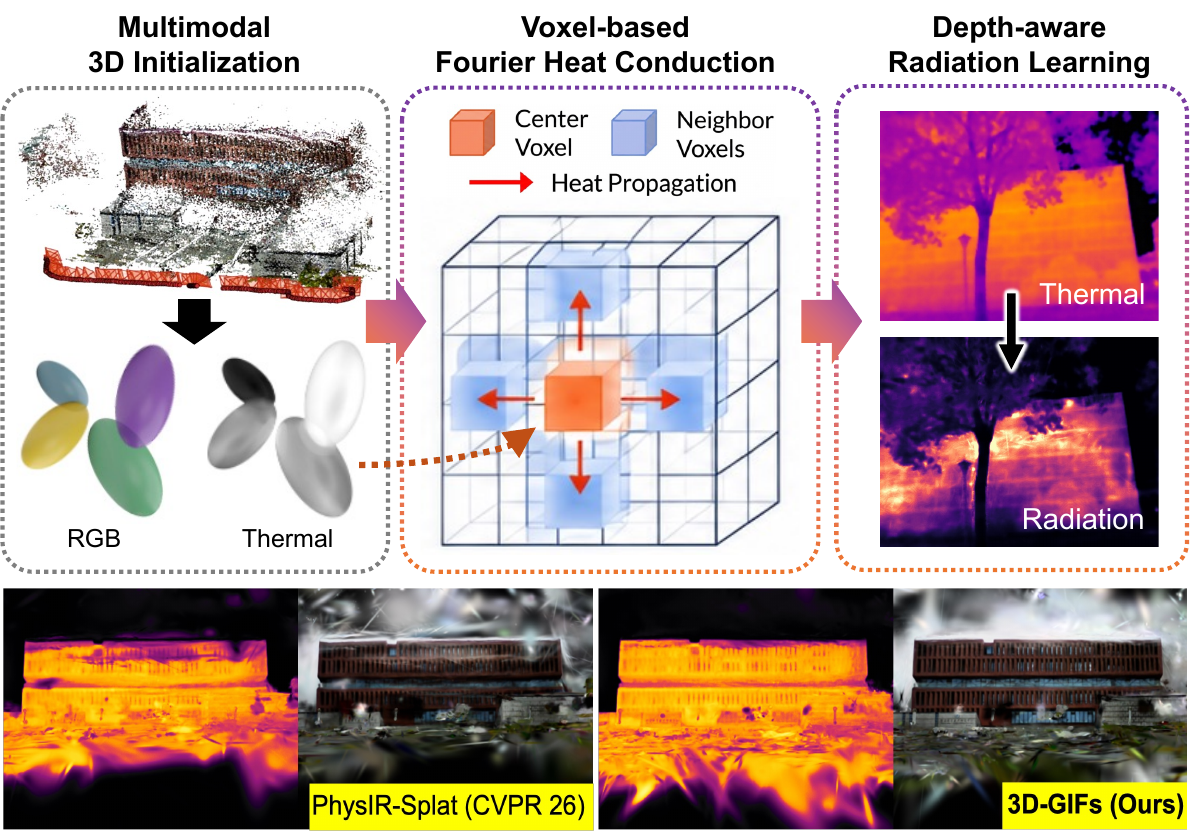}
  \caption{\textbf{Overview of our proposed architecture for RGB-Thermal 3DGS.} 
  }
  \label{fig:teaser}
\end{figure}

Recent 3DGS-based methods address RGB-thermal reconstruction differently.
ThermalGaussian~\cite{lu2024thermalgaussian} jointly optimizes RGB and thermal appearance through multi-modal Gaussian representations, but does not explicitly model spatial interactions among Gaussian thermal attributes.
Consequently, neighboring Gaussians belonging to the same thermal region may be optimized independently, producing discontinuous temperature distributions.
PhysIR-Splat~\cite{gao2026physir} incorporates radiative image formation by modeling thermal emission, environmental reflection, and atmospheric transmittance.
However, these approaches do not jointly constrain spatial heat propagation in the reconstructed 3D temperature field and the relationship between thermal structure and shared scene geometry. A unified formulation addressing both aspects remains underexplored.

We address these limitations through two complementary physics-motivated priors, as shown in \figref{fig:teaser}.
First, heat conduction requires interactions between neighboring thermal regions, whereas 3D Gaussians form an irregular and dynamically changing representation.
Direct Gaussian-neighborhood estimation is sensitive to varying density and connectivity during densification.
Therefore, we construct a voxel temperature field using opacity-weighted Gaussian attributes and apply a fixed six-neighbor finite-difference operator motivated by Fourier's law.
The resulting residual is propagated back to the Gaussians before thermal rasterization, enabling spatial interactions among Gaussian thermal attributes in the reconstructed 3D scene.
Second, thermal images often provide insufficient geometry cues in low-texture regions, while ground-truth depth is unavailable in common RGB-thermal datasets.
Thus, we exploit the physical dependence of emitted radiation on temperature and observation distance to connect thermal appearance with rendered depth.
Specifically, the Stefan-Boltzmann law models the dependence of emitted radiation on temperature~\cite{stefan1879uber}, while inverse-square attenuation introduces distance information~\cite{rendering2015physically}.
We combine them into a simplified depth-aware radiation signal and use it as a structural prior, rather than a radiometric image-formation model.
This prior couples the rendered thermal image with shared Gaussian depth, and an uncertainty term reduces the influence of locally unreliable depth regions.

Based on these ideas, we propose 3D-GIFs, a physics-inspired 3D Gaussian framework for joint RGB-thermal scene reconstruction.
The conduction prior regularizes thermal attributes in 3D before rasterization, whereas the radiation prior constrains thermal appearance using shared rendered geometry.
Multi-modal densification and per-modality edge-aware depth smoothness further stabilize the shared Gaussian representation.
The framework requires neither external depth supervision nor additional physical measurements.
Our contributions are summarized as follows:

\begin{itemize}
\item We propose \textbf{3D-GIFs}, a physics-inspired 3D Gaussian Splatting framework leveraging a voxel-based Fourier heat conduction prior for spatial optimization in multisensory scene reconstruction.
\item We introduce a depth-aware thermal radiation prior as a geometric constraint to mitigate limited geometric cues in low-texture thermal regions.
\item Experiments confirm superior reconstruction fidelity across RGB-thermal benchmarks, outperforming prior methods in both modalities.
\end{itemize}

\section{Related Work}
\label{sec:Related_work}

\subsection{Novel View Synthesis}
\label{subsec:Novel View Synthesis}
3D reconstruction is a fundamental task in computer graphics and computer vision.
Beyond classical Structure-from-Motion~\cite{schonberger2016structure} and Multi-View Stereo~\cite{schonberger2016pixelwise}, NeRFs~\cite{mildenhall2021nerf} advanced novel view synthesis through photorealistic view-dependent rendering.
More recently, 3D Gaussian Splatting (3DGS)~\cite{kerbl20233d} has provided an explicit representation for real-time rendering, enabling applications including 3D content generation~\cite{szymanowicz2024splatter}, mesh extraction~\cite{guedon2024sugar}, and SLAM~\cite{sun2024mm3dgs}.
Several methods further improve geometric fidelity using rendered depth or COLMAP geometry~\cite{chung2024depth, kerbl2024hierarchical}.

Although 3DGS naturally produces depth maps during rasterization, existing RGB-thermal extensions do not fully exploit this geometric information.
For instance, multi-modal methods~\cite{lu2024thermalgaussian, gu2025mmone, gao2026physir} jointly optimize RGB and thermal appearance over a shared Gaussian representation, but rendered depth is retained as an auxiliary output rather than used as an explicit geometry-aware constraint.
Moreover, thermal observations are primarily modeled through modality-specific appearance or radiative formation, without coupling their spatial structure to the shared geometry.
As a result, the Gaussian representation may remain weakly constrained in low-texture thermal regions, reducing cross-modal structural consistency.

In contrast, 3D-GIFs uses rendered depth to formulate a physics-motivated thermal structural prior and regularizes the shared depth map using both modalities.
This explicitly couples thermal appearance with scene geometry and promotes consistent reconstruction across both modalities.

\begin{figure*}
  \centering
  \includegraphics[width=\linewidth]{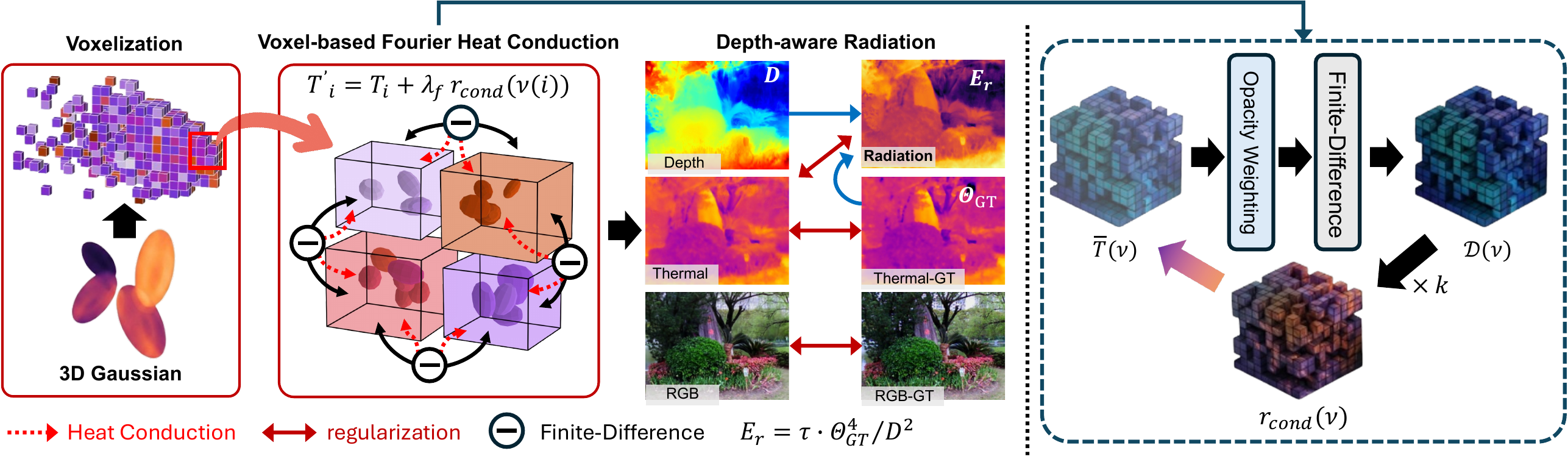}
    \caption{
    \textbf{Overall framework of 3D-GIFs.}
    3D-GIFs reconstructs RGB and thermal observations using shared Gaussian geometry and modality-specific rendering branches.
    The thermal attributes are regularized by voxel-based Fourier heat conduction, while depth-aware thermal radiation provides geometry-aware structural supervision.
    Multi-modal densification and per-modality edge-aware depth smoothness further stabilize the shared scene geometry.
    }
  \label{fig:main}
\end{figure*}

\subsection{3D Thermal Reconstruction}
\label{subsec:3D Thermal Imaging}
3D thermal reconstruction aims to estimate the spatial structure and temperature distribution of a scene from infrared imagery.
Early work explored 3D thermal reconstruction from image sequences alone~\cite{lang20083d}, before subsequent studies incorporated RGB observations to compensate for the limited texture of thermal images, using shape-from-silhouette~\cite{chen20153d} or nonrigid multi-modal registration~\cite{ma2019visible}.
Building on these photogrammetry-based efforts, more recent work has turned to neural scene representations, with ThermoNeRF~\cite{hassan2024thermonerf} and ThermalNeRF~\cite{lin2024thermalnerf} extending NeRFs to jointly render RGB and thermal views.
While these NeRF-based approaches remain computationally expensive to render, 3DGS-based methods such as ThermalGaussian~\cite{lu2024thermalgaussian} and PhysIR-Splat~\cite{gao2026physir} have enabled real-time RGB-thermal scene reconstruction.
Recently, research has also explored thermal-only modeling that accounts for thermodynamics~\cite{chen2024thermal3dgs,yang2025ntr,wang2026etgs}, as well as feed-forward models that predict thermal geometry directly~\cite{skorokhodov2026sear,kweon2026darkvggt}.

Although these methods incorporate thermal conduction or radiation, their physical modeling primarily targets 2D thermal image correction, radiative image formation, or temporal temperature evolution.
In contrast, 3D-GIFs regularizes spatial heat conduction directly over a 3D voxel field constructed from Gaussian temperatures using a fixed finite-difference operator.
We further utilize the Stefan-Boltzmann and inverse-square laws as a depth-aware structural prior, rather than solely as a radiative rendering model, to couple thermal appearance with shared scene geometry.
This formulation jointly constrains temperature propagation and scene structure, unlike prior methods centered on thermal image formation or temporal temperature dynamics.

\section{Method}
\label{subsec:Method}
As illustrated in \figref{fig:main}, we introduce the multi-modal rasterization pipeline with two physics-motivated priors: (i) voxel-based Fourier heat conduction (\secref{subsec:Voxel-based Fourier Heat Conduction}) and (ii) depth-aware radiation prior (\secref{subsec:Depth-aware Radiation Prior}).

\subsection{Preliminary}
\label{subsection:Preliminary}

3D Gaussian Splatting (3DGS)~\cite{kerbl20233d} represents a scene as a set of anisotropic 3D Gaussians parameterized by center $\mu$, covariance $\Sigma$, opacity $o$, and spherical harmonics (SH) coefficients for view-dependent appearance.
For a position $x$, each Gaussian is defined as:
\begin{equation}
G(x) =
e^{-\frac{1}{2}(x-\mu)^T\Sigma^{-1}(x-\mu)},
\quad
\Sigma = R S S^T R^T,
\label{eq:gaussian_definition}
\end{equation}
where $R$ and $S$ determine the Gaussian orientation and scale, respectively.
The Gaussians are projected onto the image plane and composited in depth order.
The contribution of the $i$-th projected Gaussian $G'_i$ at pixel $x'$ is defined as:
\begin{equation}
\alpha_i = \sigma(o_i)G'_i(x').
\label{eq:pre-alphblending}
\end{equation}
The rendered color is obtained through alpha blending as:
\begin{equation}
I_c(x') =
\sum_{i \in N}
c_i\alpha_i
\prod_{j=1}^{i-1}
\left(1-\alpha_j\right),
\label{eq:alphblending}
\end{equation}
where $c_i$ is the color of the $i$-th Gaussian and $N$ denotes the depth-ordered Gaussians contributing to $x'$.
This differentiable rasterization enables joint optimization of Gaussian geometry and appearance.

\subsection{Multi-modal Rasterization}
\label{subsection:Multi-modal Rasterization}

\subsubsection{Rendering Overview}
\label{subsubsection:Rendering Overview}
3D-GIFs is built on a fused RGB-thermal 3DGS backbone that combines the physics-based rendering pipeline of PhysIR-Splat~\cite{gao2026physir} with the multi-modal densification strategy of ThermalGaussian~\cite{lu2024thermalgaussian}, allowing RGB view-space gradients to contribute to the shared Gaussian representation.
We further adopt the absolute gradient-based densification following AbsGS~\cite{ye2024absgs} to improve fine-detail reconstruction.
The RGB and thermal branches share the base Gaussian parameters, including geometry and opacity, while using modality-specific SH coefficients for appearance modeling.
The compositing weight $\alpha_i$ follows \eqnref{eq:pre-alphblending}. RGB view-space gradients are averaged into the shared densification statistics, allowing both modalities to contribute to the common Gaussian geometry.

\subsubsection{RGB Image Rendering}
\label{subsubsection:RGB Image Rendering}
The RGB branch renders the RGB image using the base color $c_i$ obtained from the RGB SH coefficients:
\begin{equation}
I_c =
\sum_{i \in N}
c_i\alpha_i
\prod_{j=1}^{i-1}
\left(1-\alpha_j\right).
\label{eq:rgb_alphblending}
\end{equation}

\subsubsection{Thermal Image Rendering}
\label{subsubsection:Thermal Image Rendering}
The thermal branch obtains the base thermal attribute $T_i$ from the DC component of the thermal SH coefficients.
The proposed voxel-based Fourier conduction module transforms $T_i$ into $T_i'$, which is subsequently used for thermal rendering as:
\begin{equation}
I_t
=
\sum_{i\in N}
T_i'\alpha_i
\prod_{j=1}^{i-1}
\left(1-\alpha_j\right).
\label{eq:thr_alphblending}
\end{equation}

\subsubsection{Depth Image Rendering}
\label{subsubsection:Depth Image Rendering}
The shared depth map is rendered using the same compositing weights:
\begin{equation}
D =
\sum_{i \in N}
d_i\alpha_i
\prod_{j=1}^{i-1}
\left(1-\alpha_j\right),
\label{eq:depth_map_rendering}
\end{equation}
where $d_i$ denotes the depth of the $i$-th Gaussian.
The shared map $D$ is used by both the depth-aware radiation prior and the joint depth regularization objective, thereby linking thermal supervision to the common RGB-thermal geometry.

\subsection{Voxel-based Fourier Heat Conduction}
\label{subsec:Voxel-based Fourier Heat Conduction}

Each 3D Gaussian contributes a thermal value to the rendered image through alpha blending.
However, optimizing these values independently does not account for spatial interactions between neighboring regions, which may produce discontinuous thermal distributions.
To address this issue, we introduce a physics-motivated smoothing regularization based on the diffusive form of Fourier heat conduction~\cite{fourier}.
Rather than solving the exact heat equation, we couple neighboring Gaussian thermal attributes through a shared voxel grid and apply a Laplacian smoothing step with a learnable effective coefficient.
Fourier's law is expressed as:
\begin{equation}
    \mathbf{q} = -k \nabla \mathcal{T}(\mathbf{x}),
    \label{eq:fourier_law}
\end{equation}
where $\mathbf{q}$ denotes the heat flux, ${k}$ is the physical thermal conductivity, and $\mathcal{T}(\mathbf{x})$ denotes a continuous temperature field.
For spatially constant conductivity, combining Fourier's law with local energy conservation yields a diffusion term proportional to $k\nabla^2\mathcal{T}(\mathbf{x})$.
We approximate this Laplacian using a fixed finite-difference stencil on the voxelized field.

Directly defining heat conduction over Gaussian neighborhoods is difficult because the Gaussian distribution is irregular and changes continuously.
Moreover, a fixed number of neighboring Gaussians cover different spatial extents depending on the local Gaussian density.
Thus, we construct a structured voxel temperature field from Gaussian thermal attributes and apply the finite-difference operator on this grid.

\subsubsection{Voxel Temperature Field}
\label{subsubsection:Voxel Temperature Field}

Given the center $\mu_i$ of the $i$-th Gaussian, we assign it to a voxel as:
\begin{equation}
v(i)
=
\left\lfloor
\frac{\mu_i}{h}
\right\rfloor,
\label{eq:voxel_assignment}
\end{equation}
where $h$ denotes the voxel size and $\lfloor\cdot\rfloor$ is applied element-wise to obtain the integer voxel index.
To adapt the grid resolution to the current Gaussian distribution, we set $h$ to $s$ times the median nearest-neighbor spacing, with $s{=}4.5$ by default.
This adaptive design avoids a fixed voxel size, which would otherwise mismatch the local Gaussian scale as density varies across the scene.
Since densification continually alters this distribution during training, we recompute $h$ and reassign each Gaussian to its voxel every $1{,}000$ iterations, keeping the voxel grid consistent with the evolving scene geometry.

Let $T_i$ denote the thermal attribute of the $i$-th Gaussian before thermal alpha blending.
$T_i$ is expressed in the intensity units of the ground-truth thermal image.
For each occupied voxel $v$, we aggregate the thermal attributes of its assigned Gaussians using opacity-weighted averaging as follows:
\begin{equation}
\bar{T}(v)
=
\frac{
\sum_{i\in\mathcal{G}(v)}
\sigma(o_i)T_i
}{
\sum_{i\in\mathcal{G}(v)}
\sigma(o_i)+\epsilon
},
\label{eq:voxel_temp}
\end{equation}
where $\mathcal{G}(v)$ is the set of Gaussians assigned to $v$, and $\epsilon = 10^{-8}$ is a small constant for numerical stability.
This aggregation converts irregular per-Gaussian thermal attributes into a structured sparse 3D temperature field, while assigning greater influence to Gaussians with higher opacity.

\subsubsection{Finite-difference Conduction}
\label{subsubsection:Finite-difference Conduction}

On the voxel grid, we approximate local heat conduction by accumulating temperature differences over a fixed six-neighbor stencil:
\begin{equation}
\mathcal{D}(v)
=
\sum_{v'\in\mathcal{N}_6(v)}
\left(
\bar{T}(v')-\bar{T}(v)
\right),
\label{eq:fd_laplacian}
\end{equation}
where $\mathcal{N}_6(v)$ denotes the occupied voxels adjacent to $v$ along the three spatial axes.
The grid-scale constants of the finite-difference discretization are absorbed into the conductivity coefficient.
The voxel-level conduction residual is defined as:
\begin{equation}
r_{\mathrm{cond}}(v)
=
k\,\mathcal{D}(v),
\qquad
k=\exp(\kappa),
\label{eq:voxel_conduction}
\end{equation}
where $\kappa$ is the only learnable parameter of the module.
The exponential parameterization ensures positive conductivity, while the finite-difference operator remains fixed and non-learnable.
The residual is transferred back to each Gaussian according to its voxel assignment as follows:
\begin{equation}
T_i'
=
T_i
+
\lambda_f
r_{\mathrm{cond}}\bigl(v(i)\bigr),
\label{eq:final_thermal_feature}
\end{equation}
where $\lambda_f$ controls the update strength.
The refined attribute $T_i'$ is subsequently used for thermal alpha blending, thereby incorporating spatial thermal interactions before rasterization.
The module is activated after $15{,}000$ iterations, once densification has largely stabilized.
The per-iteration algorithm is provided in the supplementary material.

\subsection{Depth-aware Radiation Prior}
\label{subsec:Depth-aware Radiation Prior}

\subsubsection{Depth-aware Thermal Radiation}
\label{subsubsection:Depth-aware Thermal Radiation}
Thermal images often contain weak texture and contrast~\cite{shin2023deep,kim2025allday, shin2026deep}, providing limited cues for optimizing shared Gaussian geometry, whereas rendered depth can provide complementary geometric information.
Several methods~\cite{kerbl2024hierarchical, turkulainen2024dn} employ depth foundation models to supervise rendered depth, but require an additional preprocessing stage to generate depth targets.
Instead, we impose a geometry-aware constraint using the relationship between thermal observations and the shared rendered depth.

The Stefan-Boltzmann law~\cite{stefan1879uber} relates emitted radiation to the fourth power of absolute temperature, whereas inverse-square attenuation describes its distance-dependent variation.
Combining these relations yields the following depth-aware thermal radiation signal:
\begin{equation}
E_r = \frac{\tau \cdot \Theta_{\mathrm{GT}}^4}{{D}^2},
\label{eq:stefan_boltzmann}
\end{equation}
where $E_r$ represents the estimated thermal radiation, $\tau$ is a constant that absorbs the Stefan-Boltzmann constant, $\Theta_{\mathrm{GT}}$ denotes the ground-truth thermal image, and $D$ is the rendered depth map.
$\Theta_{\mathrm{GT}}$ is a grayscale image affine in temperature on ThermoScenes and the released color thermal image scaled to $[0,1]$ on ThermalGaussian, processed per channel.
$E_r$ is min-max normalized and set to zero where $D\leq10^{-6}$, so Kelvin calibration is not required.
This formulation is not intended as a complete thermal-camera image-formation model.
Instead, the inverse-square term provides a depth-dependent modulation that is used for structural supervision.
The inverse-square law holds for point-like emitters rather than resolved extended surfaces, and emissivity is not modeled since it is not identifiable from single-band LWIR measurement~\cite{narayanan2026dual}.
Thus, we only assume that local thermal structure co-varies with depth discontinuities, where this modulation mainly acts since the structural loss in \eqnref{eq:s-ssim} is insensitive to smooth intensity changes.
Please refer to the supplementary material for the detailed derivation of $E_r$.

\subsubsection{Uncertainty-aware S-SSIM}
\label{subsubsection:Uncertainty-aware S-SSIM}
The rendered thermal image $I_t$ and the radiation signal $E_r$ describe related thermal and geometric structures.
However, their absolute intensities are not directly comparable because $E_r$ omits material- and sensor-specific radiometric factors.
Thus, we enforce consistency between their local structures rather than applying a pixel-wise intensity loss.
Specifically, we employ structure-only SSIM (S-SSIM) as follows:
\begin{equation}
\operatorname{S\text{-}SSIM}(I_t,E_r)
=
\frac{
C_{I_tE_r}+\epsilon_s
}{
C_{I_t}C_{E_r}+\epsilon_s
},
\label{eq:s-ssim}
\end{equation}
where $C_{I_tE_r}$ denotes the local covariance between $I_t$ and $E_r$, and $C_{I_t}$ and $C_{E_r}$ denote their local standard deviations, respectively. $\epsilon_s=4.5{\times}10^{-4}$ is a constant for numerical stability.
This objective encourages thermal boundaries and local variations in the rendered image to remain consistent with the depth-conditioned structure encoded by $E_r$.

Because the rendered depth is optimized without ground-truth supervision, some regions may remain unreliable.
Thus, we estimate a bounded spatial uncertainty map as:
\begin{equation}
u(D)=\sigma\!\left(\psi(D)\right),
\label{eq:uncertainty}
\end{equation}
where $\psi(\cdot)$ is a $3{\times}3$ convolutional layer and $\sigma(\cdot)$ is the sigmoid function.
The uncertainty-aware radiation loss is defined as follows:
\begin{equation}
\mathcal{L}_{boltz}
=
\frac{
1-\operatorname{S\text{-}SSIM}(I_t,E_r)
}{
e^{u(D)}+\epsilon
}
+
\log\!\left(1+e^{u(D)}\right).
\label{eq:loss_boltz}
\end{equation}
The uncertainty map down-weights unreliable regions, while the second term discourages uniformly large uncertainty estimates.

\subsection{Total Loss}
\label{subsection:Total Loss}
We optimize the RGB and thermal branches using the standard $\ell_1$ and D-SSIM reconstruction losses of 3DGS~\cite{kerbl20233d} as follows:
\begin{equation}
\mathcal{L}_{m} = (1 - \lambda_{D\text{-}SSIM}) \mathcal{L}_{1}^{m} +
                 \lambda_{D\text{-}SSIM} \mathcal{L}_{D\text{-}SSIM}^{m},
\end{equation}
where \( m \in \{c, t\}\) denotes the usage of modalities.
To further stabilize the shared geometry, we apply edge-aware depth smoothness regularization using each modality as structural guidance~\cite{turkulainen2024dn}.
For modality $m\in\{c,t\}$, the smoothness loss is defined as:
\begin{equation}
\mathcal{L}_{smooth}^{m}
=
\sum_{x'}\left|\nabla D(x') \right| \exp\left(-\left|\nabla I_m(x')\right|\right),
\label{eq:smooth_sepa}
\end{equation}
where $I_c$ and $I_t$ denote the rendered RGB and thermal images, respectively, and $D$ is the shared depth map.
The total smoothness loss is defined as:
\begin{equation}
\mathcal{L}_{smooth} = \mathcal{L}_{smooth}^{c} + \mathcal{L}_{smooth}^{t}.
\label{eq:smooth_total}
\end{equation}
The image-gradient weighting preserves depth discontinuities aligned with modality-specific appearance boundaries while encouraging smoothness in locally homogeneous regions.
Consequently, the final loss is defined as follows:
\begin{equation}
    \mathcal{L}_{total} = \mathcal{L}_{c} + \mathcal{L}_{t} + \lambda_{smooth}\mathcal{L}_{smooth} +\lambda_{boltz} \mathcal{L}_{boltz}.
    \label{eq:final_loss}
\end{equation}

\section{Experiment}
\label{section:Experiment}

\begin{table*}[t!]
\centering
\caption{
\textbf{Quantitative results for Thermal (T) and RGB (R) modalities
on the ThermalGaussian dataset.}
}
\resizebox{0.95\textwidth}{!}{
\def\arraystretch{1.2}
\begin{tabular}{c|c|c|cccccccccc|c}
\Xhline{3\arrayrulewidth}
M & Metric & Method
& Bldg & DS & Dim & Ebk & RB & RK & II & LS & Pt & Trk & Avg \\
\hline\hline

\multirow{15}{*}{T}
& \multirow{5}{*}{PSNR$\uparrow$}
& ThermoNeRF
& 23.31 & 17.34 & 24.27 & 19.70 & 17.17
& 26.40 & 22.97 & 18.79 & 17.88 & 23.53 & 21.14 \\

& & 3DGS$^\dagger$
& 23.74 & 20.28 & 26.21 & 20.78 & 26.46
& 27.17 & 25.39 & 18.68 & 22.33 & 23.93 & 23.50 \\

& & ThermalGaussian (TG)$^\dagger$
& 27.11 & 22.12 & 26.97 & 26.07 & 28.28
& 26.71 & \underline{30.35} & 21.82 & 25.95
& \textbf{26.40} & 26.18 \\

& & PhysIR-Splat$^\dagger$
& \underline{28.67} & \underline{22.99} & \underline{29.04}
& \textbf{28.06} & \underline{29.18}
& \underline{28.73} & 29.93 & \underline{22.05}
& \underline{28.01} & 25.56 & \underline{27.22} \\

& & 3D-GIFs (Ours)
& \textbf{29.32} & \textbf{23.52} & \textbf{29.07}
& \underline{27.80} & \textbf{29.34}
& \textbf{28.95} & \textbf{30.39} & \textbf{24.81}
& \textbf{28.42} & \underline{26.21} & \textbf{27.78} \\
\cline{2-14}

& \multirow{5}{*}{SSIM$\uparrow$}
& ThermoNeRF
& 0.804 & 0.759 & 0.747 & 0.694 & 0.781
& 0.916 & 0.717 & 0.774 & 0.709 & 0.750 & 0.765 \\

& & 3DGS$^\dagger$
& 0.810 & 0.816 & 0.890 & 0.814 & 0.914
& \underline{0.928} & 0.873 & 0.760 & 0.842 & 0.853 & 0.850 \\

& & ThermalGaussian (TG)$^\dagger$
& 0.891 & 0.837 & 0.893 & 0.868 & 0.922
& 0.925 & \underline{0.900} & \underline{0.842}
& 0.890 & \textbf{0.873} & 0.884 \\

& & PhysIR-Splat$^\dagger$
& \underline{0.905} & \underline{0.847} & \textbf{0.911}
& \textbf{0.891} & \textbf{0.932}
& \textbf{0.939} & 0.898 & 0.835
& \underline{0.910} & 0.855 & \underline{0.892} \\

& & 3D-GIFs (Ours)
& \textbf{0.915} & \textbf{0.851} & \underline{0.906}
& \underline{0.887} & \underline{0.927}
& \textbf{0.939} & \textbf{0.905} & \textbf{0.871}
& \textbf{0.914} & \underline{0.866} & \textbf{0.898} \\
\cline{2-14}

& \multirow{5}{*}{LPIPS$\downarrow$}
& ThermoNeRF
& 0.234 & 0.494 & 0.312 & 0.290 & 0.293
& 0.170 & 0.152 & \underline{0.264} & 0.309 & 0.291 & 0.281 \\

& & 3DGS$^\dagger$
& 0.299 & 0.240 & 0.126 & 0.314 & 0.213
& 0.126 & 0.223 & 0.383 & 0.265 & 0.160 & 0.235 \\

& & ThermalGaussian (TG)$^\dagger$
& 0.190 & 0.206 & 0.124 & 0.204 & 0.204
& 0.130 & 0.090 & 0.278 & 0.189 & 0.139 & 0.175 \\

& & PhysIR-Splat$^\dagger$
& \underline{0.167} & \underline{0.193} & \textbf{0.099}
& \textbf{0.173} & \textbf{0.188}
& \underline{0.107} & \underline{0.071} & 0.285
& \underline{0.161} & \underline{0.136} & \underline{0.158} \\

& & 3D-GIFs (Ours)
& \textbf{0.154} & \textbf{0.179} & \underline{0.110}
& \underline{0.181} & \underline{0.193}
& \textbf{0.100} & \textbf{0.067} & \textbf{0.229}
& \textbf{0.157} & \textbf{0.130} & \textbf{0.150} \\

\hline

\multirow{15}{*}{R}
& \multirow{5}{*}{PSNR$\uparrow$}
& ThermoNeRF
& 17.12 & 16.79 & 19.74 & 17.75 & 18.32
& 18.89 & 15.07 & 19.13 & 23.13 & 18.77 & 18.47 \\

& & 3DGS$^\dagger$
& 20.95 & 20.43 & 23.91 & 26.77 & 27.80
& 20.79 & 20.95 & 20.20 & 24.91 & 23.00 & 22.97 \\

& & ThermalGaussian (TG)$^\dagger$
& 23.78 & 21.30 & \underline{24.42} & 26.90
& \underline{28.92} & 23.25 & \underline{24.50}
& \underline{20.86} & 25.35 & \textbf{23.37}
& \underline{24.26} \\

& & PhysIR-Splat$^\dagger$
& \underline{24.61} & \underline{21.64} & \underline{24.42}
& \underline{27.08} & 28.70
& \underline{23.82} & 21.76 & 20.73
& \underline{25.56} & 22.61 & 24.09 \\

& & 3D-GIFs (Ours)
& \textbf{25.55} & \textbf{22.51} & \textbf{24.58}
& \textbf{27.16} & \textbf{29.01}
& \textbf{24.47} & \textbf{25.54} & \textbf{23.06}
& \textbf{26.37} & \underline{23.07} & \textbf{25.13} \\
\cline{2-14}

& \multirow{5}{*}{SSIM$\uparrow$}
& ThermoNeRF
& 0.460 & 0.639 & 0.688 & 0.540 & 0.619
& 0.600 & 0.293 & 0.583 & 0.756 & 0.688 & 0.587 \\

& & 3DGS$^\dagger$
& 0.791 & 0.748 & 0.847 & 0.901 & \underline{0.910}
& 0.772 & 0.791 & 0.696 & 0.859 & 0.815 & 0.813 \\

& & ThermalGaussian (TG)$^\dagger$
& 0.847 & 0.790 & \underline{0.859}
& \textbf{0.909} & \textbf{0.921}
& 0.821 & \underline{0.886} & \underline{0.717}
& \underline{0.860} & \textbf{0.842} & \underline{0.845} \\

& & PhysIR-Splat$^\dagger$
& \underline{0.856} & \underline{0.795} & 0.856
& \textbf{0.909} & 0.904
& \underline{0.835} & 0.839 & 0.681
& 0.844 & 0.831 & 0.835 \\

& & 3D-GIFs (Ours)
& \textbf{0.875} & \textbf{0.810} & \textbf{0.863}
& \underline{0.904} & \textbf{0.921}
& \textbf{0.847} & \textbf{0.896} & \textbf{0.750}
& \textbf{0.866} & \underline{0.836} & \textbf{0.857} \\
\cline{2-14}

& \multirow{5}{*}{LPIPS$\downarrow$}
& ThermoNeRF
& 0.291 & 0.465 & 0.228 & 0.244 & 0.548
& 0.207 & 0.301 & \underline{0.275}
& \textbf{0.167} & 0.228 & 0.295 \\

& & 3DGS$^\dagger$
& 0.228 & 0.299 & \underline{0.194}
& \underline{0.171} & \underline{0.201}
& 0.217 & 0.228 & 0.280
& \underline{0.183} & 0.238 & 0.224 \\

& & ThermalGaussian (TG)$^\dagger$
& \underline{0.175} & 0.266 & 0.195
& \textbf{0.170} & 0.215
& \underline{0.185} & \underline{0.185}
& 0.284 & 0.196 & \underline{0.210}
& \underline{0.208} \\

& & PhysIR-Splat$^\dagger$
& 0.177 & \underline{0.254} & 0.208
& \textbf{0.170} & 0.240
& 0.195 & 0.242 & 0.329
& 0.221 & 0.219 & 0.226 \\

& & 3D-GIFs (Ours)
& \textbf{0.158} & \textbf{0.244} & \textbf{0.191}
& 0.172 & \textbf{0.188}
& \textbf{0.165} & \textbf{0.175}
& \textbf{0.260} & \underline{0.183}
& \textbf{0.198} & \textbf{0.193} \\

\Xhline{3\arrayrulewidth}
\multicolumn{14}{r}{
\textbf{Bold}: Best, \underline{Underline}: Second-best,
$\dagger$: Reproduced in our environment
}
\end{tabular}
}
\label{table:main_result}
\end{table*}

\begin{figure*}[ht!]
\centering
\setlength{\tabcolsep}{0.7pt}
\renewcommand{\arraystretch}{0.1}

\begin{tabular}{
@{}
>{\centering\arraybackslash}m{0.022\textwidth}
>{\centering\arraybackslash}m{0.18\textwidth}
>{\centering\arraybackslash}m{0.18\textwidth}
>{\centering\arraybackslash}m{0.18\textwidth}
>{\centering\arraybackslash}m{0.18\textwidth}
>{\centering\arraybackslash}m{0.18\textwidth}
@{}
}
&
\footnotesize 3DGS &
\footnotesize ThermalGaussian &
\footnotesize PhysIR-Splat &
\footnotesize 3D-GIFs (Ours) &
\footnotesize GT
\\[1mm]

\rotatebox[origin=c]{90}{\footnotesize RGB}
&
\includegraphics[width=\linewidth]
{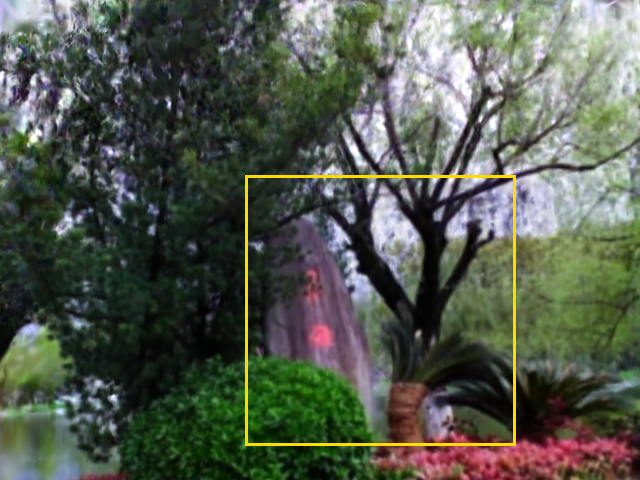}
&
\includegraphics[width=\linewidth]
{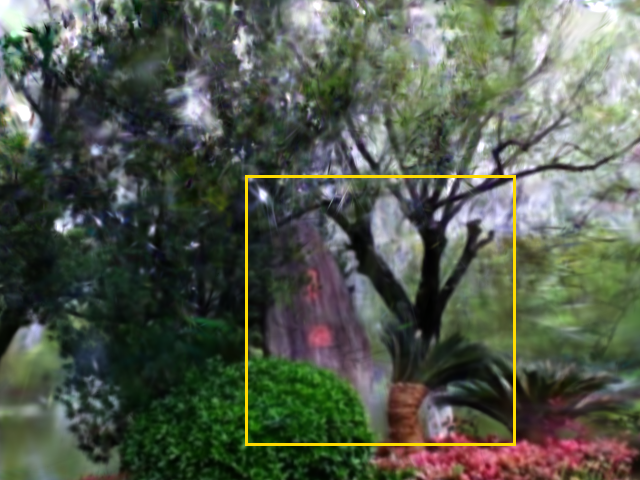}
&
\includegraphics[width=\linewidth]
{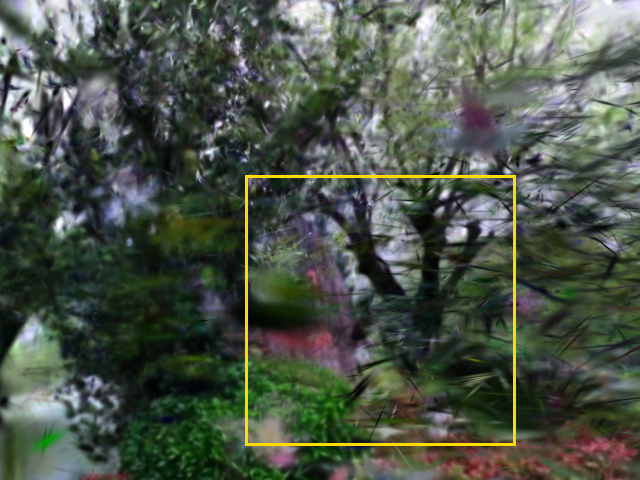}
&
\includegraphics[width=\linewidth]
{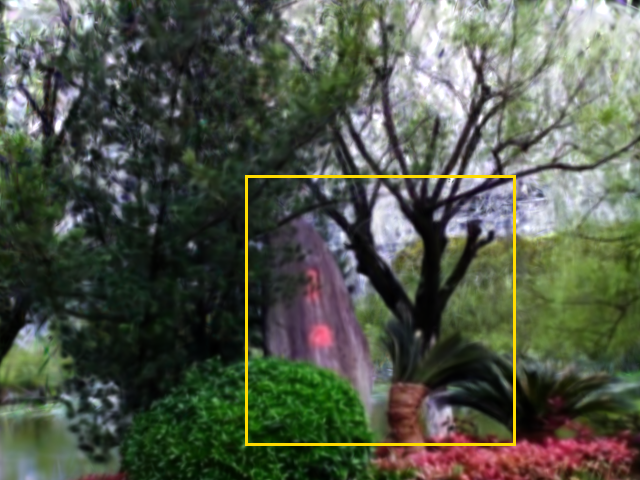}
&
\includegraphics[width=\linewidth]
{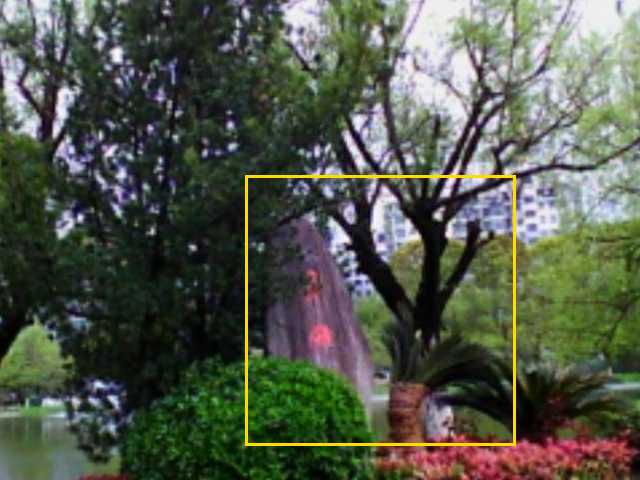}
\\[0.5mm]

\rotatebox[origin=c]{90}{\footnotesize Thermal}
&
\includegraphics[width=\linewidth]
{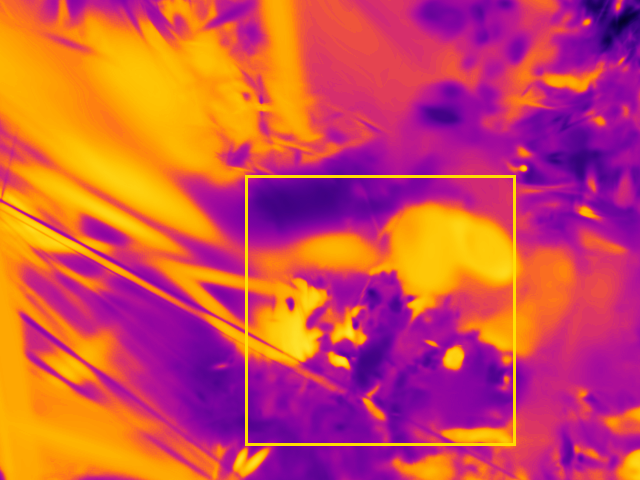}
&
\includegraphics[width=\linewidth]
{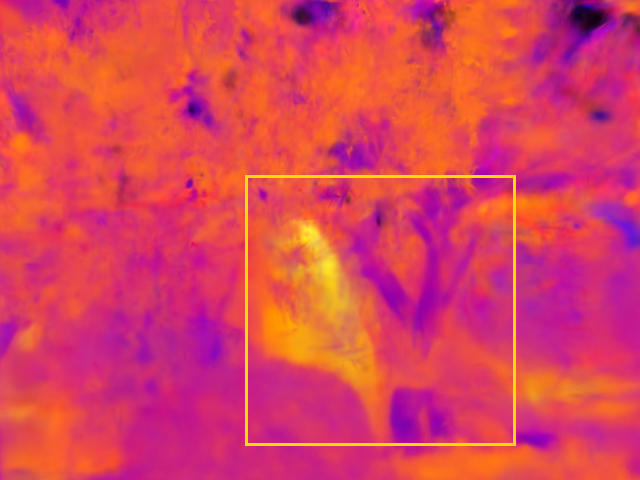}
&
\includegraphics[width=\linewidth]
{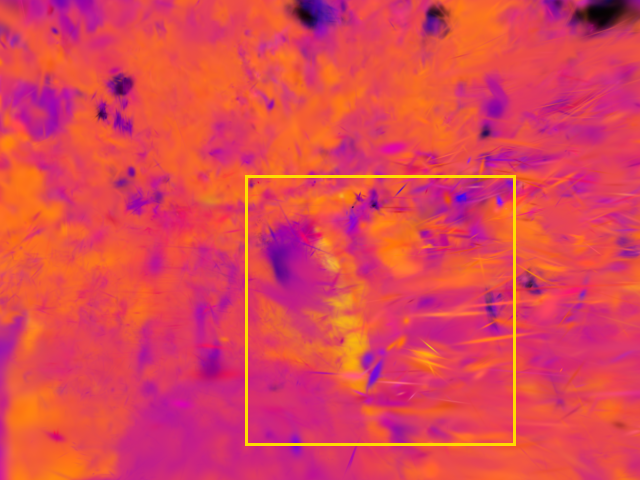}
&
\includegraphics[width=\linewidth]
{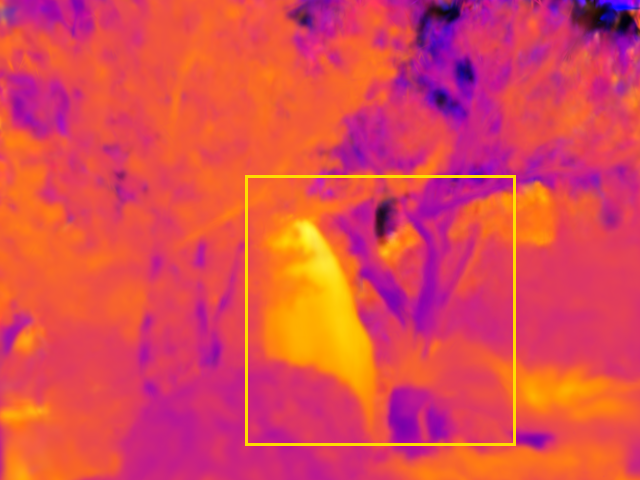}
&
\includegraphics[width=\linewidth]
{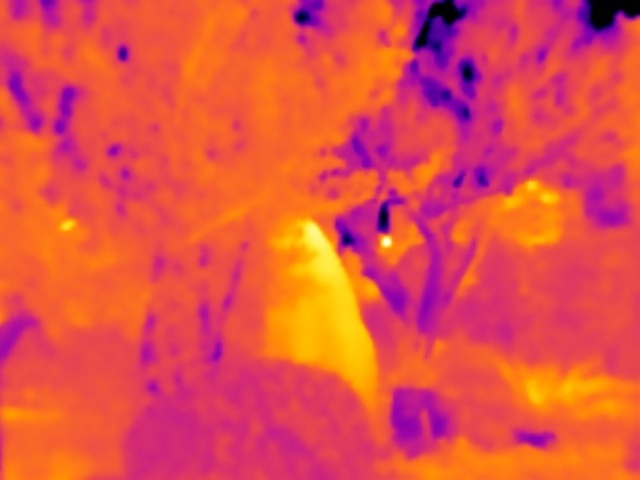}
\\[0.5mm]

\rotatebox[origin=c]{90}{\footnotesize Depth}
&
\includegraphics[width=\linewidth]
{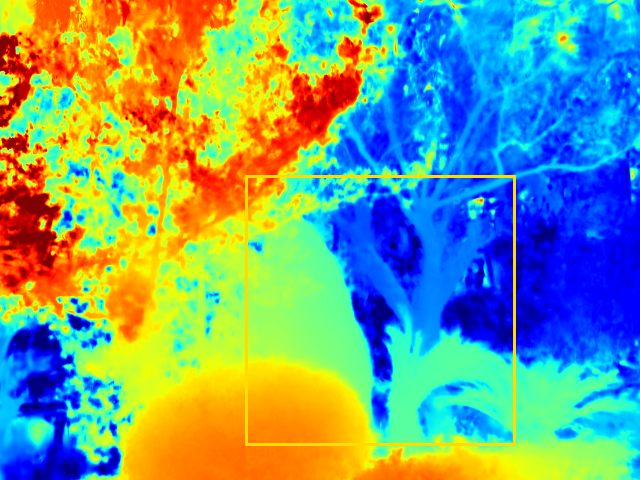}
&
\includegraphics[width=\linewidth]
{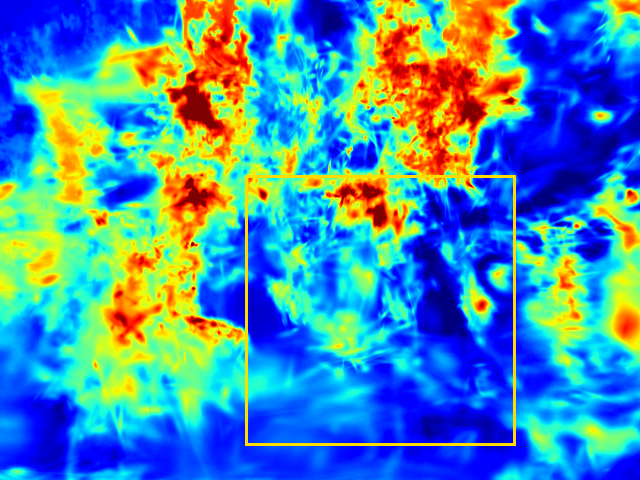}
&
\includegraphics[width=\linewidth]
{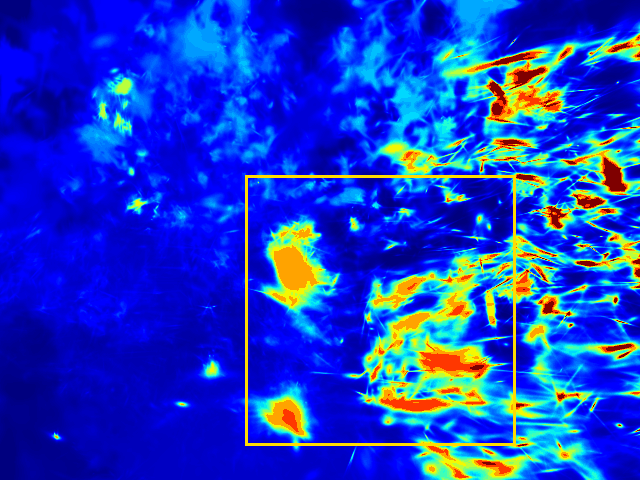}
&
\includegraphics[width=\linewidth]
{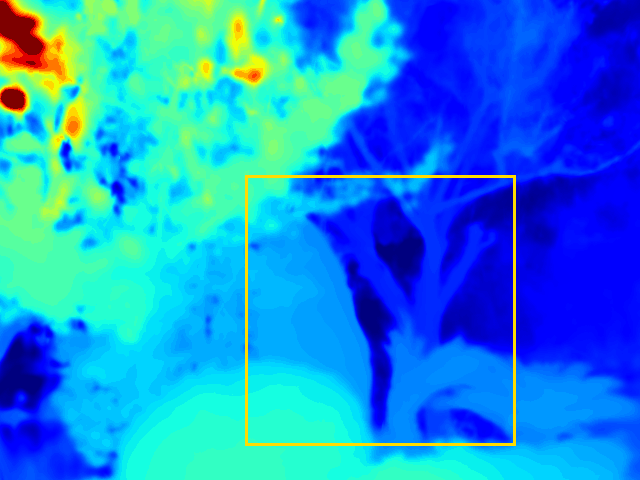}
&
\includegraphics[width=\linewidth]
{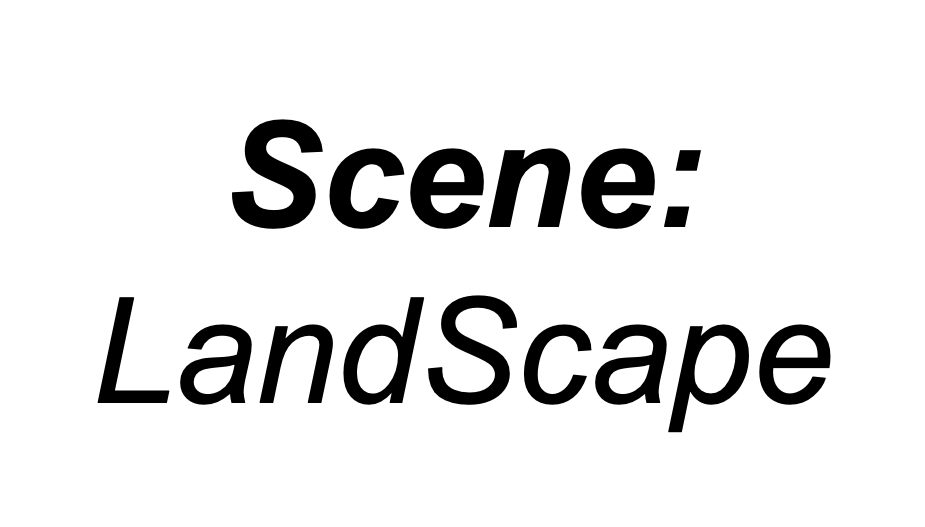}
\\

\end{tabular}
\caption{
\textbf{Qualitative comparison on the LandScape scene of the ThermalGaussian dataset.}
}
\label{fig:Qualitative_Results_landscape}
\end{figure*}

\begin{table}[t!]
\centering
\caption{
\textbf{Average quantitative results on the ThermoScenes dataset.}
}
\resizebox{\columnwidth}{!}{
\def\arraystretch{1.15}
\begin{tabular}{c|l|ccc}
\Xhline{3\arrayrulewidth}
Modality & Method & PSNR$\uparrow$ & SSIM$\uparrow$ & MAE ($^\circ$C) / LPIPS$\downarrow$ \\
\hline\hline

\multirow{5}{*}{Thermal}
& ThermoNeRF
& 29.46 & 0.926 & -- \\
& 3DGS$^\dagger$
& 31.27 & 0.966 & 0.628 \\
& TG$^\dagger$
& \underline{32.14} & \underline{0.967} & \underline{0.570} \\
& PhysIR-Splat$^\dagger$
& 31.03 & 0.964 & 0.597 \\
& 3D-GIFs (Ours)
& \textbf{32.73} & \textbf{0.970} & \textbf{0.511} \\
\hline

\multirow{5}{*}{RGB}
& ThermoNeRF
& 19.48 & 0.620 & 0.414 \\
& 3DGS$^\dagger$
& 20.75 & 0.669 & 0.451 \\
& TG$^\dagger$
& \underline{22.50} & \underline{0.751} & \underline{0.310} \\
& PhysIR-Splat$^\dagger$
& 20.53 & 0.695 & 0.417 \\
& 3D-GIFs (Ours)
& \textbf{22.77} & \textbf{0.753} & \textbf{0.293} \\

\Xhline{3\arrayrulewidth}
\multicolumn{5}{r}{
\textbf{Bold}: Best, \underline{Underline}: Second-best,
$\dagger$: Reproduced in our environment
}
\end{tabular}
}
\label{table:thermoscenes_avg}
\end{table}

\begin{table}[t!]
\centering
\caption{
\textbf{Comparison with thermal-only radiance field methods.}
All metrics are averaged over 10 scenes per dataset.
}
\resizebox{\columnwidth}{!}{
\def\arraystretch{1.15}
\begin{tabular}{l|ccc|ccc}
\Xhline{3\arrayrulewidth}
\multirow{2}{*}{Method}
& \multicolumn{3}{c|}{\textbf{ThermalGaussian}}
& \multicolumn{3}{c}{\textbf{ThermoScenes}} \\
\cline{2-7}
& PSNR$\uparrow$
& SSIM$\uparrow$
& LPIPS$\downarrow$
& PSNR$\uparrow$
& SSIM$\uparrow$
& MAE ($^\circ$C)$\downarrow$ \\
\hline\hline

Thermal3D-GS$^\dagger$
& \underline{25.08}
& \underline{0.860}
& \underline{0.202}
& 31.35
& 0.967
& 0.689 \\

NTR-Gaussian$^\dagger$
& --
& --
& --
& \underline{31.47}
& \textbf{0.974}
& \underline{0.570} \\

ETGS$^\dagger$
& --
& --
& --
& 25.65
& 0.912
& 1.592 \\
\hline

3D-GIFs (Ours)
& \textbf{27.78}
& \textbf{0.898}
& \textbf{0.150}
& \textbf{32.73}
& \underline{0.970}
& \textbf{0.511} \\

\Xhline{3\arrayrulewidth}
\multicolumn{7}{r}{
\textbf{Bold}: Best, \underline{Underline}: Second-best,
$\dagger$: Reproduced in our environment
}
\end{tabular}
}
\label{table:thermal_only}
\end{table}

\subsection{Datasets and Implementation Details}
\label{subsection:Datasets, Metrics, and Implementation Details}
We evaluate 3D-GIFs on two real-world RGB-thermal datasets.
The ThermalGaussian dataset~\cite{lu2024thermalgaussian} contains 10 indoor and outdoor scenes with aligned RGB-thermal image pairs and camera poses.
ThermoScenes~\cite{hassan2024thermonerf} provides 10 publicly released scenes with diverse thermal patterns and structures.
We evaluate RGB reconstruction using PSNR, SSIM~\cite{wang2004image}, and LPIPS~\cite{zhang2018unreasonable}.
For thermal reconstruction, we report PSNR and SSIM on both datasets, LPIPS on ThermalGaussian, and temperature MAE on ThermoScenes following the calibrated temperatures of prior works.

3D-GIFs is implemented on the thermal-specialized RGB-thermal 3DGS baseline.
We set $\lambda_{D\text{-}SSIM}=0.2$, $\lambda_{smooth}=0.3$, $\lambda_{boltz}=0.003$, and $\lambda_f=0.1$.
For a fair comparison, we reproduce GS-based methods using their official code under the same environment.
We re-evaluate 3DGS~\cite{kerbl20233d} and ThermalGaussian~\cite{lu2024thermalgaussian} and reproduce PhysIR-Splat~\cite{gao2026physir} because only partial ThermalGaussian results and no ThermoScenes results are reported.
We also benchmark Thermal3D-GS~\cite{chen2024thermal3dgs} on both datasets, and NTR-Gaussian~\cite{yang2025ntr} and ETGS~\cite{wang2026etgs} on ThermoScenes.
All models are trained for $30{,}000$ iterations on a single NVIDIA RTX 4090.

\subsection{Quantitative and Qualitative Evaluations}
\label{subsection:Quantitative and Qualitative Evaluations}

\subsubsection{Results on the ThermalGaussian Dataset}
\label{subsubsection:Results on ThermalGaussian Dataset}

As shown in \tabref{table:main_result}, 3D-GIFs achieves the best average thermal PSNR, SSIM, and LPIPS of $27.78$~dB, $0.898$, and $0.150$, respectively.
It outperforms PhysIR-Splat by $0.56$~dB and ThermalGaussian by $1.60$~dB in PSNR, while achieving the best PSNR in 8 of the 10 scenes.
The largest improvement over the strongest baseline is observed on LandScape ($+2.76$~dB), which contains a wide depth range and multiple heat sources at different distances.
Consistent gains are also obtained on Building ($+0.65$~dB), DailyStuff ($+0.53$~dB), and Parterre ($+0.41$~dB), suggesting that the proposed priors are effective in scenes with non-trivial thermal and geometric variation.
In contrast, performance slightly decreases on the compact scenes such as Ebike and Truck, where the limited depth variation provides less benefit from the depth-aware prior and spatial smoothing may weaken sharp object boundaries.
These results indicate that the voxel-based Fourier heat conduction and depth-aware structural supervision provide complementary benefits, particularly when thermal and depth structures vary substantially across the scene.

3D-GIFs also achieves the best average RGB PSNR, SSIM, and LPIPS of $25.13$~dB, $0.857$, and $0.193$, respectively.
Compared with PhysIR-Splat, RGB PSNR increases from $24.09$ to $25.13$~dB, SSIM improves from $0.835$ to $0.857$, and LPIPS decreases from $0.226$ to $0.193$.
These simultaneous improvements in both modalities support our shared-geometry design, through which thermal-side physics-motivated supervision benefits the common Gaussian representation.
As shown in \figref{fig:Qualitative_Results_landscape}, 3D-GIFs produces sharper thermal transitions, more coherent depth structures, and better-preserved RGB details than the compared methods.

\subsubsection{Results on the ThermoScenes Dataset}
\label{subsubsection:Results on ThermoScenes Dataset}

As shown in \tabref{table:thermoscenes_avg}, 3D-GIFs achieves the best average performance across both modalities with PSNR, SSIM, MAE, and LPIPS metrics.
Compared with ThermalGaussian, thermal PSNR improves by $0.59$~dB and MAE decreases from $0.570^\circ$C to $0.511^\circ$C.
PhysIR-Splat remains more specialized toward thermal reconstruction, whereas its RGB PSNR falls below that of 3DGS.
In contrast, our 3D-GIFs improves thermal accuracy without sacrificing RGB quality, supporting the effectiveness of our design and the generalizability of the proposed physics-motivated priors.
Detailed scene-wise results are provided in the supplementary material.

\subsubsection{Comparison with Thermal-only Methods}
\label{subsubsection:Comparison with Thermal-only Methods}

As shown in \tabref{table:thermal_only}, 3D-GIFs achieves the best results across all metrics on the ThermalGaussian dataset, reaching $27.78$~dB PSNR, $0.898$ SSIM, and $0.150$ LPIPS.
It outperforms Thermal3D-GS by $2.70$~dB in PSNR.
On ThermoScenes, it also achieves the best PSNR of $32.73$~dB and temperature MAE of $0.511^\circ$C with the second-best SSIM.
NTR-Gaussian and ETGS are excluded from the ThermalGaussian comparison because they output grayscale temperature fields that cannot be compared with color thermal images.

\subsection{Ablation Study}
We present the effectiveness of our proposed methods and visualization of the radiation prior. Further analyses of each prior, results on other backbones, and training cost are provided in the supplementary material.

\subsubsection{Effectiveness of our Proposed Methods}
\label{subsubsection:Effectiveness of Our Proposed Methods}

\begin{table}[t!]
\centering
\caption{
\textbf{Ablation study on the ThermalGaussian dataset.}
All metrics are averaged over 10 scenes.
}
\resizebox{\linewidth}{!}{
\renewcommand{\arraystretch}{1.35}
\begin{tabular}{c|cccc|ccc}
\Xhline{3\arrayrulewidth}
\multirow{2}{*}{Modality}
& \multicolumn{4}{c|}{\textbf{Components}}
& \multicolumn{3}{c}{\textbf{Metrics}} \\
\cline{2-8}
& Base
& $\mathcal{L}_{smooth}$
& $\mathcal{L}_{boltz}$
& V-FHC
& PSNR$\uparrow$
& SSIM$\uparrow$
& LPIPS$\downarrow$ \\
\hline\hline

\multirow{5}{*}{Thermal}
& \checkmark &            &            &            & 27.35 & 0.894 & 0.156 \\
& \checkmark & \checkmark &            &            & 27.43 & 0.895 & 0.154 \\
& \checkmark & \checkmark & \checkmark &            & \underline{27.65} & 0.896 & \underline{0.151} \\
& \checkmark &            &            & \checkmark & 27.62 & \underline{0.897} & 0.152 \\
& \checkmark & \checkmark & \checkmark & \checkmark & \textbf{27.78} & \textbf{0.898} & \textbf{0.150} \\
\hline

\multirow{5}{*}{RGB}
& \checkmark &            &            &            & 24.84 & 0.852 & 0.198 \\
& \checkmark & \checkmark &            &            & 25.09 & 0.855 & 0.195 \\
& \checkmark & \checkmark & \checkmark &            & \textbf{25.16} & \textbf{0.857} & \underline{0.194} \\
& \checkmark &            &            & \checkmark & 24.99 & \underline{0.856} & 0.195 \\
& \checkmark & \checkmark & \checkmark & \checkmark & \underline{25.13} & \textbf{0.857} & \textbf{0.193} \\

\Xhline{3\arrayrulewidth}
\multicolumn{8}{r}{
\textbf{Bold}: Best, \underline{Underline}: Second-best
}
\end{tabular}
}
\label{tab:ab_combination}
\end{table}

\Tabref{tab:ab_combination} evaluates the contribution of each proposed component.
Base denotes the RGB-thermal rasterization backbone described in \secref{subsection:Multi-modal Rasterization}, which already improves thermal and RGB PSNR over PhysIR-Splat by $0.13$ and $0.75$~dB, while V-FHC denotes the complete voxel-based Fourier heat conduction module.
For thermal reconstruction, progressively adding $\mathcal{L}_{smooth}$ and $\mathcal{L}_{boltz}$ increases PSNR from $27.35$ to $27.65$~dB, while V-FHC alone yields a $0.27$~dB gain.
We evaluate $\mathcal{L}_{boltz}$ with $\mathcal{L}_{smooth}$ since the radiation prior relies on rendered depth stabilized by spatial regularization.
V-FHC alone also improves RGB PSNR by $0.15$~dB.
Combining all components achieves the best thermal performance and improves thermal and RGB PSNR over Base by $0.43$ and $0.29$~dB.
The supplementary material further shows that the priors improve the original ThermalGaussian and PhysIR-Splat backbones.

\subsubsection{Visualization of the Depth-aware Radiation Prior}
\label{subsubsection:Visualization of the Depth-aware Radiation Prior}

\begin{figure}[t]
    \centering
    \renewcommand{\arraystretch}{0.2}
    \begin{tabular}{c@{\hskip 0.003\linewidth}c}
        \includegraphics[width=0.45\linewidth]{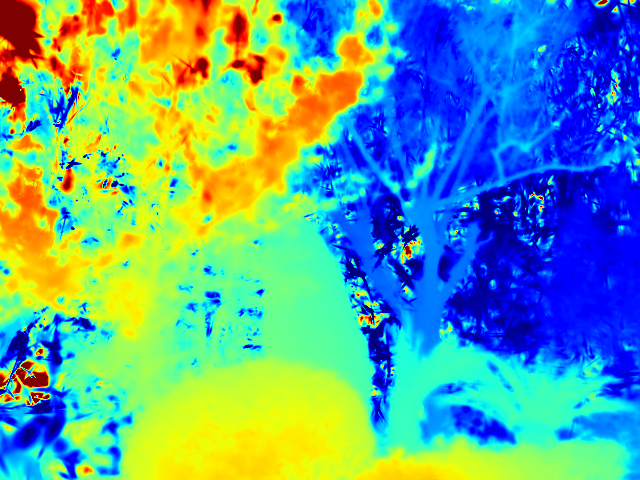}  & 
        \includegraphics[width=0.45\linewidth]{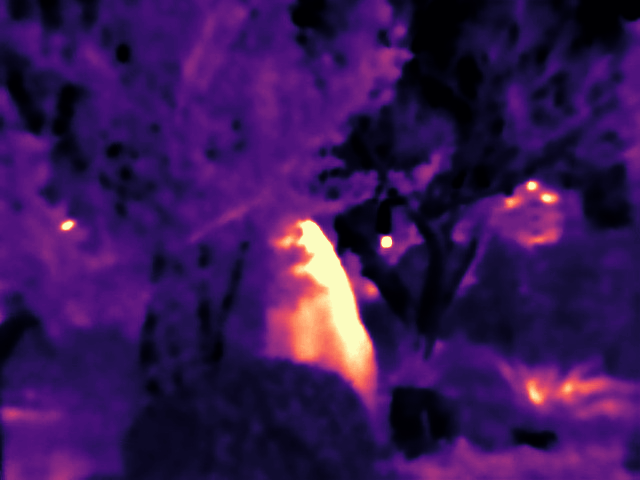} 
        \\
        \footnotesize Depth map ($D$) & \footnotesize Temperature Term ($\Theta_{\mathrm{GT}}^4$)
        \\
        \includegraphics[width=0.45\linewidth]{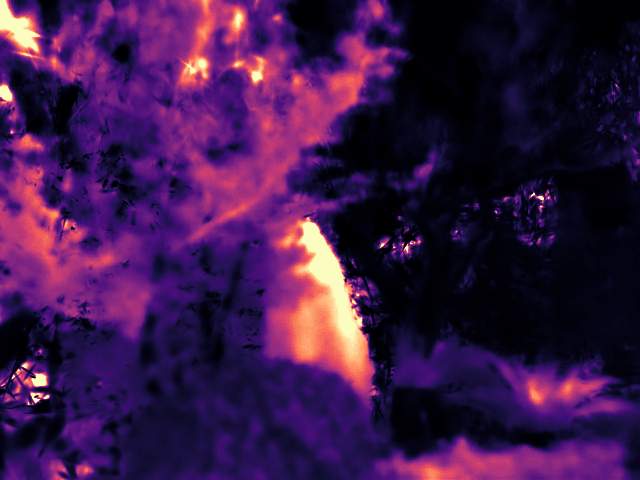}  & 
        \includegraphics[width=0.45
        \linewidth]{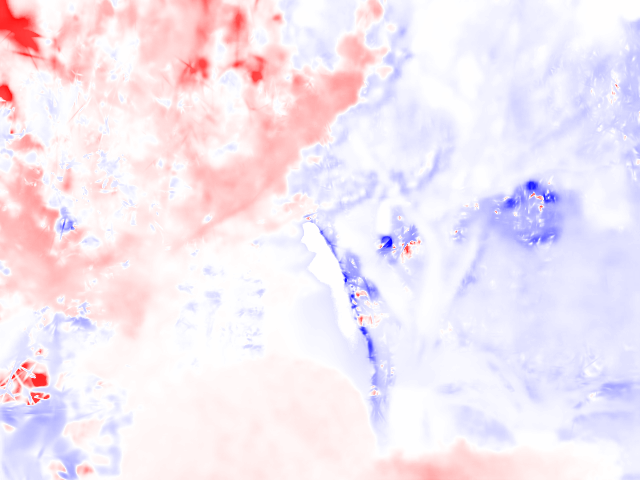} 
        \\
        \footnotesize Radiation map ($E_r$) & \footnotesize Gain ($E_r-\Theta_{\mathrm{GT}}^4$)
    \end{tabular}
    \caption{\textbf{Decomposition of the depth-aware radiation prior on the LandScape scene.}}
    \label{fig:radiation}
\end{figure}

Figure~\ref{fig:radiation} visualizes the proposed depth-aware radiation prior.
While $\Theta_{\mathrm{GT}}^4$ reflects the temperature-derived term, the radiation map $E_r$ additionally incorporates the rendered depth $D$ through a geometry-aware thermal signal.
The difference map $E_r-\Theta_{\mathrm{GT}}^4$ highlights the depth-induced modulation of the temperature response, showing that the prior captures spatial thermal structure beyond temperature alone.

\section{Conclusion}
\label{Conclusion}

We presented 3D-GIFs, a physics-motivated 3D Gaussian framework for joint RGB-thermal scene reconstruction.
3D-GIFs regularizes Gaussian thermal attributes through a voxel-based conduction prior and couples thermal appearance with rendered geometry using depth-aware radiation supervision.
However, both priors remain physics-inspired approximations with a structural radiation assumption and a single conductivity per scene.
Future work will address these limitations with spatially varying conductivity and boundary-aware propagation using material or semantic cues.

\section*{Acknowledgments}

This work was supported in part by the National Research Foundation of Korea (NRF) grant funded by the Korea government (MSIT) (RS-2024-00358935) and in part by the K-On-Device AI Semiconductor R\&D Program (RS-2026-25620710, Development of On-Device AI Semiconductor-Based AI Algorithms, Intelligence Interconnection Framework, and Software Platforms for AI Operations) funded by the Ministry of Trade, Industry and Energy (MOTIE, Korea).
Additionally, this work was partially supported by the Institute of Information \& Communications Technology Planning \& Evaluation (IITP) grant funded by the Korea government (MSIT) (IITP-2027-RS-2026-25548323, Artificial Intelligence Innovation Human Resources Development; IITP-2027-RS-2026-25614738, AI Star Fellowship Support Program).

\bibliography{aaai2027}

\clearpage
\appendix
\setcounter{figure}{0}
\setcounter{table}{0}
\setcounter{equation}{0}
\renewcommand{\thefigure}{S\arabic{figure}}
\renewcommand{\thetable}{S\arabic{table}}
\renewcommand{\theequation}{S\arabic{equation}}

\twocolumn[\begin{center}{\LARGE\bf Supplementary Material\par}\end{center}\vspace{1em}]

In this supplementary material, we provide additional method details, ablation studies, and scene-wise results of 3D-GIFs.
Specifically, we present the derivation of the depth-aware radiation signal and the complete voxel-based Fourier conduction algorithm.
We further analyze the radiation formulation, effect of the uncertainty, quantitative geometry, the sensitivity of the Fourier module, comparison with a kNN graph Laplacian, the learnable conduction coefficient, its scene-adaptive behavior, thermal boundary accuracy, and variance over random seeds.
Additional results include framework generalization, per-scene results on the ThermoScenes dataset~\cite{hassan2024thermonerf}, qualitative comparisons, and computational cost comparisons.

\section{Additional Method Details}
\label{section:Additional Method Details}

\subsection{Derivation of the Thermal Radiation Signal}
\label{subsection:Derivation of Thermal Radiation Signal}

The proposed depth-aware thermal radiation \(E_r\) is motivated by the Stefan-Boltzmann law~\cite{stefan1879uber} and the inverse-square law.

First, the Stefan-Boltzmann law states that the radiant exitance (\ie, the power emitted per unit area) is given by:

\begin{equation}
E = \sigma_{\mathrm{SB}} \, \Theta_{\mathrm{GT}}^4,
\end{equation}
where \(\sigma_{\mathrm{SB}}\) is the Stefan-Boltzmann constant and \(\Theta_{\mathrm{GT}}\) is the ground-truth thermal image, which serves as a proxy for temperature.
For an object with surface area \(A\), the total emitted power \(P\) is formulated as:
\begin{equation}
P = A \, \sigma_{\mathrm{SB}} \, \Theta_{\mathrm{GT}}^4.
\end{equation}
Since the radiation is emitted isotropically from a point-like source, it spreads uniformly over the surface of a sphere with radius \(D\) (\ie, the distance from the thermal source to the sensor). The surface area \(S\) of this sphere is formulated as:
\begin{equation}
S = 4\pi D^2.
\end{equation}

Therefore, the intensity \(I\) (\ie, the power per unit area received at distance \(D\)) is given by:
\begin{equation}
I = \frac{P}{S} = \frac{A \, \sigma_{\mathrm{SB}} \, \Theta_{\mathrm{GT}}^4}{4\pi D^2}.
\end{equation}
In practice, the constant factors $A$, $\sigma_{\mathrm{SB}}$, and $4\pi$ are often absorbed into a constant, which we denote as \(\tau\). Consequently, the depth-aware thermal radiation is modeled as:
\begin{equation}
E_r = \frac{\tau \, \Theta_{\mathrm{GT}}^4}{D^2}.
\end{equation}

In this formulation, \(\Theta_{\mathrm{GT}}^4\) applies the fourth-power relation of the Stefan-Boltzmann law to the thermal intensity, while the factor \(\frac{1}{D^2}\) provides a depth-dependent modulation motivated by the inverse-square law.
Therefore, \(E_r\) combines thermal intensity with rendered depth, yielding a simplified depth-conditioned structural signal for thermal supervision.
This derivation provides a simplified motivation for depth-dependent modulation and is not intended as a complete thermal-camera radiometric model. Since $E_r$ is min-max normalized, the constant $\tau$ does not affect the loss. Pixels with $D\leq10^{-6}$ receive $E_r=0$.

\subsection{Voxel-based Fourier Conduction Algorithm}
\label{subsection:Voxel-based Fourier Conduction Algorithm}

\begin{algorithm}[t]
\caption{
Voxel-based Fourier heat conduction for a single training iteration.
The module is activated after $15{,}000$ iterations.
}
\label{alg:fourier}
\begin{algorithmic}[1]
\REQUIRE
Gaussians $\{(\mu_i,o_i,T_i)\}_{i=1}^{N_G}$;
learnable conductivity parameter $\kappa$;
update strength $\lambda_f$

\IF{iteration $\bmod\,1{,}000=0$}
    \STATE
    $h \leftarrow
    s\cdot
    \operatorname{median}_{i}
    \mathrm{NN}(\mu_i)$
    \hfill\COMMENT{Voxel size}
    \STATE
    $v(i)\leftarrow
    \left\lfloor\mu_i/h\right\rfloor,
    \ \forall i$
\ENDIF

\STATE
$S_o(v)\leftarrow
\sum_{i:\,v(i)=v}\sigma(o_i)$
\hfill\COMMENT{Opacity accumulation}

\STATE
$S_T(v)\leftarrow
\sum_{i:\,v(i)=v}\sigma(o_i)T_i$
\hfill\COMMENT{Thermal accumulation}

\STATE
$\bar{T}(v)\leftarrow
S_T(v)/(S_o(v)+\epsilon)$

\STATE
$\mathcal{D}(v)\leftarrow
\sum_{v'\in\mathcal{N}_6(v)}
\bigl(\bar{T}(v')-\bar{T}(v)\bigr)$

\STATE
$r_{\mathrm{cond}}(v)\leftarrow
\exp(\kappa)\mathcal{D}(v)$

\STATE
$T_i'\leftarrow
T_i+\lambda_f
r_{\mathrm{cond}}\!\left(v(i)\right),
\ \forall i$

\ENSURE
Refined attributes $\{T_i'\}_{i=1}^{N_G}$ for thermal rendering
\end{algorithmic}
\end{algorithm}

Algorithm~\ref{alg:fourier} summarizes the per-iteration procedure of the voxel-based Fourier heat conduction~\cite{fourier} module introduced in the main paper.
Here, $\sigma(\cdot)$ is the sigmoid function, $s$ is the voxel scale, $\mathrm{NN}(\mu_i)$ is the nearest-neighbor distance of $\mu_i$, $\epsilon=10^{-8}$ is a small constant, and $\mathcal{N}_6(v)$ denotes the occupied voxels adjacent to $v$ along the three spatial axes.
The Gaussian-to-voxel assignments and voxel size are recomputed every $1{,}000$ iterations to reflect changes caused by densification.
The module then constructs an opacity-weighted voxel temperature field, applies a fixed six-neighbor finite-difference operator, and transfers the resulting conduction residual back to the Gaussian thermal attributes.
It is activated after $15{,}000$ iterations, once the Gaussian distribution has largely stabilized.
The voxel grid is a single global grid aligned with the axes of the SfM world frame. Local grids fitted to the Gaussian anisotropy are left as future work.

\section{Additional Ablation Studies}
\label{section:additional_ablations}

\subsection{Depth-aware Radiation Term Variations}
\label{subsection:Depth-aware Radiation Term Variations}

\Tabref{tab:radiation_formulation} compares the proposed inverse-square formulation with alternative temperature- and depth-dependent signals.
Using only $\Theta_{\mathrm{GT}}^{4}$ decreases thermal and RGB PSNR by 0.26 and 0.27~dB, respectively. This confirms that the gain of $\mathcal{L}_{boltz}$ does not stem from the temperature term alone but from its coupling with rendered depth.
Linear inverse-depth modulation $\Theta_{\mathrm{GT}}^4 / D$ improves over the depth-independent variant, and the inverse-square formulation $\Theta_{\mathrm{GT}}^4 / D^2$ achieves the best results in all six metrics across both modalities.
This formulation is motivated by isotropic radiation spreading over a spherical wavefront as derived in Sec.~\ref{subsection:Derivation of Thermal Radiation Signal}.
In contrast, the exponential attenuation variant $\Theta_{\mathrm{GT}}^4 \exp(-0.1D)$ underperforms even the depth-independent baseline in the thermal modality. This indicates that an incorrect depth-response shape can misguide the structural supervision. These results empirically support $\Theta_{\mathrm{GT}}^{4}/D^{2}$ among the tested depth modulations.

\begin{table}[t!]
\centering
\caption{
\textbf{Ablation of the depth-aware radiation formulation.}
Results are averaged over the 10 scenes of the ThermalGaussian dataset.
}
\resizebox{\linewidth}{!}{
\renewcommand{\arraystretch}{1.20}
\begin{tabular}{c|l|ccc}
\Xhline{3\arrayrulewidth}
Modality & Radiation formulation & PSNR$\uparrow$ & SSIM$\uparrow$ & LPIPS$\downarrow$ \\
\hline\hline
\multirow{4}{*}{Thermal}
& $\Theta_{\mathrm{GT}}^4$ & 27.52 & 0.895 & 0.155 \\
& $\Theta_{\mathrm{GT}}^4 \exp(-0.1D)$ & 27.43 & 0.894 & 0.157 \\
& $\Theta_{\mathrm{GT}}^4 / D$ & \underline{27.68} & \underline{0.897} & \underline{0.154} \\
& $\Theta_{\mathrm{GT}}^4 / D^2$ (Ours) & \textbf{27.78} & \textbf{0.898} & \textbf{0.150} \\
\hline
\multirow{4}{*}{RGB}
& $\Theta_{\mathrm{GT}}^4$ & 24.86 & 0.852 & 0.197 \\
& $\Theta_{\mathrm{GT}}^4 \exp(-0.1D)$ & 24.90 & 0.854 & 0.197 \\
& $\Theta_{\mathrm{GT}}^4 / D$ & \underline{25.05} & \underline{0.855} & \underline{0.195} \\
& $\Theta_{\mathrm{GT}}^4 / D^2$ (Ours) & \textbf{25.13} & \textbf{0.857} & \textbf{0.193} \\
\Xhline{3\arrayrulewidth}
\multicolumn{5}{r}{\textbf{Bold}: Best, \underline{Underline}: Second-best}
\end{tabular}
}
\label{tab:radiation_formulation}
\end{table}

\subsection{Effect of the Uncertainty-aware Weighting}
\label{subsection:uncertainty_ablation}

\begin{table}[t!]
\centering
\caption{
\textbf{Effect of the uncertainty-aware weighting in $\mathcal{L}_{boltz}$.}
Both variants use the full model, and results are averaged over the 10 ThermalGaussian scenes.
}
\resizebox{\linewidth}{!}{
\renewcommand{\arraystretch}{1.20}
\begin{tabular}{c|l|ccc}
\Xhline{3\arrayrulewidth}
Modality
& Radiation loss
& PSNR$\uparrow$
& SSIM$\uparrow$
& LPIPS$\downarrow$ \\
\hline\hline
\multirow{2}{*}{Thermal}
& S-SSIM only
& 27.70 & 0.896 & 0.152 \\
& Uncertainty-aware S-SSIM (Ours)
& \textbf{27.78} & \textbf{0.898} & \textbf{0.150} \\
\hline
\multirow{2}{*}{RGB}
& S-SSIM only
& 25.08 & 0.856 & 0.194 \\
& Uncertainty-aware S-SSIM (Ours) &
\textbf{25.13} & \textbf{0.857} & \textbf{0.193} \\
\Xhline{3\arrayrulewidth}
\end{tabular}
}
\label{tab:ab_uncertainty}
\end{table}

\Tabref{tab:ab_uncertainty} compares the full model against a variant that applies the S-SSIM objective without the uncertainty map.
Removing the uncertainty term decreases thermal PSNR from 27.78 to 27.70~dB and RGB PSNR from 25.13 to 25.08~dB, with no metric improving in either modality.
Since the radiation signal $E_r$ is conditioned on the rendered depth, unreliable depth regions propagate into the structural supervision when weighted uniformly.
The uncertainty map down-weights these regions, making the radiation prior robust to imperfect geometry.

\subsection{Quantitative Geometry Evaluation}
\label{subsection:geometry_eval}

\begin{table}[t!]
\centering
\caption{
\textbf{Depth evaluation on the ThermalGaussian dataset.}
Rendered depth maps of the test views are compared with Depth Anything 3 (DA3) predictions and COLMAP sparse points.
Results are averaged over 10 scenes.
}
\resizebox{\linewidth}{!}{
\renewcommand{\arraystretch}{1.20}
\begin{tabular}{l|cc|cc}
\Xhline{3\arrayrulewidth}
\multirow{2}{*}{Method}
& \multicolumn{2}{c|}{DA3}
& \multicolumn{2}{c}{COLMAP} \\
\cline{2-5}
& AbsRel$\downarrow$ & $\delta<1.25\uparrow$
& AbsRel$\downarrow$ & $\delta<1.25\uparrow$ \\
\hline\hline
ThermalGaussian & 0.245 & 0.675 & 0.099 & 0.841 \\
ThermalGaussian + 2 Physics Priors & 0.227 & 0.714 & 0.073 & 0.901 \\
PhysIR-Splat & \underline{0.208} & \underline{0.728} & \underline{0.066} & \underline{0.917} \\
\hline
3D-GIFs (Ours) & \textbf{0.183} & \textbf{0.760} & \textbf{0.050} & \textbf{0.962} \\
\Xhline{3\arrayrulewidth}
\multicolumn{5}{r}{\textbf{Bold}: Best, \underline{Underline}: Second-best}
\end{tabular}
}
\label{tab:geometry_eval}
\end{table}

The ThermalGaussian dataset does not provide ground-truth depth.
We therefore evaluate the rendered depth of the test views against two references.
First, we use the predictions of Depth Anything 3 (DA3)~\cite{lin2026depth}.
Since monocular depth is ambiguous in scale and shift, we align the rendered depth to each DA3 prediction per view with a least-squares affine fit in disparity space.
Second, we use the COLMAP~\cite{schonberger2016structure} sparse points observed in each test view with a reprojection error below one pixel and a track length of at least three.
These points share the world frame used for training, so the rendered depth is compared with them without any alignment.

As shown in \tabref{tab:geometry_eval}, 3D-GIFs achieves the best AbsRel and $\delta<1.25$ on both references.
Adding the two physics priors to ThermalGaussian also reduces AbsRel from 0.245 to 0.227 with DA3 and from 0.099 to 0.073 with COLMAP.
Since DA3 provides pseudo references and COLMAP covers only sparse points, we interpret these results as relative geometric consistency rather than metric accuracy.

\subsection{Sensitivity of the Voxel-based Fourier Conduction}
\label{subsection:fourier_sensitivity}

\begin{table}[t]
\centering
\caption{
\textbf{Sensitivity of the voxel-based Fourier conduction module.}
Each setting is varied independently on the ThermalGaussian dataset while
the remaining settings are fixed to our default values.
}
\resizebox{\columnwidth}{!}{
\def\arraystretch{1.15}
\begin{tabular}{l|ccc|ccc}
\Xhline{3\arrayrulewidth}
\multirow{2}{*}{Component}
& \multicolumn{3}{c|}{Settings}
& \multicolumn{3}{c}{Metrics} \\
\cline{2-7}
& Scale $s$
& Stencil
& Iter.
& PSNR$\uparrow$
& SSIM$\uparrow$
& LPIPS$\downarrow$ \\
\hline\hline

\multirow{4}{*}{Voxel scale}
& 1.5 & 6 & 15k & 27.58 & 0.895 & 0.153 \\
& 3.0 & 6 & 15k & 27.59 & 0.897 & 0.152 \\
& \textbf{4.5} & \textbf{6} & \textbf{15k}
& \textbf{27.78} & \textbf{0.898} & \textbf{0.150} \\
& 6.0 & 6 & 15k & 27.50 & 0.894 & 0.154 \\
\hline

\multirow{3}{*}{Neighborhood}
& \textbf{4.5} & \textbf{6} & \textbf{15k}
& \textbf{27.78} & \textbf{0.898} & \textbf{0.150} \\
& 4.5 & 18 & 15k & 27.31 & 0.895 & 0.161 \\
& 4.5 & 26 & 15k & 27.22 & 0.894 & 0.163 \\
\hline

\multirow{3}{*}{Activation}
& 4.5 & 6 & 10k & 27.64 & 0.896 & 0.151 \\
& \textbf{4.5} & \textbf{6} & \textbf{15k}
& \textbf{27.78} & \textbf{0.898} & \textbf{0.150} \\
& 4.5 & 6 & 20k & 27.56 & 0.895 & 0.154 \\

\Xhline{3\arrayrulewidth}
\end{tabular}
}
\label{table:fourier_sensitivity}
\end{table}

\begin{figure*}[ht!]
  \centering
  \includegraphics[width=0.97\linewidth]{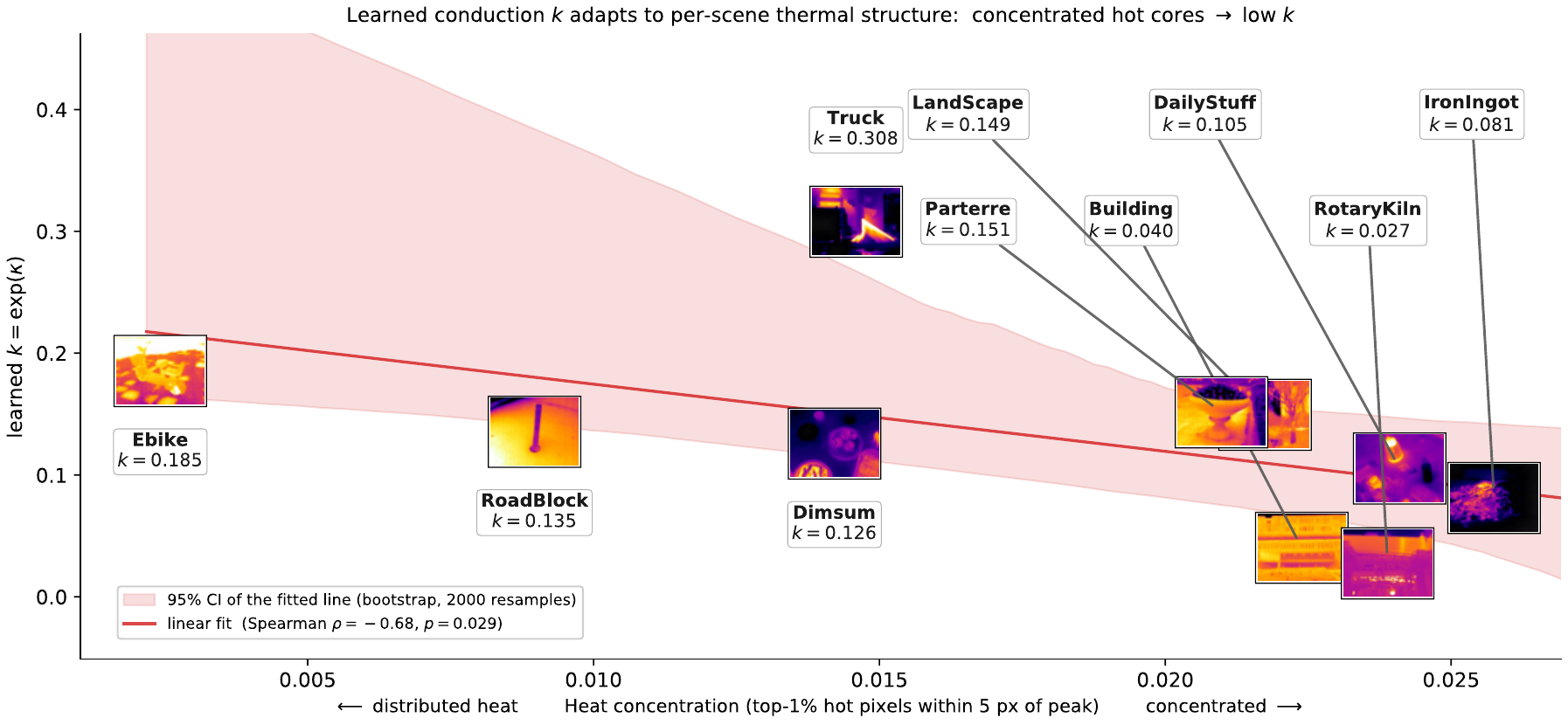}
    \caption{
    \textbf{Relationship between the learned effective conduction coefficient and
    scene-level heat concentration.}
    Each point represents one ThermalGaussian scene and is accompanied by its
    ground-truth thermal image.
    Heat concentration is measured as the fraction of the top-1\% hottest pixels
    within a five-pixel radius of the peak-temperature pixel.
    The fitted line shows a negative correlation
    (Spearman $\rho=-0.68$, $p=0.029$), and the shaded region denotes the
    95\% bootstrap confidence interval obtained from 2,000 resamples.
    }
    \label{fig:k_analysis}
\end{figure*}

\Tabref{table:fourier_sensitivity} analyzes the voxel-size scale, finite-difference neighborhood, and activation iteration while fixing all remaining settings to their default values.
The best overall performance is obtained with $s=4.5$, the six-neighbor stencil, and activation at 15k iterations, reaching 27.78~dB PSNR, 0.898 SSIM, and 0.150 LPIPS.
Each component degrades in a manner consistent with its intended role, suggesting that the gain is not explained merely by increasing the amount of spatial smoothing.

The voxel scale determines how many Gaussians are aggregated into each cell.
An overly fine grid leaves most voxels occupied by a single Gaussian, so the stencil finds few occupied neighbors and the conduction residual becomes negligible.
Accordingly, $s=1.5$ and $s=3.0$ yield 27.58 and 27.59~dB, both below the default setting.
A larger scale merges thermally distinct Gaussians into one cell, and the resulting average temperature blurs the boundaries, reducing PSNR to 27.50~dB at $s=6.0$.

The neighborhood shows the strongest sensitivity.
PSNR decreases monotonically from 27.78 to 27.31 and 27.22~dB as the stencil is expanded from 6 to 18 and 26 neighbors, and LPIPS increases from 0.150 to 0.161 and 0.163.
The six-neighbor stencil corresponds to the standard finite-difference discretization of the Laplacian along the three spatial axes, whereas the larger stencils introduce diagonal terms that couple voxels at greater physical distances than the axis-aligned discretization assumes.
The monotonic decrease indicates that the benefit of the module diminishes as the operator deviates further from the discretized form of Fourier's law, rather than increasing with the amount of spatial smoothing.

The activation iteration exhibits the expected dependence on densification.
Activation at 10k iterations remains effective at 27.64~dB, since the Gaussian distribution is already partially stabilized.
Activation at 20k reduces PSNR to 27.56~dB, as the remaining iterations are insufficient for the conduction residual to propagate into the Gaussian thermal attributes before convergence.
Based on these results, we use $s=4.5$, a six-neighbor stencil, and activation at 15k iterations throughout the experiments.

\subsection{Comparison with a kNN Graph Laplacian}
\label{subsection:knn_laplacian}

\begin{table}[t!]
\centering
\caption{
\textbf{Comparison of the conduction operator on the ThermalGaussian dataset.}
Only the operator is replaced, and thermal results are averaged over 10 scenes.
}
\resizebox{\linewidth}{!}{
\renewcommand{\arraystretch}{1.20}
\begin{tabular}{l|ccc|c}
\Xhline{3\arrayrulewidth}
Operator & PSNR$\uparrow$ & SSIM$\uparrow$ & LPIPS$\downarrow$ & Train (min)$\downarrow$ \\
\hline\hline
kNN graph Laplacian ($K{=}6$) & 27.56 & 0.896 & 0.151 & 45.9 \\
V-FHC (Ours) & \textbf{27.78} & \textbf{0.898} & \textbf{0.150} & \textbf{42.9} \\
\Xhline{3\arrayrulewidth}
\end{tabular}
}
\label{tab:knn_laplacian}
\end{table}

We replace the voxel stencil of the voxel-based Fourier heat conduction (V-FHC) with a per-Gaussian kNN graph Laplacian and keep all other components of 3D-GIFs unchanged.
The kNN graph is rebuilt after every densification step because the Gaussian set changes during training.
As shown in \tabref{tab:knn_laplacian}, V-FHC outperforms the graph Laplacian on all thermal metrics.
V-FHC also trains faster because it requires only voxel hashing and a fixed stencil instead of repeated neighbor search.

\subsection{Effect of the Learnable Conduction Coefficient}
\label{subsection:learnable_conduction}

\begin{table}[t!]
\centering
\caption{
\textbf{Effect of the learnable effective conduction coefficient.}
The fixed variant uses $k=0.1$. Results are averaged over the 10 ThermalGaussian scenes.
}
\resizebox{\linewidth}{!}{
\renewcommand{\arraystretch}{1.20}
\begin{tabular}{c|l|ccc}
\Xhline{3\arrayrulewidth}
Modality & Conduction coefficient & PSNR$\uparrow$ & SSIM$\uparrow$ & LPIPS$\downarrow$ \\
\hline\hline
\multirow{2}{*}{Thermal}
& Fixed $k=0.1$ & 27.62 & 0.897 & 0.151 \\
& Learned $k$ & \textbf{27.78} & \textbf{0.898} & \textbf{0.150} \\
\hline
\multirow{2}{*}{RGB}
& Fixed $k=0.1$ & 25.12 & \textbf{0.857} & 0.194 \\
& Learned $k$ & \textbf{25.13} & \textbf{0.857} & \textbf{0.193} \\
\Xhline{3\arrayrulewidth}
\end{tabular}
}
\label{tab:learnable_conductivity}
\end{table}

\Tabref{tab:learnable_conductivity} compares the learnable coefficient $k=\exp(\kappa)$ with a fixed coefficient $k=0.1$.
The learned variant matches or improves the fixed coefficient in all six metrics, improving thermal PSNR from 27.62 to 27.78~dB and RGB PSNR from 25.12 to 25.13~dB.
This indicates that a fixed coefficient requires a search for each dataset, whereas the learned coefficient is optimized jointly with the scene and requires no such search.
Moreover, a single constant enforces the same diffusion strength on every scene.

\subsection{Scene-adaptive Conduction Analysis}
\label{subsection:scene_adaptive_conduction}

We further examine whether the learned effective coefficient varies according to the thermal structure of each scene.
For each scene, we compare the final coefficient $k=\exp(\kappa)$ at $30{,}000$ iterations with a heat-concentration measure computed from the ground-truth thermal images.
Heat concentration is defined as the fraction of the top-1\% hottest pixels located within a five-pixel radius of the peak-temperature pixel.
This measure is computed solely from the ground truth and is never observed by the model during training.

As shown in \figref{fig:k_analysis}, the learned coefficient is negatively correlated with heat concentration across the 10 scenes (Spearman $\rho=-0.68$, $p=0.029$).
Scenes containing spatially concentrated hot regions, such as \textit{RotaryKiln} ($k=0.027$) and \textit{Building} ($k=0.040$), learn low coefficients.
In these scenes, strong diffusion would smear the sharp boundaries of localized heat sources, and a weak conduction strength preserves them.
In contrast, scenes with spatially distributed thermal responses, such as \textit{Truck} ($k=0.308$) and \textit{Ebike} ($k=0.185$), learn higher coefficients that allow stronger propagation across neighboring voxels.
This behavior is consistent with the intended role of $k$ as a scene-adaptive effective diffusion strength.
The observed adaptation also explains the result in \tabref{tab:learnable_conductivity}. A single fixed coefficient cannot satisfy both regimes simultaneously, whereas the learned formulation selects a scene-appropriate strength without per-scene tuning.

The negative trend is supported by the 95\% bootstrap confidence interval obtained from 2,000 resamples, which excludes a flat relationship over most of the observed concentration range.
Because the analysis contains only 10 scenes, we interpret the observed correlation as supporting evidence for the intended role of the learnable coefficient rather than a perfect physical law.

\subsection{Thermal Boundary Accuracy}
\label{subsection:boundary_accuracy}

Since V-FHC applies a single conductivity regardless of object boundaries, we evaluate whether it blurs thermal edges.
Object masks are unavailable, so we select the top-10\% pixels in Sobel gradient magnitude of each ground-truth thermal image and dilate them by 2~px.
Within this band, 3D-GIFs achieves a thermal PSNR of 22.64~dB, compared with 22.50~dB for the RGB-thermal backbone of the main paper (Base) and 22.19~dB for PhysIR-Splat.
This indicates that V-FHC does not blur thermal boundaries in practice.

\subsection{Variance over Random Seeds}
\label{subsection:seed_variance}

We train 3D-GIFs with three random seeds on the \textit{Dimsum}, \textit{RotaryKiln}, and \textit{Truck} scenes of the ThermalGaussian dataset.
The standard deviations of thermal PSNR and SSIM are 0.15~dB and 0.002, respectively.
This variation is well below the 0.43~dB thermal gain of the proposed components over Base in the main paper.

\section{Generalizability Across Base Frameworks}
\label{section:framework_generalization}

\begin{table*}[t!]
\centering
\caption{
\textbf{Generalization of the proposed physics-motivated priors across
RGB-thermal Gaussian frameworks.}
Results are reported on the ThermalGaussian dataset.
``2 Physics Priors'' denotes the combination of
(i) voxel-based Fourier heat conduction prior and
(ii) depth-aware radiation prior.
$\dagger$ denotes results reproduced in our environment.
}
\resizebox{0.98\textwidth}{!}{
\def\arraystretch{1.2}
\begin{tabular}{c|c|l|cccccccccc|c}
\Xhline{3\arrayrulewidth}
M & Metric & Method
& Bldg & DS & Dim & Ebk & RB & RK & II & LS & Pt & Trk & Avg \\
\hline\hline

\multirow{12}{*}{T}
& \multirow{4}{*}{PSNR$\uparrow$}
& ThermalGaussian (TG)$^\dagger$
& 27.11 & 22.12 & 26.97 & 26.07 & 28.28
& 26.71 & 30.35 & 21.82 & 25.95
& \underline{26.40} & 26.18 \\

& & TG + 2 Physics Priors
& 27.73 & 22.52 & 27.04 & 26.21 & 28.55
& 27.21 & \underline{30.38} & \underline{22.68} & 27.14
& \textbf{26.83} & 26.63 \\

& & PhysIR-Splat$^\dagger$
& \textbf{28.67} & \underline{22.99} & \underline{29.04}
& \textbf{28.06} & \underline{29.18}
& \textbf{28.73} & 29.93 & 22.05
& \underline{28.01} & 25.56 & \underline{27.22} \\

& & PhysIR-Splat + 2 Physics Priors
& \underline{28.65} & \textbf{23.59} & \textbf{29.44}
& \underline{27.94} & \textbf{29.58}
& \underline{28.63} & \textbf{30.51} & \textbf{23.67}
& \textbf{28.36} & 26.38 & \textbf{27.67} \\
\cline{2-14}

& \multirow{4}{*}{SSIM$\uparrow$}
& ThermalGaussian (TG)$^\dagger$
& 0.891 & 0.837 & 0.893 & 0.868 & 0.922
& 0.925 & 0.900 & 0.842 & 0.890
& \underline{0.873} & 0.884 \\

& & TG + 2 Physics Priors
& 0.901 & 0.834 & 0.894 & \underline{0.869} & 0.926
& 0.929 & \underline{0.904} & \underline{0.856} & 0.902
& \textbf{0.880} & 0.890 \\

& & PhysIR-Splat$^\dagger$
& \underline{0.905} & \underline{0.847} & \underline{0.911}
& \textbf{0.891} & \underline{0.932}
& \textbf{0.939} & 0.898 & 0.835
& \underline{0.910} & 0.855 & \underline{0.892} \\

& & PhysIR-Splat + 2 Physics Priors
& \textbf{0.906} & \textbf{0.856} & \textbf{0.914}
& \textbf{0.891} & \textbf{0.933}
& \underline{0.937} & \textbf{0.906} & \textbf{0.861}
& \textbf{0.916} & 0.868 & \textbf{0.899} \\
\cline{2-14}

& \multirow{4}{*}{LPIPS$\downarrow$}
& ThermalGaussian (TG)$^\dagger$
& 0.190 & 0.206 & 0.124 & 0.204 & 0.204
& 0.130 & 0.090 & 0.278 & 0.189 & 0.139 & 0.175 \\

& & TG + 2 Physics Priors
& 0.176 & 0.213 & 0.124 & 0.202 & 0.194
& 0.122 & 0.087 & \textbf{0.251} & 0.172
& \textbf{0.133} & 0.167 \\

& & PhysIR-Splat$^\dagger$
& \textbf{0.167} & \underline{0.193} & \underline{0.099}
& \underline{0.173} & \underline{0.188}
& \textbf{0.107} & \underline{0.071} & 0.285
& \underline{0.161} & \underline{0.136} & \underline{0.158} \\

& & PhysIR-Splat + 2 Physics Priors
& \underline{0.170} & \textbf{0.167} & \textbf{0.097}
& \textbf{0.172} & \textbf{0.186}
& \underline{0.111} & \textbf{0.067} & \underline{0.252}
& \textbf{0.157} & \textbf{0.133} & \textbf{0.151} \\

\hline

\multirow{12}{*}{R}
& \multirow{4}{*}{PSNR$\uparrow$}
& ThermalGaussian (TG)$^\dagger$
& 23.78 & 21.30 & \textbf{24.42} & 26.90
& \underline{28.92} & 23.25 & \underline{24.50}
& 20.86 & 25.35 & \underline{23.37} & 24.26 \\

& & TG + 2 Physics Priors
& 24.25 & \underline{21.88} & \textbf{24.42}
& \underline{27.04} & \textbf{29.07}
& \underline{23.72} & \textbf{25.08} & \textbf{21.95}
& \textbf{25.96} & \textbf{24.56} & \textbf{24.79} \\

& & PhysIR-Splat$^\dagger$
& \underline{24.61} & 21.64 & \textbf{24.42}
& \textbf{27.08} & 28.70
& \textbf{23.82} & 21.76 & 20.73
& 25.56 & 22.61 & 24.09 \\

& & PhysIR-Splat + 2 Physics Priors
& \textbf{24.87} & \textbf{22.53} & \underline{24.19}
& 26.99 & 28.71
& 23.63 & 22.63 & \underline{21.89}
& \underline{25.78} & 22.68 & \underline{24.39} \\
\cline{2-14}

& \multirow{4}{*}{SSIM$\uparrow$}
& ThermalGaussian (TG)$^\dagger$
& 0.847 & 0.790 & \underline{0.859}
& \underline{0.909} & \underline{0.921}
& 0.821 & \underline{0.886} & \underline{0.717}
& \underline{0.860} & \underline{0.842}
& \underline{0.845} \\

& & TG + 2 Physics Priors
& 0.851 & \underline{0.802} & \textbf{0.862}
& \textbf{0.910} & \textbf{0.922}
& \underline{0.833} & \textbf{0.897} & \textbf{0.744}
& \textbf{0.871} & \textbf{0.857}
& \textbf{0.855} \\

& & PhysIR-Splat$^\dagger$
& \textbf{0.856} & 0.795 & 0.856
& \underline{0.909} & 0.904
& \textbf{0.835} & 0.839 & 0.681
& 0.844 & 0.831 & 0.835 \\

& & PhysIR-Splat + 2 Physics Priors
& \underline{0.854} & \textbf{0.815} & 0.856
& 0.908 & 0.905
& 0.829 & 0.851 & 0.709
& 0.850 & 0.828 & 0.840 \\
\cline{2-14}

& \multirow{4}{*}{LPIPS$\downarrow$}
& ThermalGaussian (TG)$^\dagger$
& \underline{0.175} & 0.266 & \underline{0.195}
& 0.170 & \underline{0.215}
& \underline{0.185} & \underline{0.185} & \underline{0.284}
& \underline{0.196} & \underline{0.210}
& \underline{0.208} \\

& & TG + 2 Physics Priors
& \textbf{0.173} & \underline{0.250} & \textbf{0.191}
& \textbf{0.167} & \textbf{0.213}
& \textbf{0.175} & \textbf{0.174} & \textbf{0.266}
& \textbf{0.183} & \textbf{0.207}
& \textbf{0.200} \\

& & PhysIR-Splat$^\dagger$
& 0.177 & 0.254 & 0.208
& 0.170 & 0.240
& 0.195 & 0.242 & 0.329
& 0.221 & 0.219 & 0.226 \\

& & PhysIR-Splat + 2 Physics Priors
& 0.187 & \textbf{0.244} & 0.208
& \underline{0.169} & 0.238
& 0.198 & 0.233 & 0.306
& 0.218 & 0.221 & 0.222 \\

\Xhline{3\arrayrulewidth}
\multicolumn{14}{r}{
\textbf{Bold}: Best, \underline{Underline}: Second-best,
$\dagger$: Reproduced in our environment
}
\end{tabular}
}
\label{table:physics_prior_generalization}
\end{table*}

To examine whether the proposed physics-motivated priors are specific to a particular RGB-thermal reconstruction framework, we integrate both components into ThermalGaussian~\cite{lu2024thermalgaussian} and PhysIR-Splat~\cite{gao2026physir} without otherwise modifying their core architectures.
As shown in \tabref{table:physics_prior_generalization}, the two physics-motivated priors improve the average performance of both frameworks in all six metric and modality combinations.
For ThermalGaussian, thermal PSNR improves from 26.18 to 26.63~dB and RGB PSNR improves from 24.26 to 24.79~dB. The per-scene thermal PSNR improves on all 10 scenes.
For PhysIR-Splat, thermal PSNR improves from 27.22 to 27.67~dB and RGB PSNR improves from 24.09 to 24.39~dB. The largest gain for PhysIR-Splat appears on \textit{LandScape} ($+1.62$~dB), and ThermalGaussian improves most on \textit{Parterre} and \textit{LandScape} ($+1.19$ and $+0.86$~dB), all of which contain wide depth variation.
This mirrors the behavior of 3D-GIFs in the main paper, where the largest gain also appears on \textit{LandScape}.
A few scenes show marginal decreases in thermal PSNR within 0.12~dB, such as \textit{Building}, \textit{Ebike}, and \textit{RotaryKiln} for PhysIR-Splat.
We attribute these to interactions with the radiometric modeling of each backbone.
Nevertheless, no metric degrades on average. These results indicate that the proposed physics priors are not restricted to a single backbone and can complement different RGB-thermal Gaussian rendering pipelines.

\section{Scene Results on ThermoScenes Dataset}
\label{section:Scene Results on ThermoScenes Dataset}

\begin{table*}[t!]
\centering
\caption{
\textbf{Quantitative results for Thermal (T) and RGB (R) modalities on the
ThermoScenes dataset.}
}
\resizebox{0.98\textwidth}{!}{
\def\arraystretch{1.2}
\begin{tabular}{c|c|l|cccccccccc|c}
\Xhline{3\arrayrulewidth}
M & Metric & Method
& Kettle & Cup & Robot & RasPi & Spring & Winter
& Exhib. & Freez. & Melt. & Trees & Avg \\
\hline\hline

\multirow{14}{*}{T}
& \multirow{5}{*}{PSNR$\uparrow$}
& ThermoNeRF
& 30.97 & 30.05 & 28.25 & 31.01 & 24.25 & 29.09
& 34.79 & 25.35 & \textbf{32.24} & 28.63 & 29.46 \\

& & 3DGS$^\dagger$
& 35.04 & \textbf{31.72} & \underline{31.40} & 31.05
& 27.23 & 30.64 & 32.90 & 28.54
& \underline{31.12} & 33.10 & 31.27 \\

& & ThermalGaussian (TG)$^\dagger$
& \underline{35.53} & \underline{31.53} & 31.06 & \underline{37.04}
& 28.11 & \underline{32.12} & \underline{34.83} & 30.23
& 27.08 & \underline{33.86} & \underline{32.14} \\

& & PhysIR-Splat$^\dagger$
& 34.76 & 30.77 & 28.31 & 36.40
& \underline{29.09} & 29.29 & 29.13 & \underline{30.44}
& 29.52 & 32.57 & 31.03 \\

& & 3D-GIFs (Ours)
& \textbf{35.55} & 30.47 & \textbf{32.49} & \textbf{37.38}
& \textbf{29.47} & \textbf{32.37} & \textbf{35.09} & \textbf{30.56}
& 29.81 & \textbf{34.12} & \textbf{32.73} \\
\cline{2-14}

& \multirow{5}{*}{SSIM$\uparrow$}
& ThermoNeRF
& 0.908 & 0.872 & 0.901 & 0.930
& 0.909 & 0.891 & 0.967 & 0.978
& \underline{0.980} & 0.927 & 0.926 \\

& & 3DGS$^\dagger$
& \textbf{0.975} & \textbf{0.946} & \underline{0.949} & 0.952
& 0.965 & 0.965 & \underline{0.969} & 0.987
& \textbf{0.984} & \textbf{0.970} & 0.966 \\

& & ThermalGaussian (TG)$^\dagger$
& \underline{0.970} & 0.924 & 0.946 & \underline{0.985}
& \underline{0.975} & \underline{0.968} & \textbf{0.980}
& \underline{0.988} & 0.965 & \textbf{0.970} & \underline{0.967} \\

& & PhysIR-Splat$^\dagger$
& 0.968 & \underline{0.934} & 0.935 & 0.980
& \underline{0.975} & 0.956 & 0.957 & \textbf{0.990}
& 0.979 & \underline{0.968} & 0.964 \\

& & 3D-GIFs (Ours)
& 0.969 & 0.931 & \textbf{0.956} & \textbf{0.986}
& \textbf{0.977} & \textbf{0.969} & \textbf{0.980} & 0.987
& 0.976 & \textbf{0.970} & \textbf{0.970} \\
\cline{2-14}

& \multirow{4}{*}{MAE ($^\circ$C)$\downarrow$}
& 3DGS$^\dagger$
& \textbf{0.500} & \textbf{0.436} & \underline{0.397} & 0.321
& 2.346 & 0.641 & 0.528 & 0.620
& \textbf{0.261} & \underline{0.226} & 0.628 \\

& & ThermalGaussian (TG)$^\dagger$
& \underline{0.523} & \underline{0.472} & 0.431 & \underline{0.163}
& 1.955 & \underline{0.536} & \textbf{0.387} & \textbf{0.450}
& 0.552 & 0.231 & \underline{0.570} \\

& & PhysIR-Splat$^\dagger$
& 0.543 & 0.500 & 0.451 & 0.166
& \underline{1.902} & 0.778 & 0.605 & \underline{0.452}
& 0.327 & 0.246 & 0.597 \\

& & 3D-GIFs (Ours)
& 0.533 & 0.598 & \textbf{0.320} & \textbf{0.158}
& \textbf{1.569} & \textbf{0.490} & \underline{0.430} & 0.486
& \underline{0.311} & \textbf{0.219} & \textbf{0.511} \\

\hline

\multirow{15}{*}{R}
& \multirow{5}{*}{PSNR$\uparrow$}
& ThermoNeRF
& 19.38 & 16.61 & 17.21 & 23.36
& 19.11 & 19.15 & 20.85 & 20.87
& \textbf{20.73} & 17.53 & 19.48 \\

& & 3DGS$^\dagger$
& 24.83 & 17.29 & 20.53 & 17.43
& \underline{23.17} & 17.77 & 23.42 & 26.74
& \underline{17.12} & 19.22 & 20.75 \\

& & ThermalGaussian (TG)$^\dagger$
& \textbf{25.23} & \textbf{18.36} & \textbf{22.69} & \underline{26.60}
& 23.01 & \underline{22.68} & \underline{24.28} & \textbf{26.77}
& 14.41 & \underline{20.95} & \underline{22.50} \\

& & PhysIR-Splat$^\dagger$
& 24.27 & \underline{18.28} & 15.45 & 23.14
& 21.83 & 20.54 & 19.90 & 26.55
& 15.24 & 20.14 & 20.53 \\

& & 3D-GIFs (Ours)
& \underline{25.14} & 18.06 & \underline{22.40} & \textbf{26.96}
& \textbf{23.28} & \textbf{23.42} & \textbf{24.57} & \underline{26.75}
& 16.02 & \textbf{21.11} & \textbf{22.77} \\
\cline{2-14}

& \multirow{5}{*}{SSIM$\uparrow$}
& ThermoNeRF
& 0.510 & 0.464 & 0.604 & 0.836
& 0.624 & 0.597 & 0.570 & 0.772
& \textbf{0.656} & 0.567 & 0.620 \\

& & 3DGS$^\dagger$
& 0.755 & 0.520 & 0.759 & 0.522
& 0.819 & 0.603 & \underline{0.724} & 0.865
& \underline{0.516} & 0.609 & 0.669 \\

& & ThermalGaussian (TG)$^\dagger$
& \textbf{0.783} & \underline{0.558} & \textbf{0.833} & \underline{0.916}
& \underline{0.844} & \underline{0.776} & \textbf{0.784} & \textbf{0.873}
& 0.442 & \textbf{0.700} & \underline{0.751} \\

& & PhysIR-Splat$^\dagger$
& 0.721 & \textbf{0.581} & 0.606 & 0.843
& 0.806 & 0.693 & 0.648 & \underline{0.872}
& 0.498 & 0.681 & 0.695 \\

& & 3D-GIFs (Ours)
& \underline{0.763} & 0.530 & \underline{0.832} & \textbf{0.918}
& \textbf{0.850} & \textbf{0.780} & \textbf{0.784} & 0.867
& 0.505 & \underline{0.697} & \textbf{0.753} \\
\cline{2-14}

& \multirow{5}{*}{LPIPS$\downarrow$}
& ThermoNeRF
& 0.420 & \underline{0.421} & 0.434 & 0.544
& 0.449 & 0.479 & 0.348 & \textbf{0.309}
& \textbf{0.292} & 0.444 & 0.414 \\

& & 3DGS$^\dagger$
& 0.548 & 0.496 & 0.370 & 0.470
& 0.320 & 0.548 & 0.303 & 0.492
& 0.465 & 0.501 & 0.451 \\

& & ThermalGaussian (TG)$^\dagger$
& \underline{0.271} & \textbf{0.410} & \underline{0.258} & \underline{0.175}
& \underline{0.226} & \underline{0.277} & \underline{0.240} & 0.383
& 0.478 & \underline{0.380} & \underline{0.310} \\

& & PhysIR-Splat$^\dagger$
& 0.360 & 0.442 & 0.502 & 0.296
& 0.311 & 0.407 & 0.431 & 0.409
& 0.532 & 0.478 & 0.417 \\

& & 3D-GIFs (Ours)
& \textbf{0.261} & 0.423 & \textbf{0.237} & \textbf{0.169}
& \textbf{0.218} & \textbf{0.265} & \textbf{0.223} & \underline{0.380}
& \underline{0.419} & \textbf{0.335} & \textbf{0.293} \\

\Xhline{3\arrayrulewidth}
\multicolumn{14}{r}{
\textbf{Bold}: Best, \underline{Underline}: Second-best,
$\dagger$: Reproduced in our environment
}
\end{tabular}
}
\label{table:thermoscenes_result}
\end{table*}

As shown in \tabref{table:thermoscenes_result}, 3D-GIFs achieves the best average thermal PSNR, SSIM, and MAE of 32.73~dB, 0.970, and 0.511$^\circ$C, respectively.
Compared with ThermalGaussian~\cite{lu2024thermalgaussian}, it improves PSNR by 0.59~dB and reduces MAE from 0.570$^\circ$C to 0.511$^\circ$C. 3D-GIFs also outperforms ThermalGaussian in thermal PSNR on 9 of the 10 scenes. The largest improvements are observed in \textit{Melting} ($+2.73$~dB), \textit{Robot} ($+1.43$~dB), and \textit{Spring} ($+1.36$~dB).
For thermal MAE, 3D-GIFs achieves lower error than ThermalGaussian on 6 scenes, with notable reductions on \textit{Spring} ($-0.386^\circ$C), \textit{Melting} ($-0.241^\circ$C), and \textit{Robot} ($-0.111^\circ$C). The reduction on \textit{Spring} is the largest among all scenes, where every method exhibits its highest absolute MAE.

The remaining scenes reveal a limitation shared by all reconstruction-based methods rather than a weakness specific to our design.
On \textit{Melting}, the scene temperature evolves during capture and every 3DGS-based method falls below ThermoNeRF~\cite{hassan2024thermonerf}, whose smoother radiance field averages over the temporal inconsistency.
However, among the RGB-thermal Gaussian methods, 3D-GIFs remains the strongest with 29.81~dB, compared with 29.52~dB for PhysIR-Splat and 27.08~dB for ThermalGaussian. On \textit{Cup}, a large homogeneous background dominates the thermal PSNR and the ranking fluctuates within a narrow range across all methods. These two scenes are also where the static-scene assumption underlying all compared methods is weakest. Our priors neither amplify nor cause this limitation.

For RGB reconstruction, 3D-GIFs obtains the best average PSNR, SSIM, and LPIPS of 22.77~dB, 0.753, and 0.293, respectively.
Compared with ThermalGaussian, RGB PSNR improves by 0.27~dB and LPIPS decreases from 0.310 to 0.293. 3D-GIFs achieves higher RGB PSNR on 6 of the 10 scenes, with the largest gains on \textit{Melting} ($+1.61$~dB), \textit{Winter} ($+0.74$~dB), and \textit{RasPi} ($+0.36$~dB).
PhysIR-Splat remains specialized toward thermal reconstruction and its RGB PSNR falls below that of 3DGS~\cite{kerbl20233d}. In contrast, 3D-GIFs improves both modalities simultaneously.
This supports the shared-geometry design, through which thermal-side regularization benefits the common Gaussian representation.

\section{Qualitative Results}
\label{section:qualitative}

Figures ~\ref{fig:Qualitative_results_winter}--\ref{fig:Qualitative_results_parterre} present qualitative comparisons on the ThermoScenes~\cite{hassan2024thermonerf} and ThermalGaussian~\cite{lu2024thermalgaussian} datasets.
Each figure shows the rendered RGB, thermal, and shared depth maps together with per-pixel error maps against the ground truth, and the yellow boxes highlight the regions where the methods differ most.
In the RGB error maps, blue indicates high error and white indicates low error, while in the thermal error maps, darker red indicates higher error.
Reading the error maps column by column therefore gives an immediate visual ranking, where the method whose maps stay closest to white performs best.

Three consistent observations emerge across both datasets.
First, the thermal error of the baselines concentrates on warm objects and their boundaries, such as the robot body, the heated board, and the eaves of the buildings.
3D-GIFs leaves visibly fainter residuals over the same regions, indicating that the conduction module suppresses the discontinuous temperature estimates of independently optimized Gaussians while preserving sharp thermal transitions.
Second, the RGB error maps of 3D-GIFs remain light in most scenes, whereas PhysIR-Splat repeatedly floods large portions of the frame with blue.
This visualizes the trade-off reported in the quantitative results, where PhysIR-Splat specializes toward thermal reconstruction at the cost of RGB fidelity, and confirms that our thermal-side priors instead benefit both modalities through the shared geometry.
Third, the depth of 3DGS fragments into speckles in most scenes, and the baselines frequently produce blob artifacts or lose object structure in low-texture regions.
3D-GIFs recovers depth that follows the scene layout, which visually supports the role of the depth-aware radiation prior and the joint smoothness regularization in stabilizing the shared geometry.

\subsection{ThermoScenes Dataset}
\label{section:ThermoScenes Dataset}
\Figref{fig:Qualitative_results_winter} shows the \textit{Winter} scene, where the highlighted box covers the dark lower region of the building.
The baselines leave dark red residuals over the boxed region in the thermal error maps, and PhysIR-Splat accumulates severe error over most of the frame in both modalities.
3D-GIFs keeps the boxed region close to white in both error maps and assigns it a consistent depth, whereas the depth of 3DGS breaks into speckles.
\Figref{fig:Qualitative_results_exhibition} shows the \textit{Exhibition} scene, where the box is placed around the roofline against the sky.
The baselines assign incorrect near depth to the sky, so the roof blends into the background in their depth maps, and their thermal error maps show broad red residuals over the building.
3D-GIFs separates the roofline from the sky with a clean horizon in the shared depth and reduces the residuals along the eaves.
On the \textit{Robot} scene (\figref{fig:Qualitative_results_robot}), the box encloses the robot display and its warm body.
The RGB rendering of PhysIR-Splat degrades severely and floods the frame with blue error, and ThermalGaussian leaves strong red residuals over the warm body.
3D-GIFs reconstructs the display legibly, keeps the thermal residual over the body faint, and recovers a crisp robot silhouette against a clean background in the depth map, while the baselines surround the robot with speckle noise.
On the \textit{RasPi} scene (\figref{fig:Qualitative_results_raspberrypi}), the box encloses the heated board.
PhysIR-Splat produces an elevated thermal background with blotchy red residuals and loses the board structure entirely in its depth, and 3DGS blurs the surrounding objects.
3D-GIFs preserves the extent of the hot components, keeps the background error low, and retains the board geometry on a smooth desk plane.

\subsection{ThermalGaussian Dataset}
\label{section:ThermalGaussian Dataset}
On the \textit{Building} scene (\figref{fig:Qualitative_results_building}), the box covers the tree standing in front of the facade.
3DGS produces a large floater that occludes part of the view and a corresponding hole artifact in its depth, and the baselines accumulate blue RGB error along the trunk and branches together with red thermal residuals on the facade.
3D-GIFs reconstructs the tree against the facade in both modalities and produces the most structured depth among the compared methods.
On the \textit{LandScape} scene (\figref{fig:Qualitative_results_landscape}), the box encloses the cool background structure behind the foliage, and the scene contains heat sources over a wide depth range.
The baselines bleed the boxed structure into the surrounding vegetation and leave concentrated dark red residuals around it, and their depth maps lose the scene layout.
3D-GIFs separates the tree layers at distinct depths and confines the thermal response of the background structure, which directly reflects the depth-aware radiation prior supplying geometric supervision where the thermal texture is insufficient.
On the \textit{Parterre} scene (\figref{fig:Qualitative_results_parterre}), the box is placed on the ground beneath the stone vase.
ThermalGaussian leaves blue smudges in the boxed region of the RGB error map and produces depth artifacts under the vase, and 3DGS covers the ground with speckled depth noise and red thermal residuals around the flowers.
3D-GIFs keeps the boxed region clean in both error maps and recovers the vase above a smooth ground plane.

\section{Computational Costs}
\label{section:Computational Costs}

\begin{table}[t!]
\centering
\caption{
\textbf{Computational costs on the ThermalGaussian dataset.}
Results are averaged over 10 scenes using a single RTX 4090.
}
\resizebox{\linewidth}{!}{
\renewcommand{\arraystretch}{1.15}
\begin{tabular}{l|ccc|c}
\Xhline{3\arrayrulewidth}
\multirow{2}{*}{Method}
& \multicolumn{3}{c|}{Model Cost}
& \multirow{2}{*}{FPS$\uparrow$} \\
\cline{2-4}
& \#GS (K)$\downarrow$
& Storage (MB)$\downarrow$
& VRAM (MB)$\downarrow$
& \\
\hline\hline

ThermalGaussian
& 326
& 143.6
& \textbf{1,166}
& \textbf{705} \\

PhysIR-Splat
& \textbf{138}
& \textbf{65.0}
& \underline{3,269}
& \underline{443} \\
\hline

3D-GIFs (Ours)
& \underline{177}
& \underline{77.7}
& 3,500
& 236 \\

\Xhline{3\arrayrulewidth}
\multicolumn{5}{r}{\textbf{Bold}: Best, \underline{Underline}: Second-best}
\end{tabular}
}
\label{tab:computation_costs}
\end{table}
\Tabref{tab:computation_costs} compares computational costs averaged over the 10 ThermalGaussian scenes on a single RTX 4090.
3D-GIFs uses 46\% fewer Gaussians than ThermalGaussian (177K vs. 326K) and requires correspondingly lower storage (77.7~MB vs. 143.6~MB).
The shared-geometry design with absolute-gradient densification~\cite{ye2024absgs} avoids the duplicated growth of modality-specific Gaussians.
Rendering VRAM is higher than ThermalGaussian because our pipeline maintains additional physics-related buffers, similar to PhysIR-Splat.
Compared with PhysIR-Splat, the increase in rendering VRAM remains modest (3,500~MB vs. 3,269~MB).
Rendering operates at 236 FPS and preserves real-time applicability.
For training, 3D-GIFs takes 42.9~min per scene on average, compared with 34.9~min for Base. The radiation loss and the uncertainty map are used only during training.
%
Consequently, the accuracy gains reported in the main paper are obtained without materially increasing model size, and the storage reduction over ThermalGaussian benefits deployment on memory-constrained platforms.

\begin{figure*}[ht!]
\centering
\setlength{\tabcolsep}{0.7pt}
\renewcommand{\arraystretch}{0.1}

\begin{tabular}{
@{}
>{\centering\arraybackslash}m{0.022\textwidth}
>{\centering\arraybackslash}m{0.19\textwidth}
>{\centering\arraybackslash}m{0.19\textwidth}
>{\centering\arraybackslash}m{0.19\textwidth}
>{\centering\arraybackslash}m{0.19\textwidth}
>{\centering\arraybackslash}m{0.19\textwidth}
@{}
}
&
\footnotesize 3DGS &
\footnotesize ThermalGaussian &
\footnotesize PhysIR-Splat &
\footnotesize 3D-GIFs (Ours) &
\footnotesize Ground Truth
\\[1mm]

\rotatebox[origin=c]{90}{\footnotesize RGB}
&
\includegraphics[width=\linewidth]
{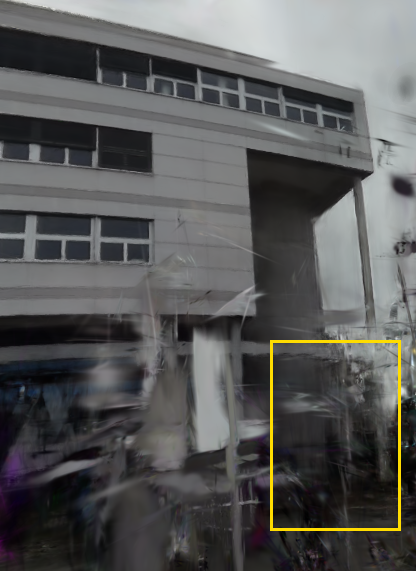}
&
\includegraphics[width=\linewidth]
{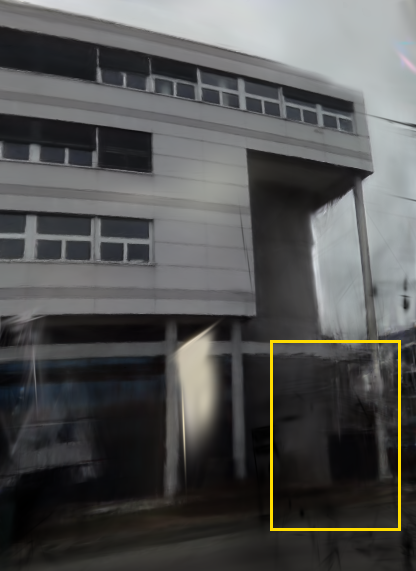}
&
\includegraphics[width=\linewidth]
{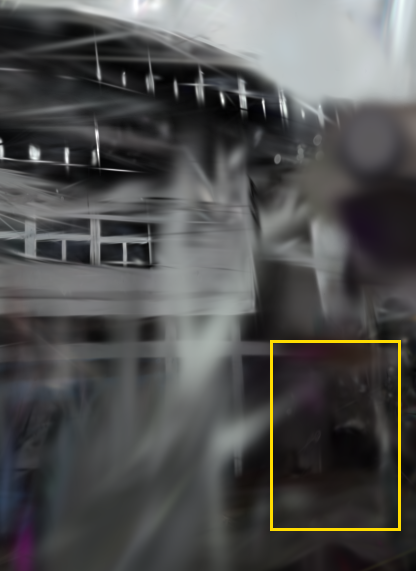}
&
\includegraphics[width=\linewidth]
{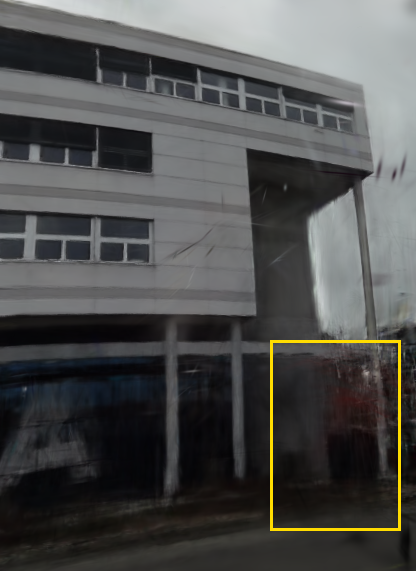}
&
\includegraphics[width=\linewidth]
{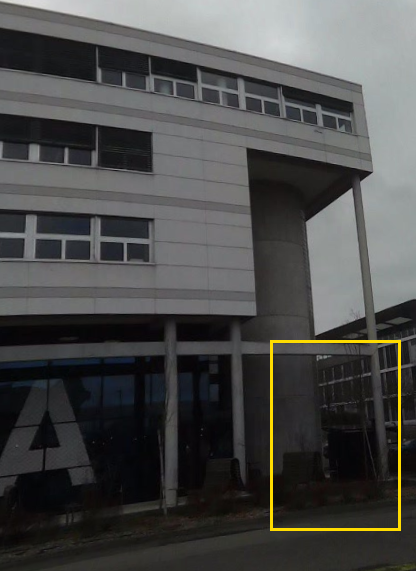}
\\[0.5mm]

\rotatebox[origin=c]{90}{\footnotesize RGB Diff}
&
\includegraphics[width=\linewidth]
{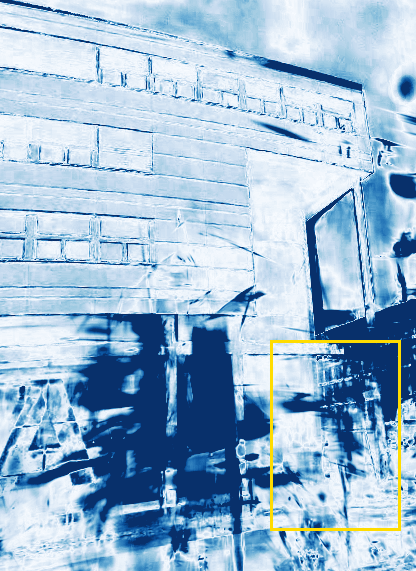}
&
\includegraphics[width=\linewidth]
{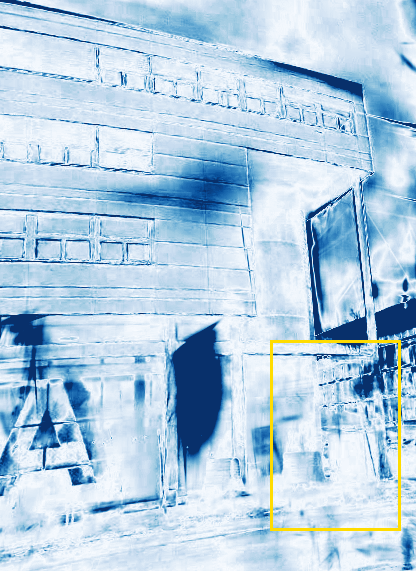}
&
\includegraphics[width=\linewidth]
{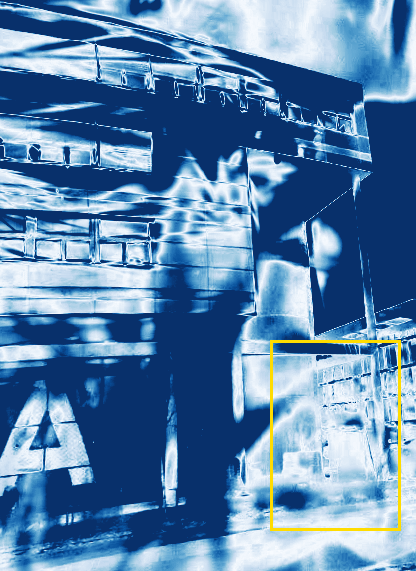}
&
\includegraphics[width=\linewidth]
{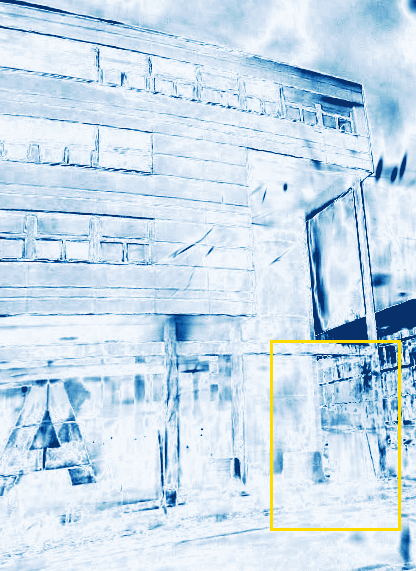}
&
\includegraphics[width=\linewidth]
{images/Compare/Thermoscnes/building_winter/GT_rgb.png}
\\[0.5mm]

\rotatebox[origin=c]{90}{\footnotesize Thermal}
&
\includegraphics[width=\linewidth]
{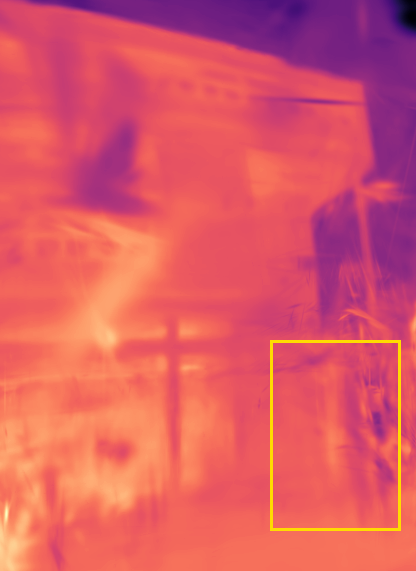}
&
\includegraphics[width=\linewidth]
{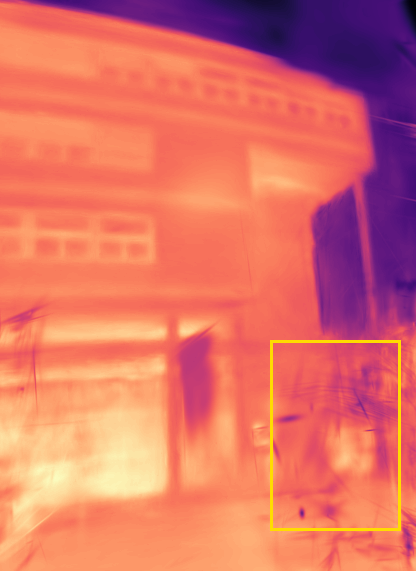}
&
\includegraphics[width=\linewidth]
{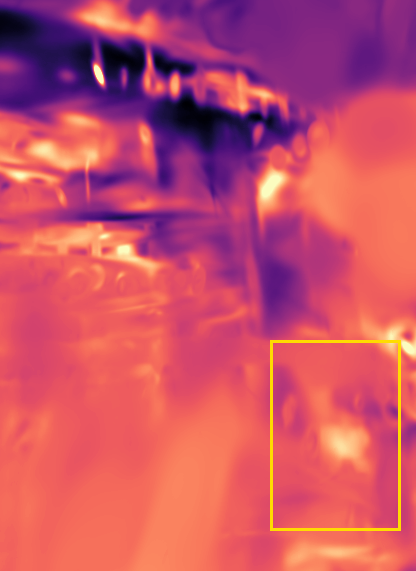}
&
\includegraphics[width=\linewidth]
{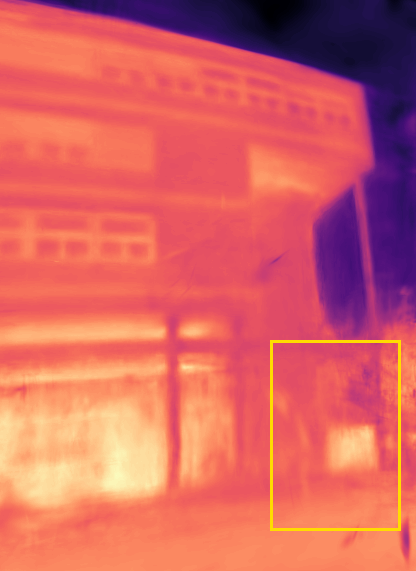}
&
\includegraphics[width=\linewidth]
{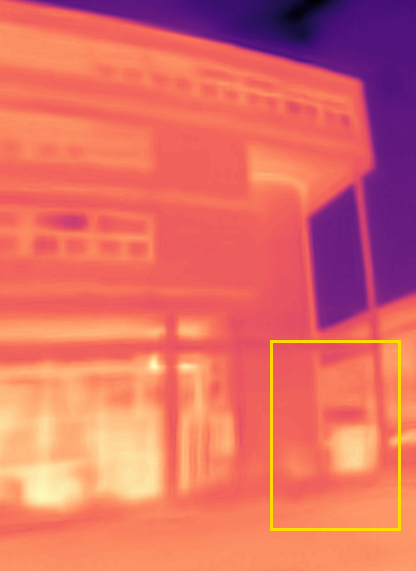}
\\[0.5mm]

\rotatebox[origin=c]{90}{\footnotesize Thermal Diff}
&
\includegraphics[width=\linewidth]
{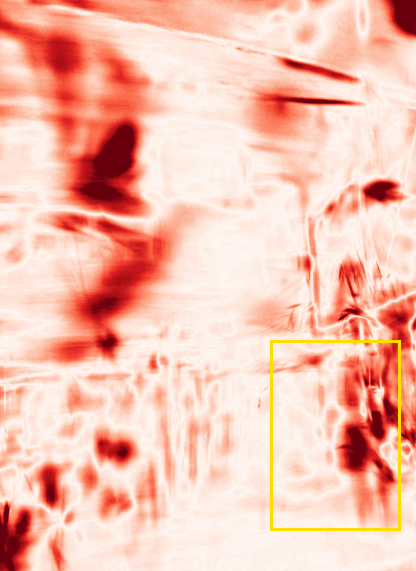}
&
\includegraphics[width=\linewidth]
{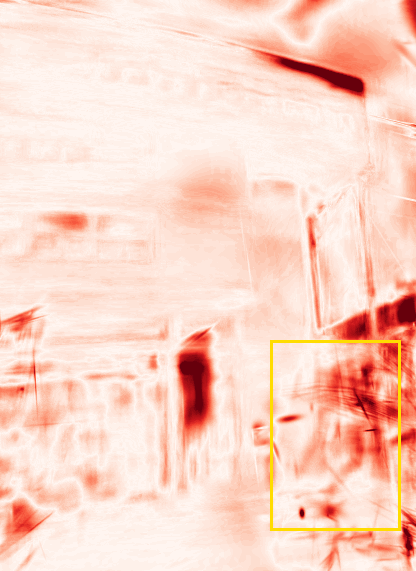}
&
\includegraphics[width=\linewidth]
{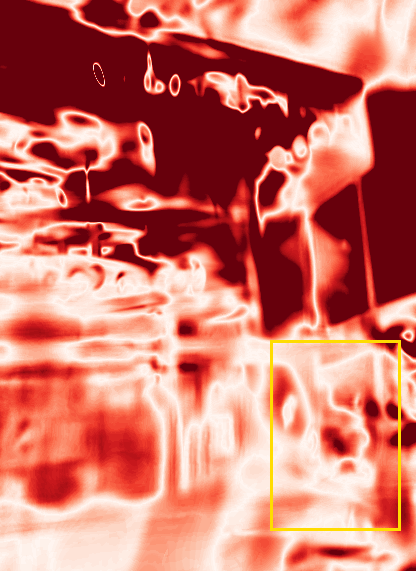}
&
\includegraphics[width=\linewidth]
{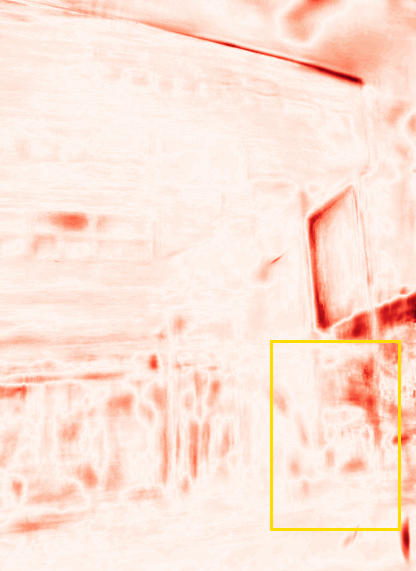}
&
\includegraphics[width=\linewidth]
{images/Compare/Thermoscnes/building_winter/GT_thermal.png}
\\[0.5mm]

\rotatebox[origin=c]{90}{\footnotesize Depth}
&
\includegraphics[width=\linewidth]
{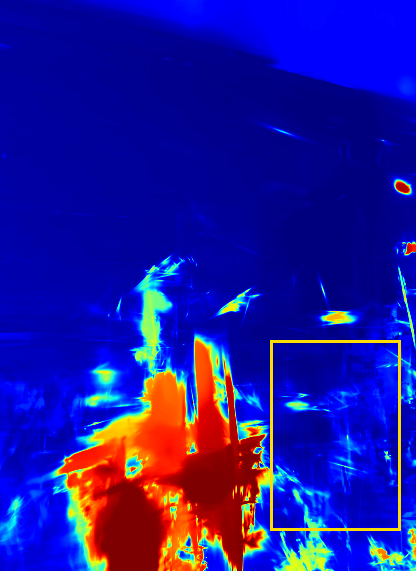}
&
\includegraphics[width=\linewidth]
{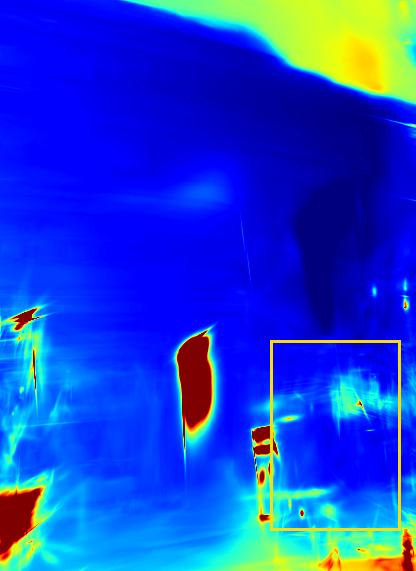}
&
\includegraphics[width=\linewidth]
{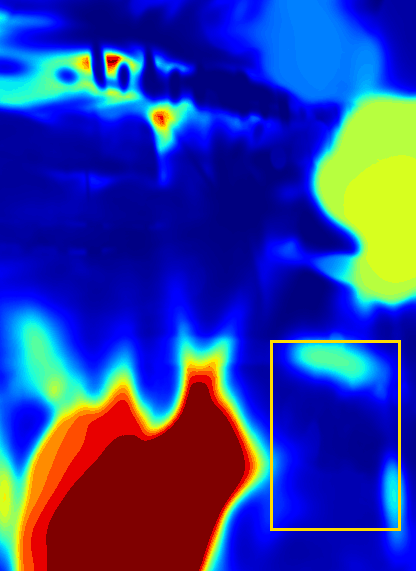}
&
\includegraphics[width=\linewidth]
{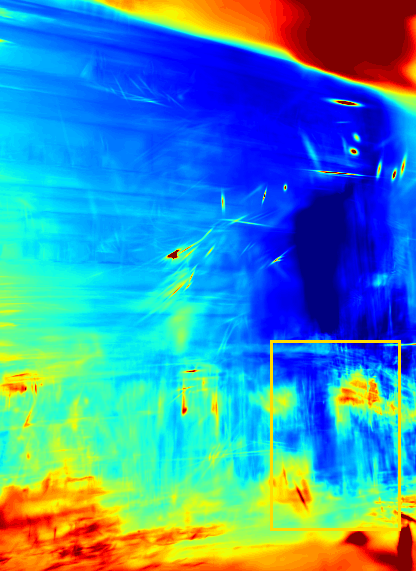}
&
\includegraphics[width=\linewidth]
{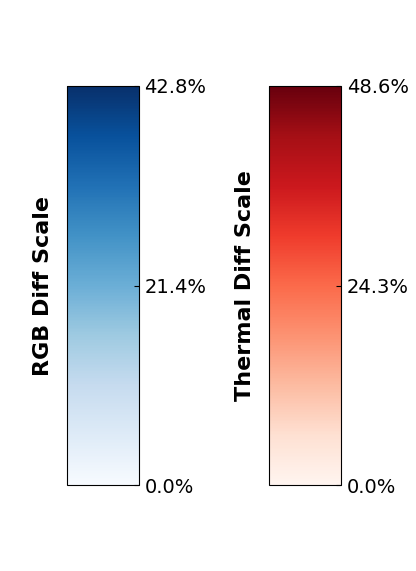}
\\[0.5mm]

\end{tabular}
\caption{
\textbf{Qualitative comparison on the Winter scene of the ThermoScenes dataset.}
Yellow boxes mark the regions discussed in the text. In the Diff rows, darker blue (RGB) or darker red (thermal) indicates larger error.
}
\label{fig:Qualitative_results_winter}
\end{figure*}

\begin{figure*}[ht!]
\centering
\setlength{\tabcolsep}{0.7pt}
\renewcommand{\arraystretch}{0.1}

\begin{tabular}{
@{}
>{\centering\arraybackslash}m{0.022\textwidth}
>{\centering\arraybackslash}m{0.19\textwidth}
>{\centering\arraybackslash}m{0.19\textwidth}
>{\centering\arraybackslash}m{0.19\textwidth}
>{\centering\arraybackslash}m{0.19\textwidth}
>{\centering\arraybackslash}m{0.19\textwidth}
@{}
}
&
\footnotesize 3DGS &
\footnotesize ThermalGaussian &
\footnotesize PhysIR-Splat &
\footnotesize 3D-GIFs (Ours) &
\footnotesize Ground Truth
\\[1mm]

\rotatebox[origin=c]{90}{\footnotesize RGB}
&
\includegraphics[width=\linewidth]
{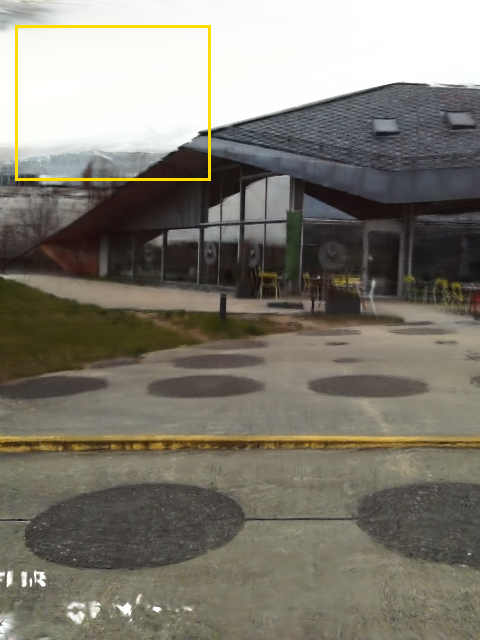}
&
\includegraphics[width=\linewidth]
{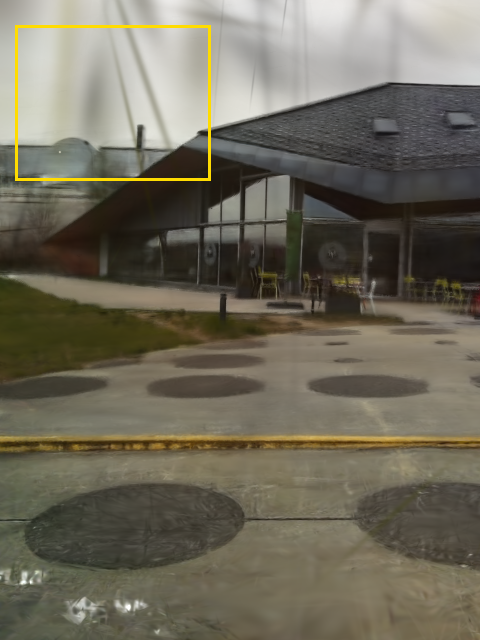}
&
\includegraphics[width=\linewidth]
{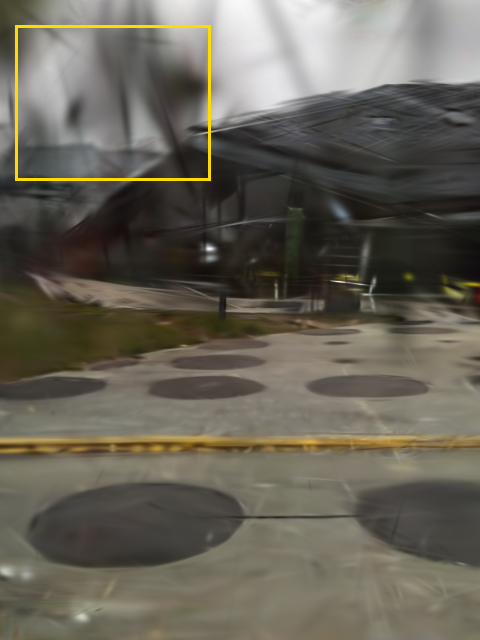}
&
\includegraphics[width=\linewidth]
{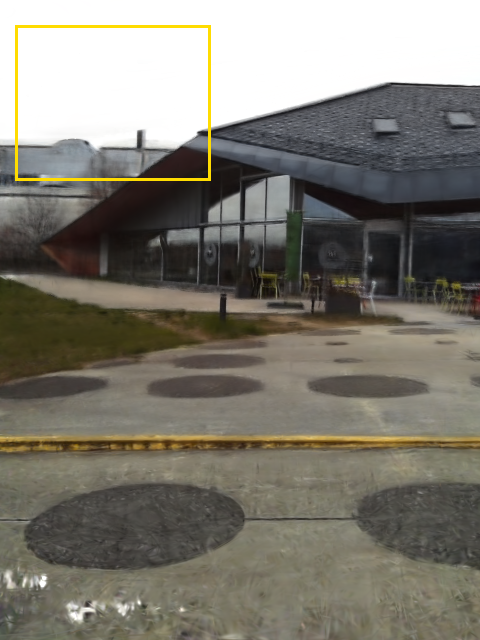}
&
\includegraphics[width=\linewidth]
{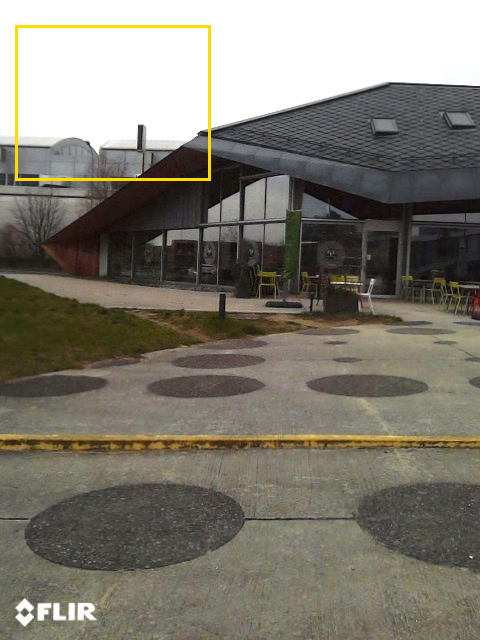}
\\[0.5mm]

\rotatebox[origin=c]{90}{\footnotesize RGB Diff}
&
\includegraphics[width=\linewidth]
{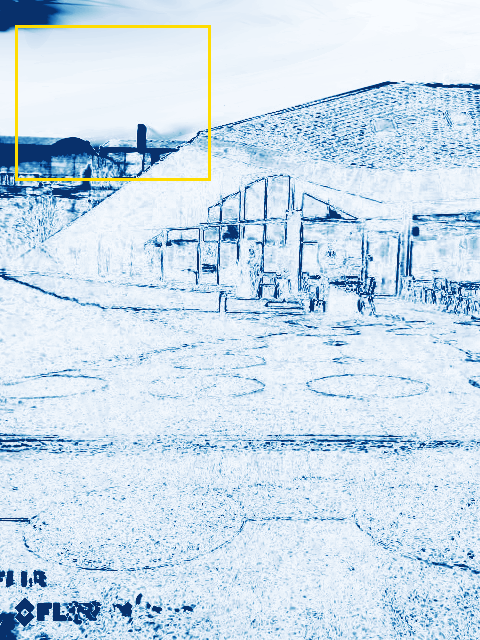}
&
\includegraphics[width=\linewidth]
{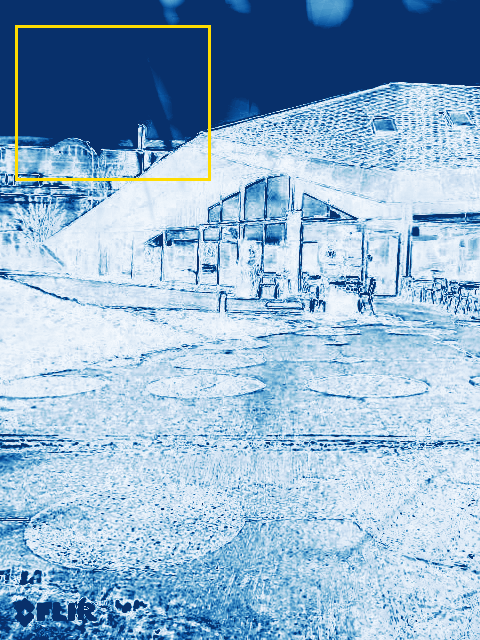}
&
\includegraphics[width=\linewidth]
{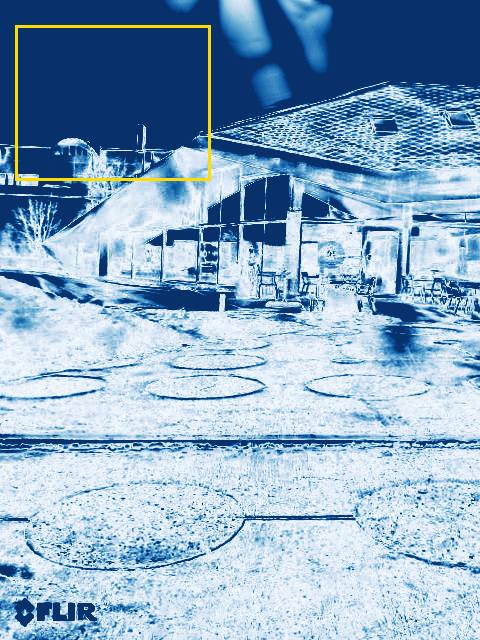}
&
\includegraphics[width=\linewidth]
{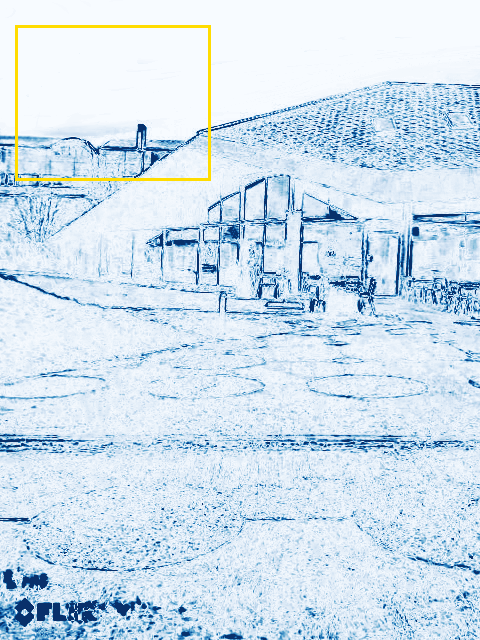}
&
\includegraphics[width=\linewidth]
{images/Compare/Thermoscnes/building_exhibition/GT_rgb.png}
\\[0.5mm]

\rotatebox[origin=c]{90}{\footnotesize Thermal}
&
\includegraphics[width=\linewidth]
{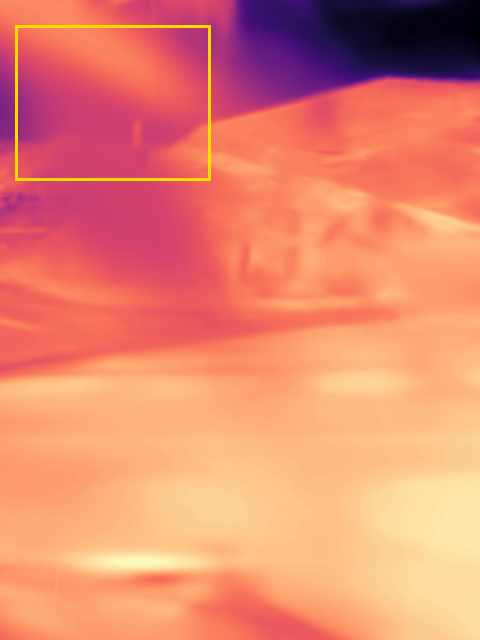}
&
\includegraphics[width=\linewidth]
{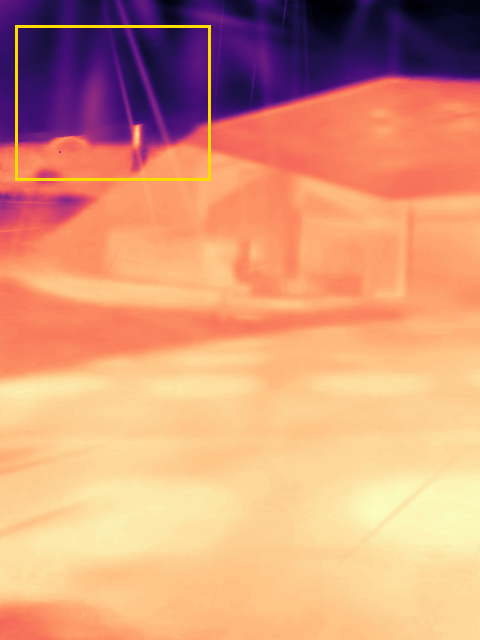}
&
\includegraphics[width=\linewidth]
{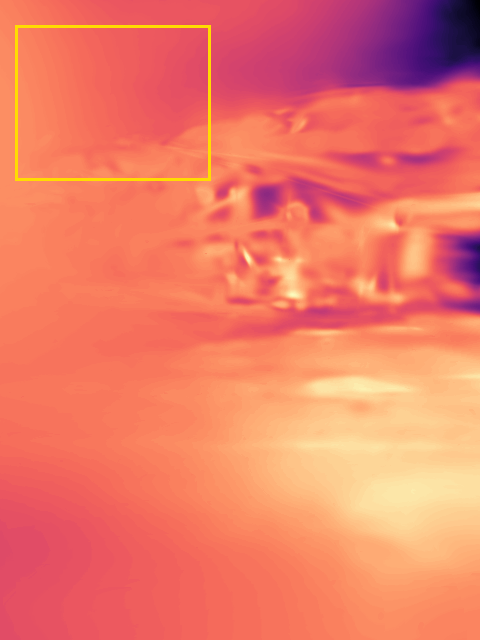}
&
\includegraphics[width=\linewidth]
{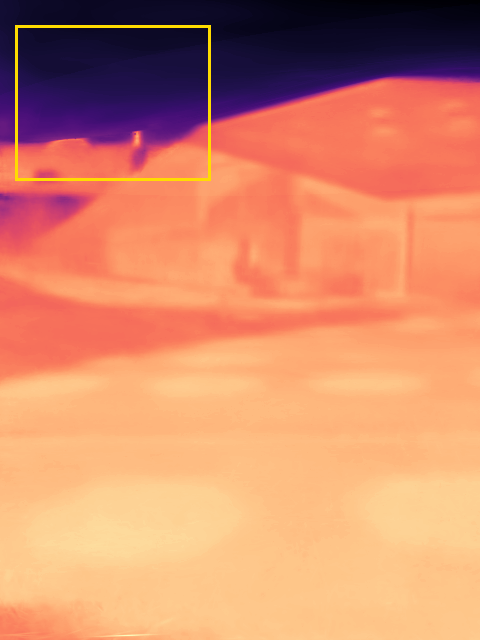}
&
\includegraphics[width=\linewidth]
{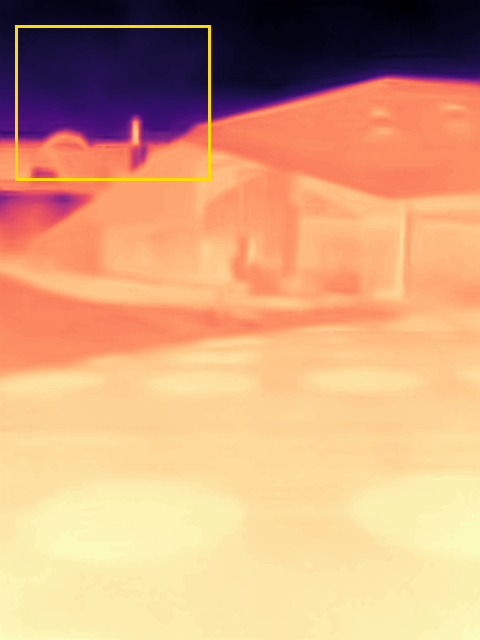}
\\[0.5mm]

\rotatebox[origin=c]{90}{\footnotesize Thermal Diff}
&
\includegraphics[width=\linewidth]
{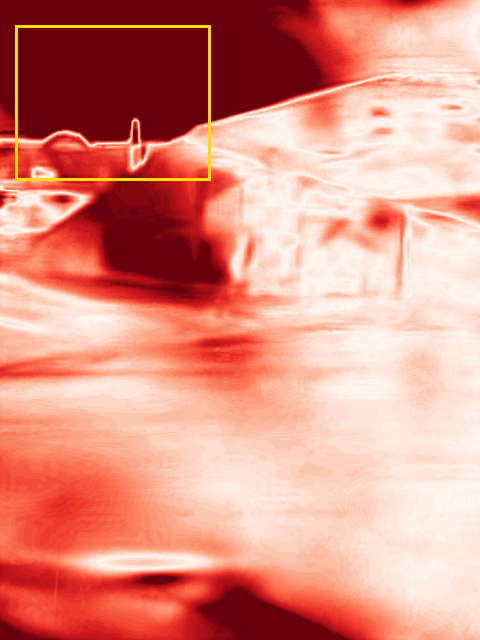}
&
\includegraphics[width=\linewidth]
{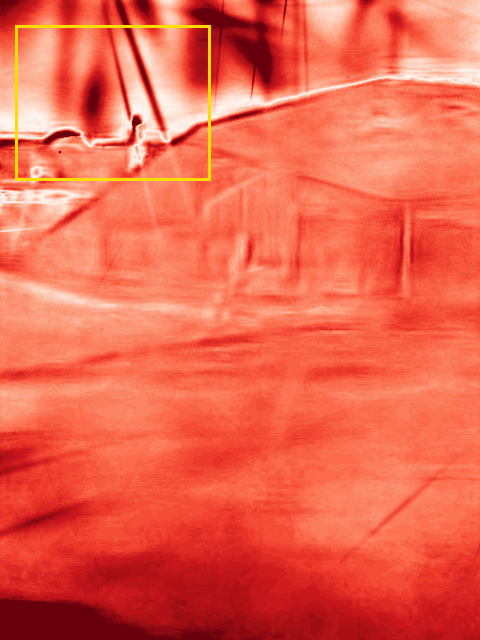}
&
\includegraphics[width=\linewidth]
{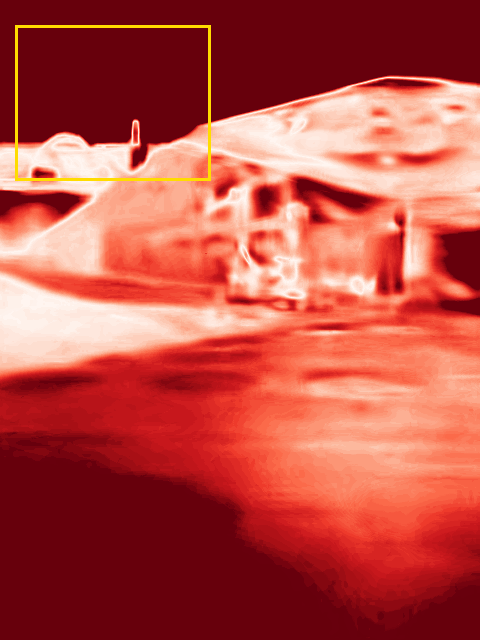}
&
\includegraphics[width=\linewidth]
{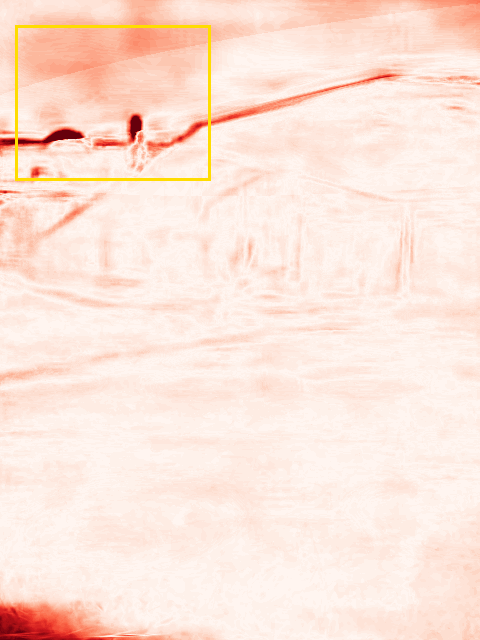}
&
\includegraphics[width=\linewidth]
{images/Compare/Thermoscnes/building_exhibition/GT_thermal.png}
\\[0.5mm]

\rotatebox[origin=c]{90}{\footnotesize Depth}
&
\includegraphics[width=\linewidth]
{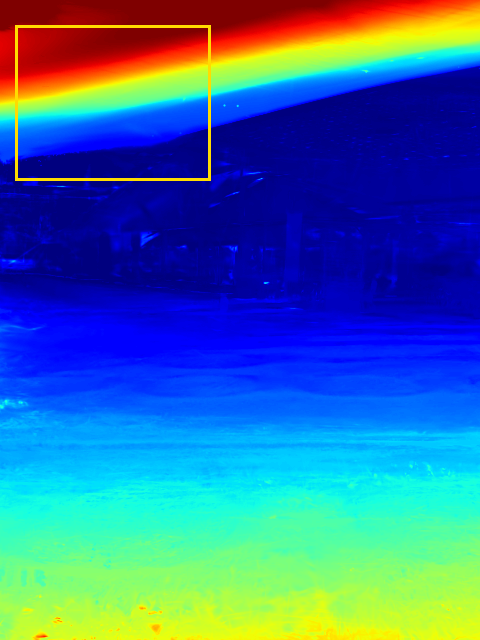}
&
\includegraphics[width=\linewidth]
{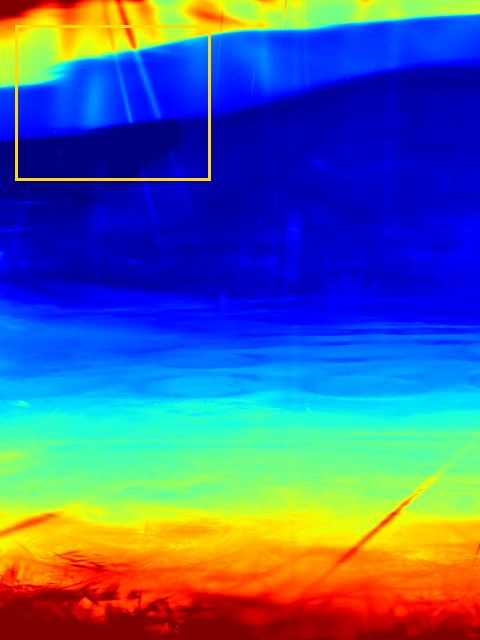}
&
\includegraphics[width=\linewidth]
{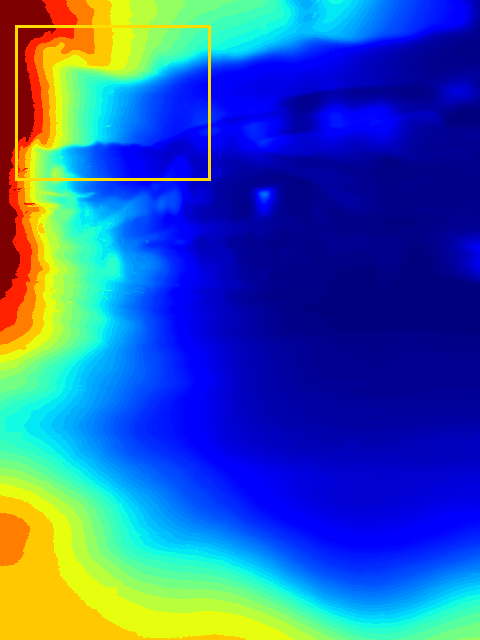}
&
\includegraphics[width=\linewidth]
{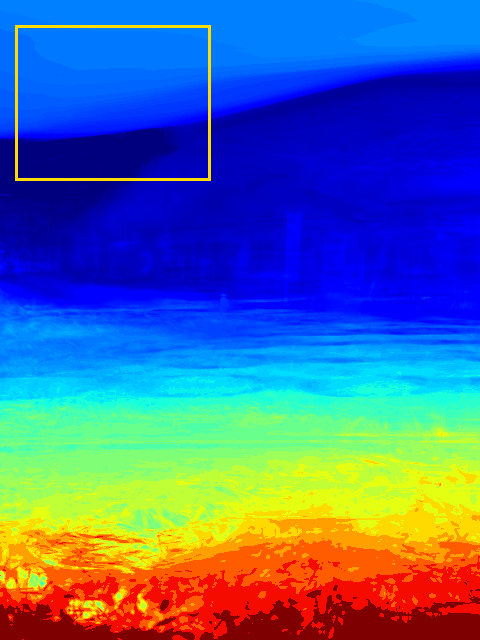}
&
\includegraphics[width=\linewidth]
{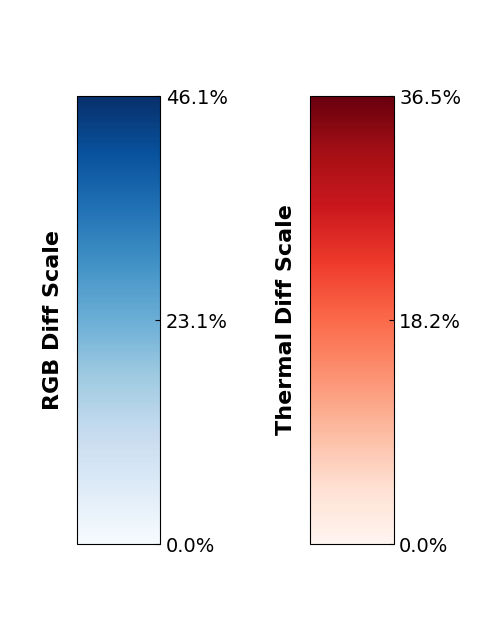}
\\[0.5mm]

\end{tabular}
\caption{
\textbf{Qualitative comparison on the Exhibition (building) scene of the ThermoScenes dataset.}
Yellow boxes mark the regions discussed in the text. In the Diff rows, darker blue (RGB) or darker red (thermal) indicates larger error.
}
\label{fig:Qualitative_results_exhibition}
\end{figure*}

\begin{figure*}[ht!]
\centering
\setlength{\tabcolsep}{0.7pt}
\renewcommand{\arraystretch}{0.1}

\begin{tabular}{
@{}
>{\centering\arraybackslash}m{0.022\textwidth}
>{\centering\arraybackslash}m{0.19\textwidth}
>{\centering\arraybackslash}m{0.19\textwidth}
>{\centering\arraybackslash}m{0.19\textwidth}
>{\centering\arraybackslash}m{0.19\textwidth}
>{\centering\arraybackslash}m{0.19\textwidth}
@{}
}
&
\footnotesize 3DGS &
\footnotesize ThermalGaussian &
\footnotesize PhysIR-Splat &
\footnotesize 3D-GIFs (Ours) &
\footnotesize Ground Truth
\\[1mm]

\rotatebox[origin=c]{90}{\footnotesize RGB}
&
\includegraphics[width=\linewidth]
{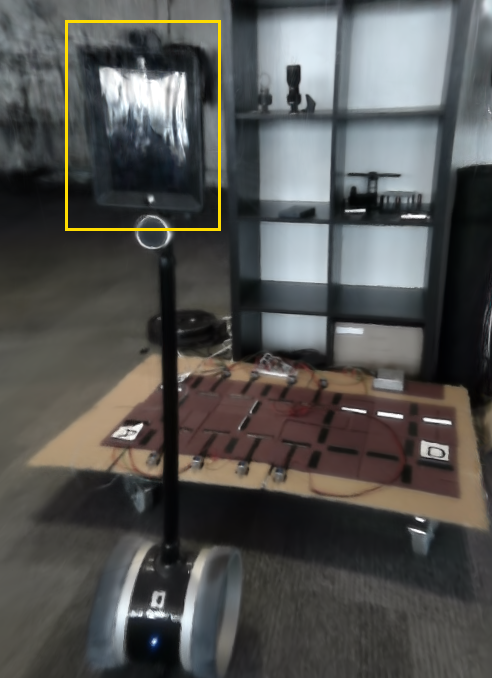}
&
\includegraphics[width=\linewidth]
{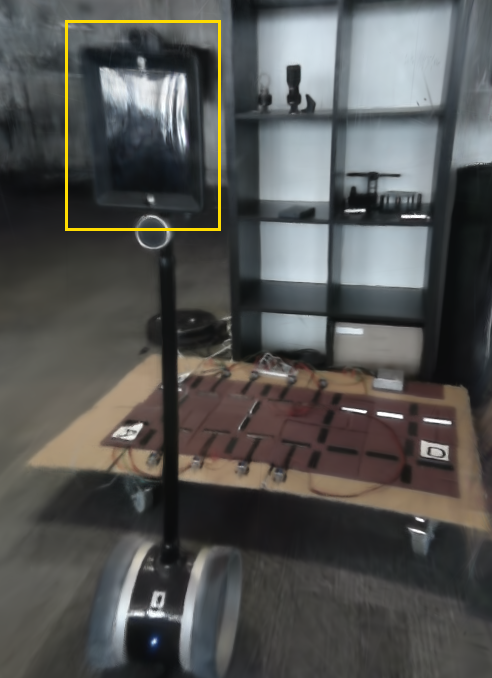}
&
\includegraphics[width=\linewidth]
{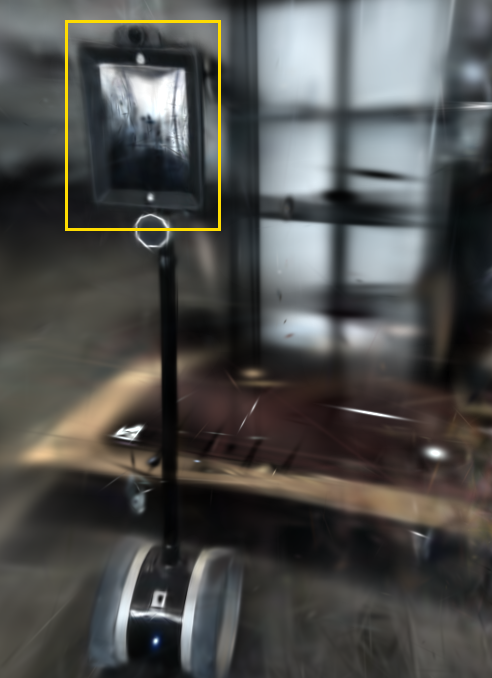}
&
\includegraphics[width=\linewidth]
{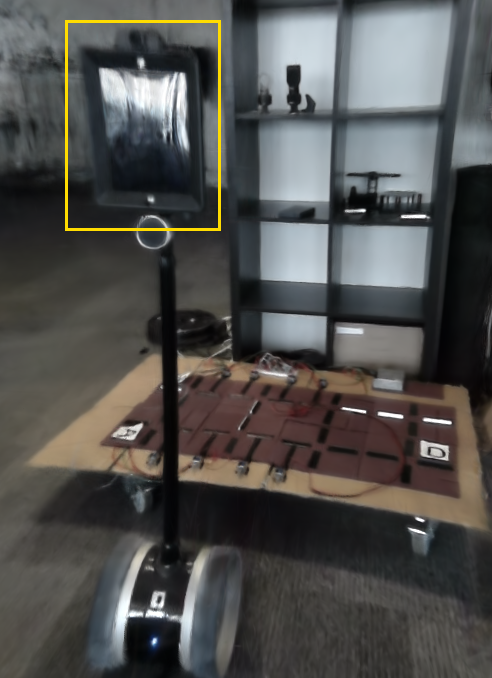}
&
\includegraphics[width=\linewidth]
{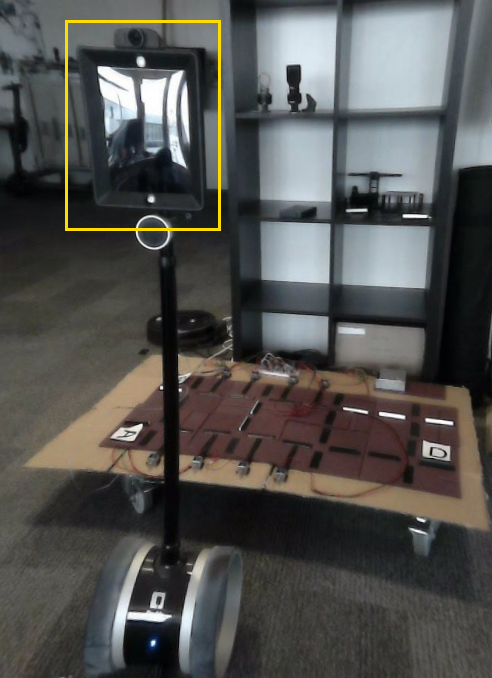}
\\[0.5mm]

\rotatebox[origin=c]{90}{\footnotesize RGB Diff}
&
\includegraphics[width=\linewidth]
{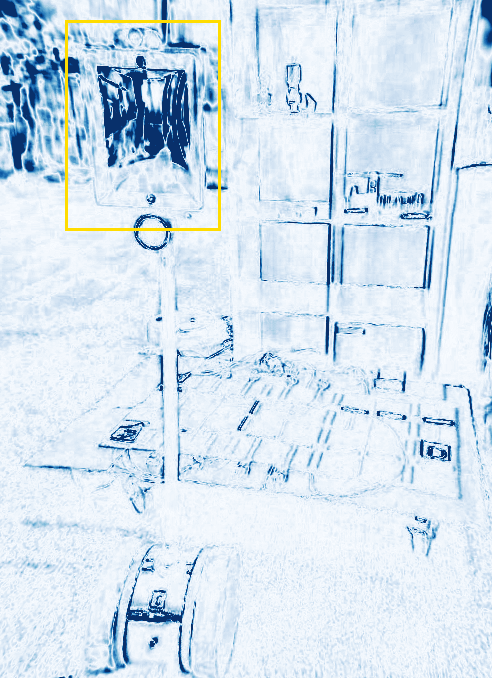}
&
\includegraphics[width=\linewidth]
{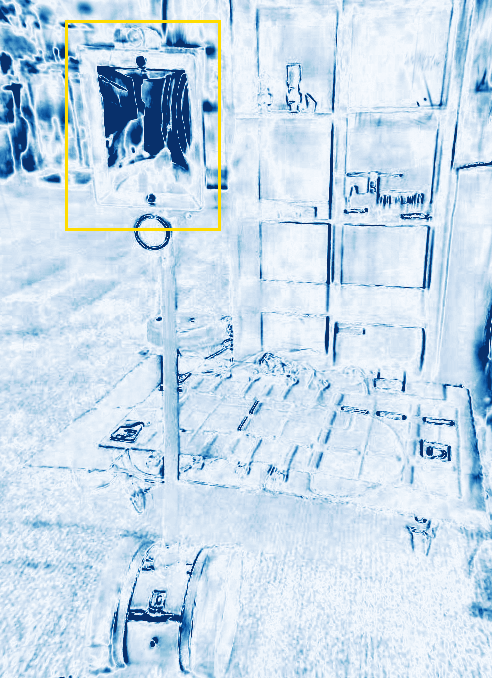}
&
\includegraphics[width=\linewidth]
{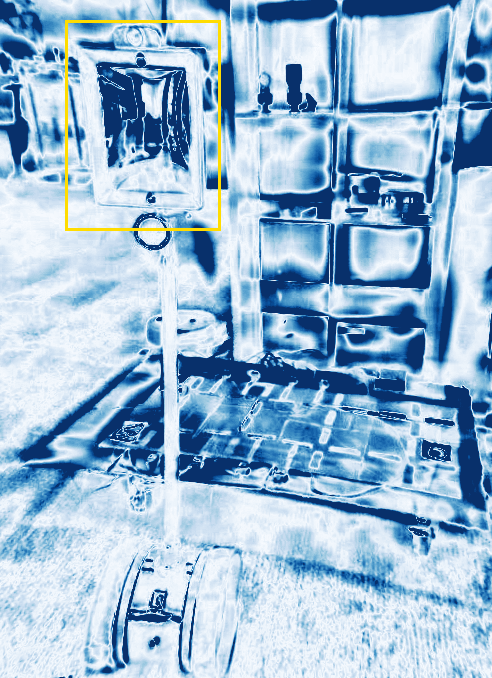}
&
\includegraphics[width=\linewidth]
{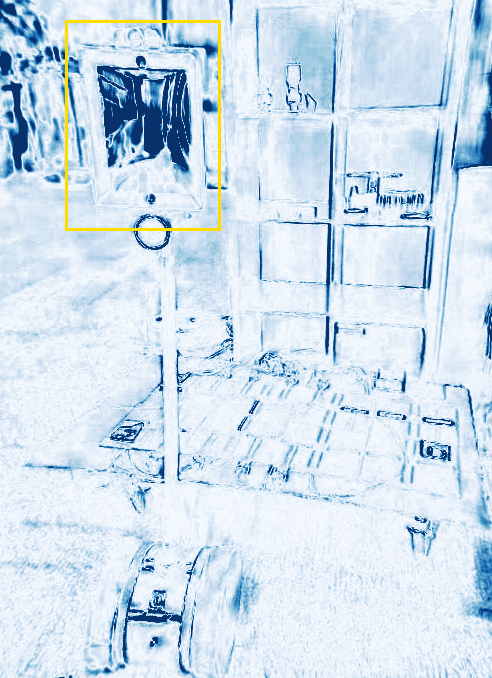}
&
\includegraphics[width=\linewidth]
{images/Compare/Thermoscnes/double_robot/GT_rgb.png}
\\[0.5mm]

\rotatebox[origin=c]{90}{\footnotesize Thermal}
&
\includegraphics[width=\linewidth]
{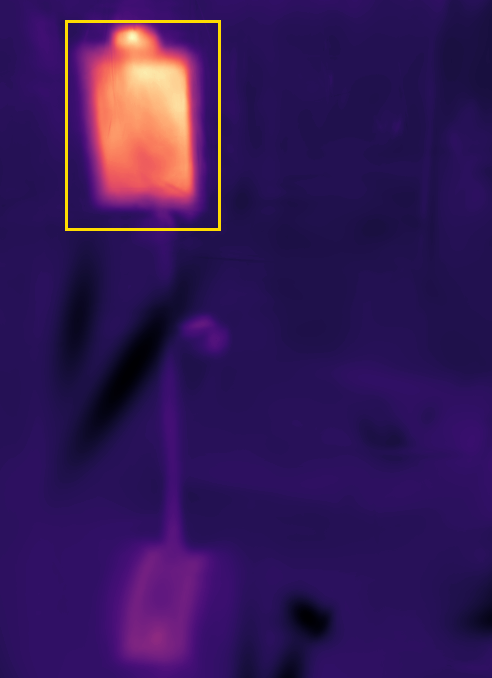}
&
\includegraphics[width=\linewidth]
{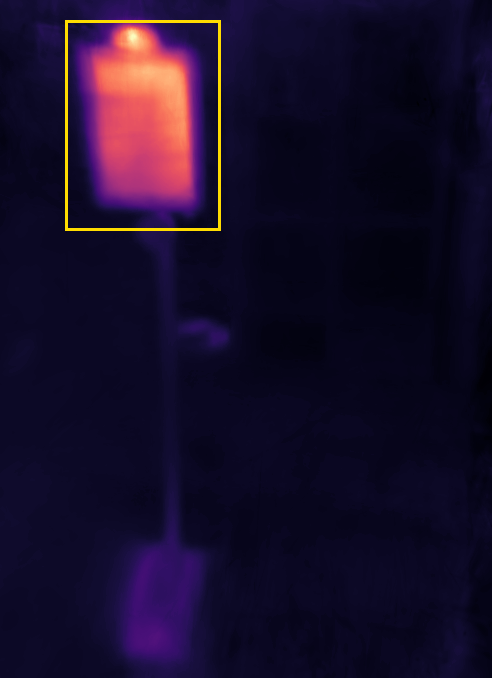}
&
\includegraphics[width=\linewidth]
{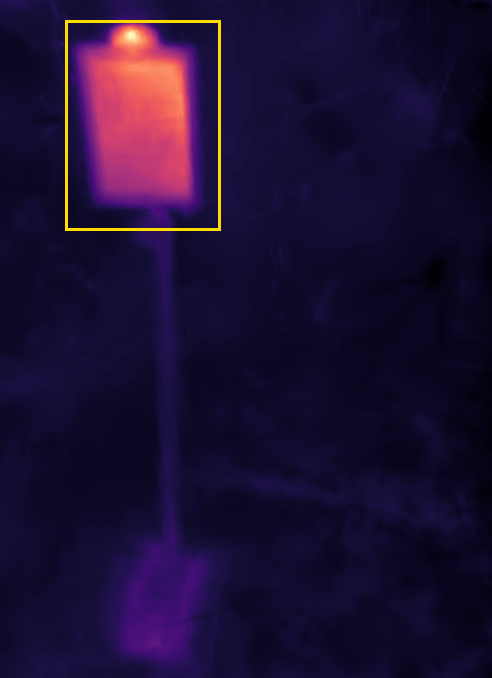}
&
\includegraphics[width=\linewidth]
{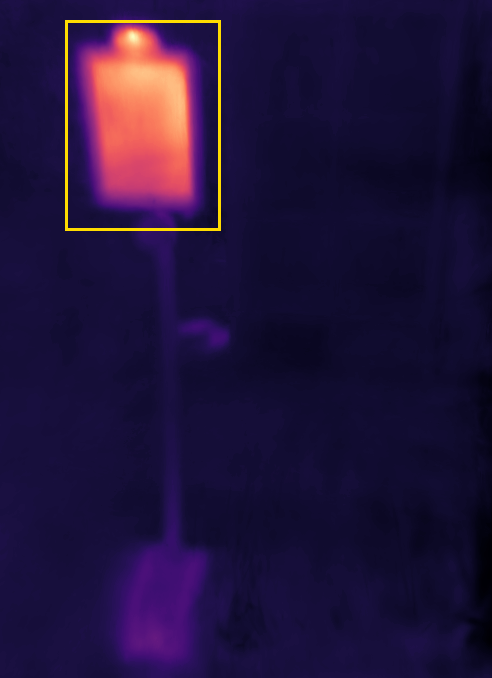}
&
\includegraphics[width=\linewidth]
{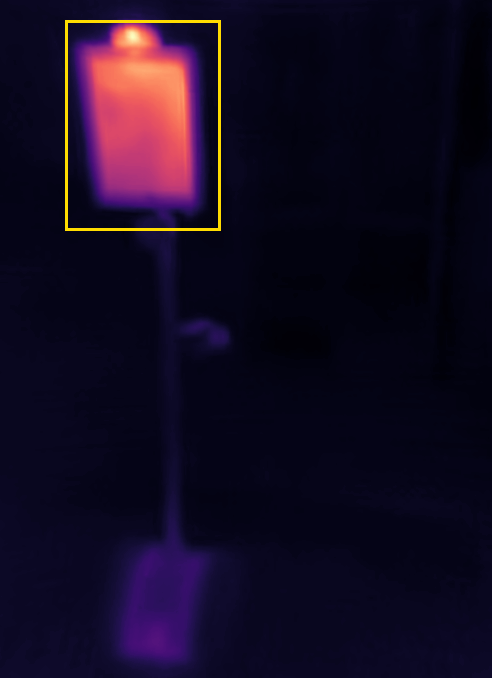}
\\[0.5mm]

\rotatebox[origin=c]{90}{\footnotesize Thermal Diff}
&
\includegraphics[width=\linewidth]
{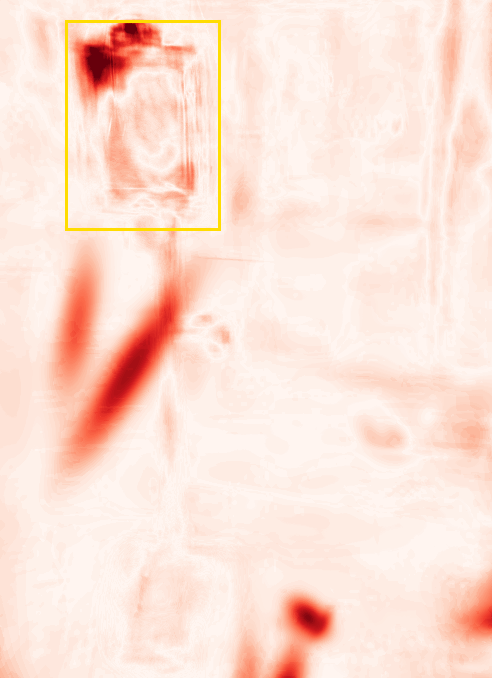}
&
\includegraphics[width=\linewidth]
{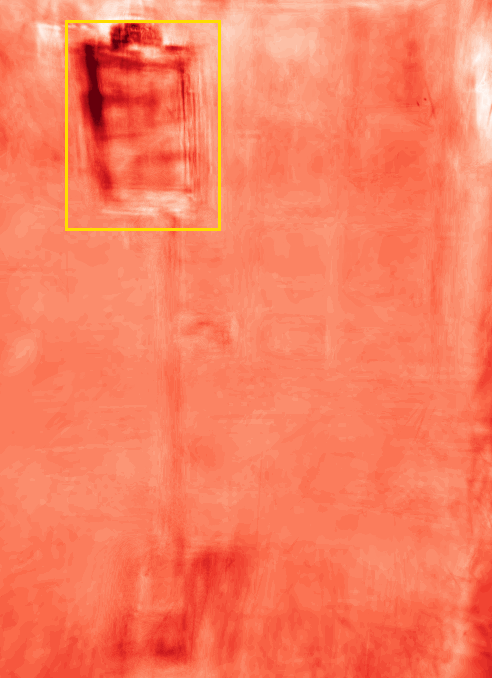}
&
\includegraphics[width=\linewidth]
{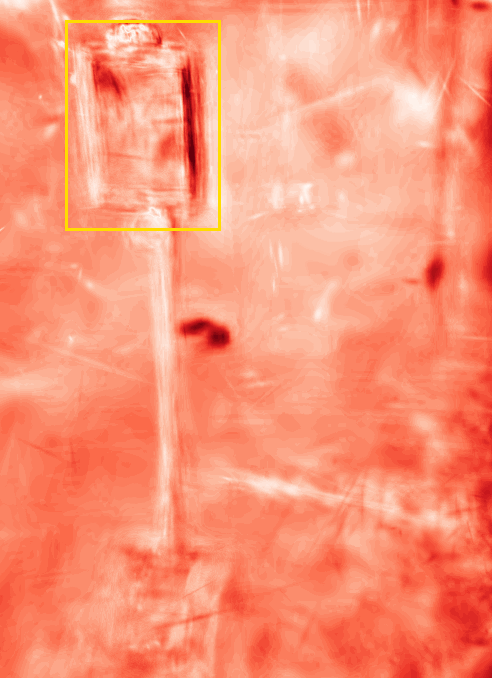}
&
\includegraphics[width=\linewidth]
{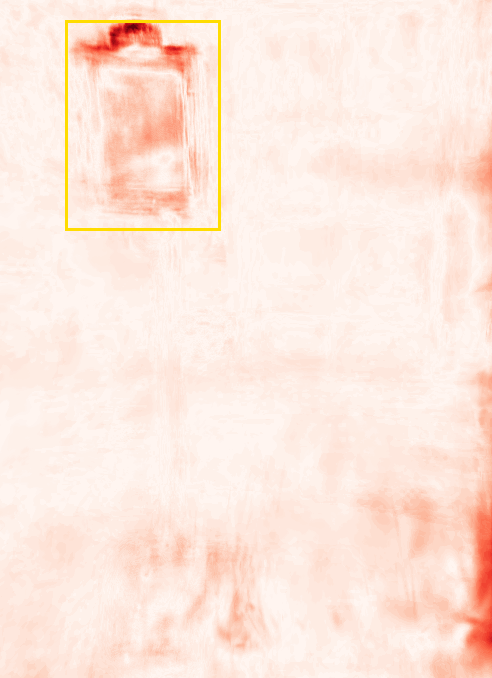}
&
\includegraphics[width=\linewidth]
{images/Compare/Thermoscnes/double_robot/GT_thermal.png}
\\[0.5mm]

\rotatebox[origin=c]{90}{\footnotesize Depth}
&
\includegraphics[width=\linewidth]
{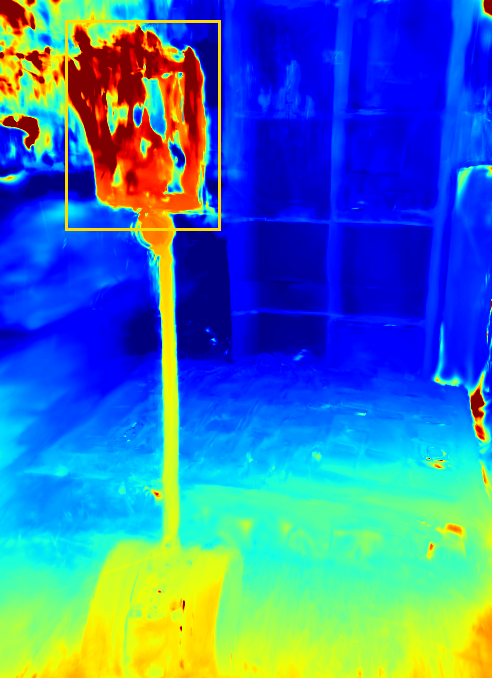}
&
\includegraphics[width=\linewidth]
{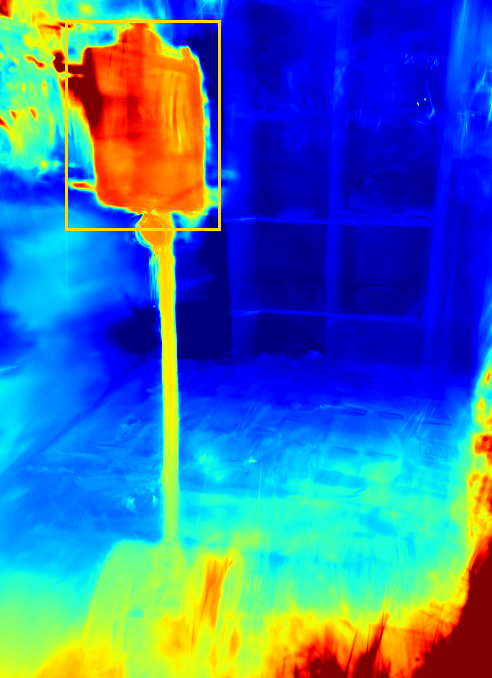}
&
\includegraphics[width=\linewidth]
{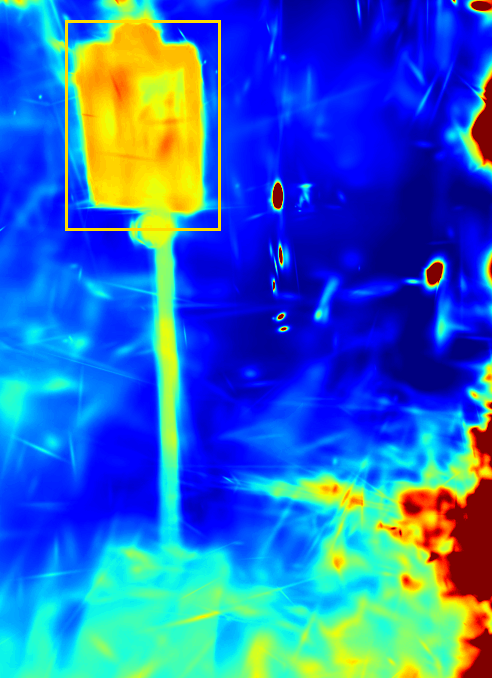}
&
\includegraphics[width=\linewidth]
{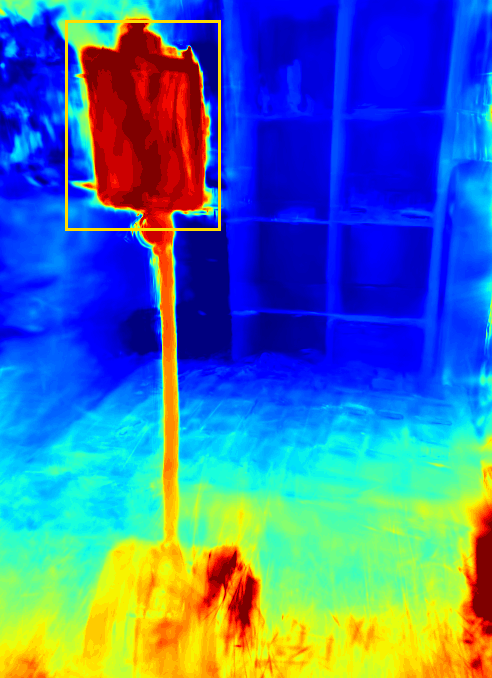}
&
\includegraphics[width=\linewidth]
{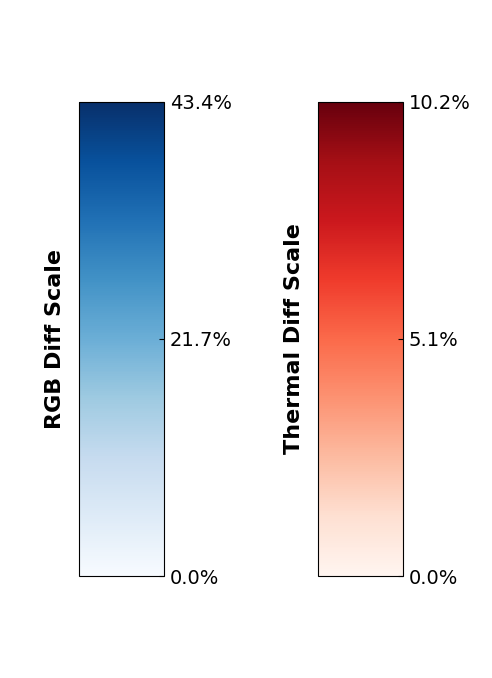}
\\[0.5mm]

\end{tabular}
\caption{
\textbf{Qualitative comparison on the Robot scene of the ThermoScenes dataset.}
Yellow boxes mark the regions discussed in the text. In the Diff rows, darker blue (RGB) or darker red (thermal) indicates larger error.
}
\label{fig:Qualitative_results_robot}
\end{figure*}

\begin{figure*}[ht!]
\centering
\setlength{\tabcolsep}{0.7pt}
\renewcommand{\arraystretch}{0.1}

\begin{tabular}{
@{}
>{\centering\arraybackslash}m{0.022\textwidth}
>{\centering\arraybackslash}m{0.19\textwidth}
>{\centering\arraybackslash}m{0.19\textwidth}
>{\centering\arraybackslash}m{0.19\textwidth}
>{\centering\arraybackslash}m{0.19\textwidth}
>{\centering\arraybackslash}m{0.19\textwidth}
@{}
}
&
\footnotesize 3DGS &
\footnotesize ThermalGaussian &
\footnotesize PhysIR-Splat &
\footnotesize 3D-GIFs (Ours) &
\footnotesize Ground Truth
\\[1mm]

\rotatebox[origin=c]{90}{\footnotesize RGB}
&
\includegraphics[width=\linewidth]
{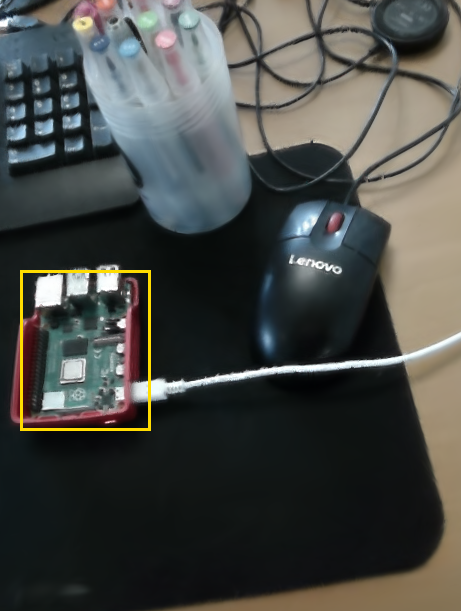}
&
\includegraphics[width=\linewidth]
{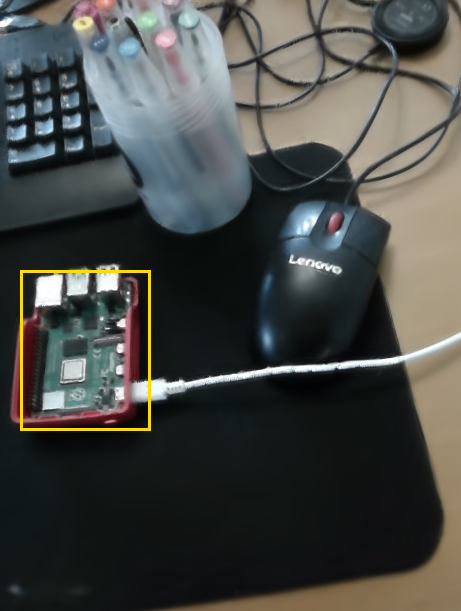}
&
\includegraphics[width=\linewidth]
{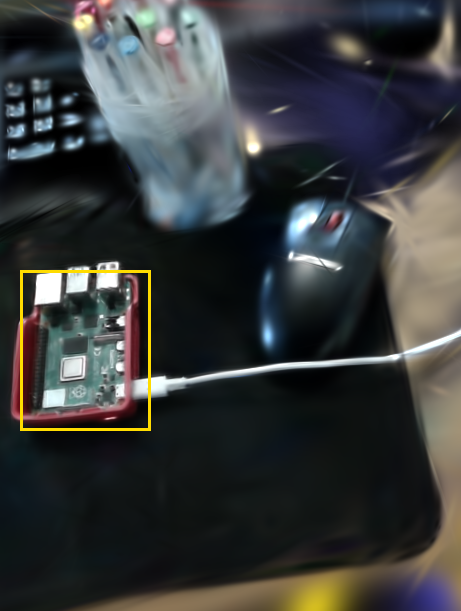}
&
\includegraphics[width=\linewidth]
{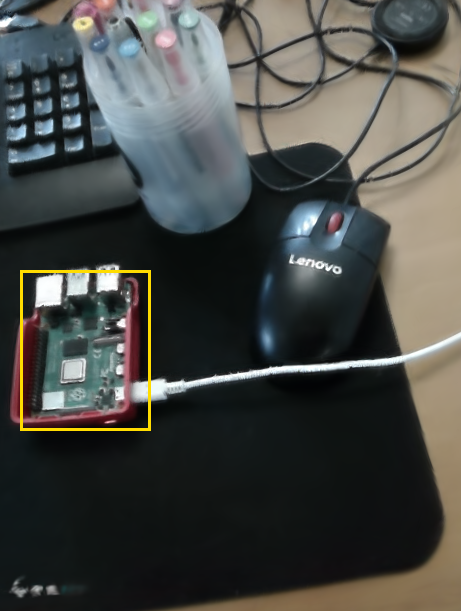}
&
\includegraphics[width=\linewidth]
{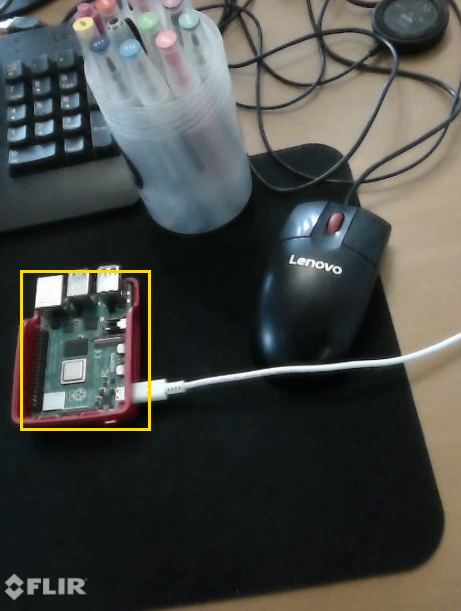}
\\[0.5mm]

\rotatebox[origin=c]{90}{\footnotesize RGB Diff}
&
\includegraphics[width=\linewidth]
{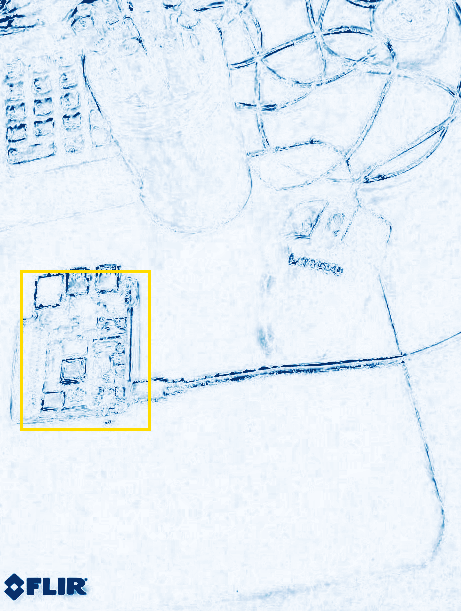}
&
\includegraphics[width=\linewidth]
{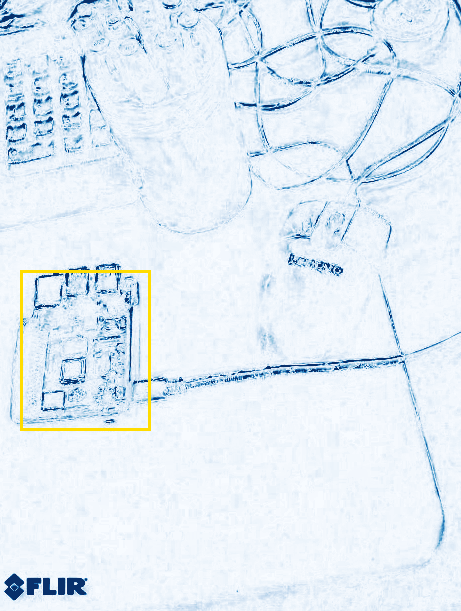}
&
\includegraphics[width=\linewidth]
{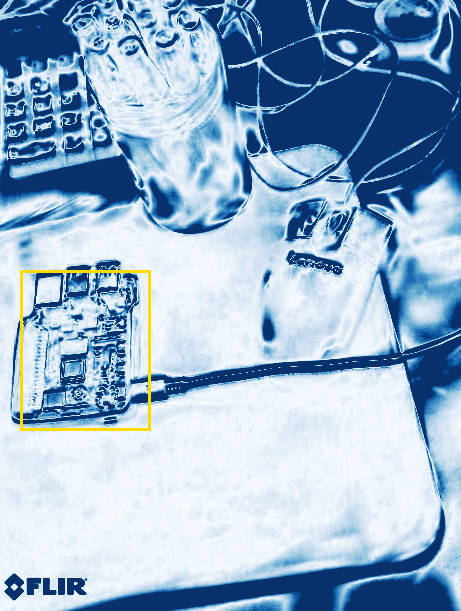}
&
\includegraphics[width=\linewidth]
{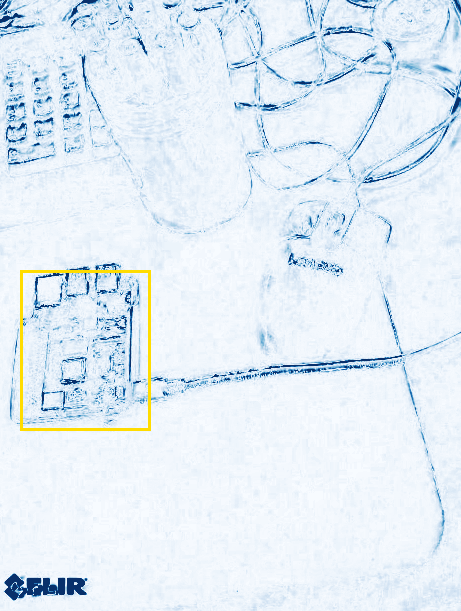}
&
\includegraphics[width=\linewidth]
{images/Compare/Thermoscnes/raspberrypi/GT_rgb.png}
\\[0.5mm]

\rotatebox[origin=c]{90}{\footnotesize Thermal}
&
\includegraphics[width=\linewidth]
{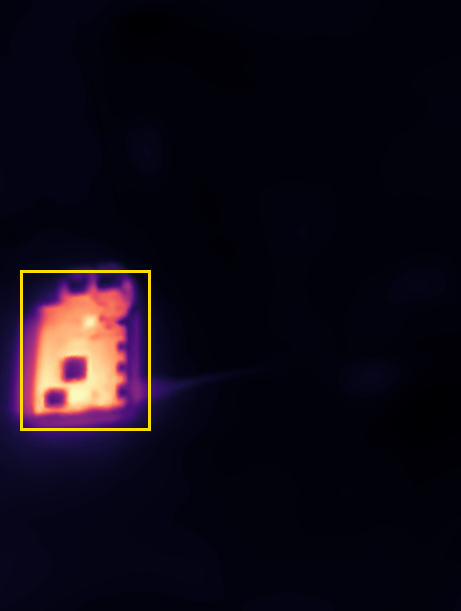}
&
\includegraphics[width=\linewidth]
{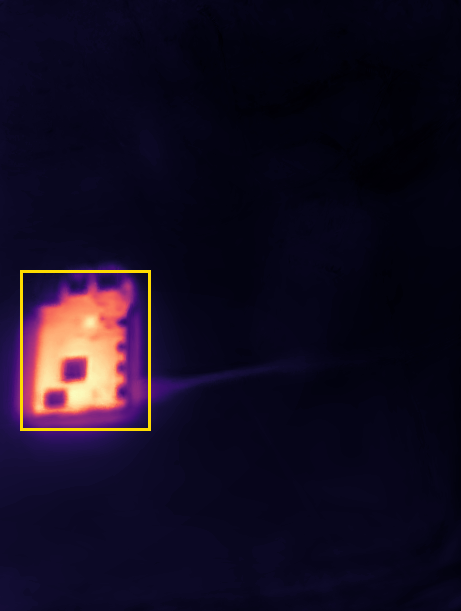}
&
\includegraphics[width=\linewidth]
{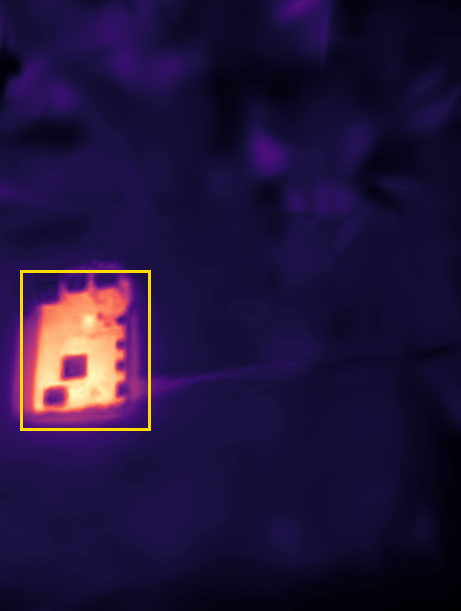}
&
\includegraphics[width=\linewidth]
{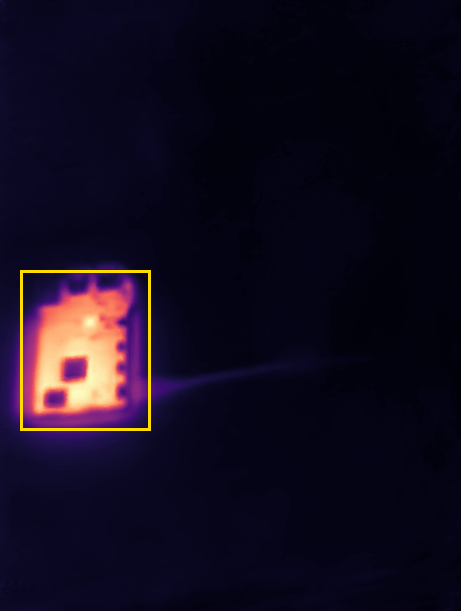}
&
\includegraphics[width=\linewidth]
{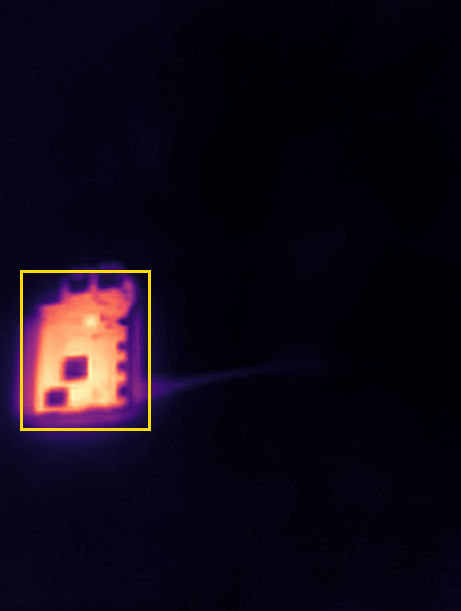}
\\[0.5mm]

\rotatebox[origin=c]{90}{\footnotesize Thermal Diff}
&
\includegraphics[width=\linewidth]
{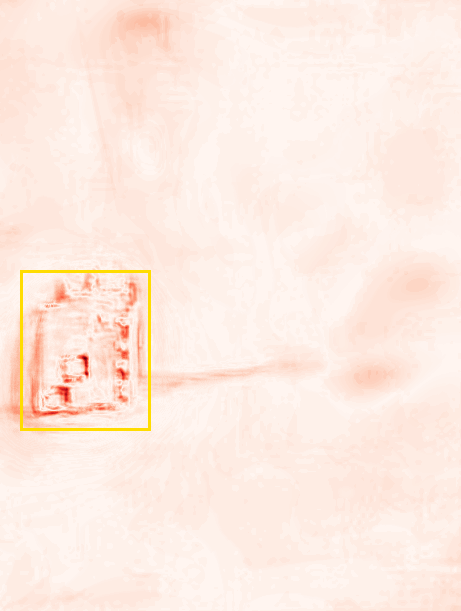}
&
\includegraphics[width=\linewidth]
{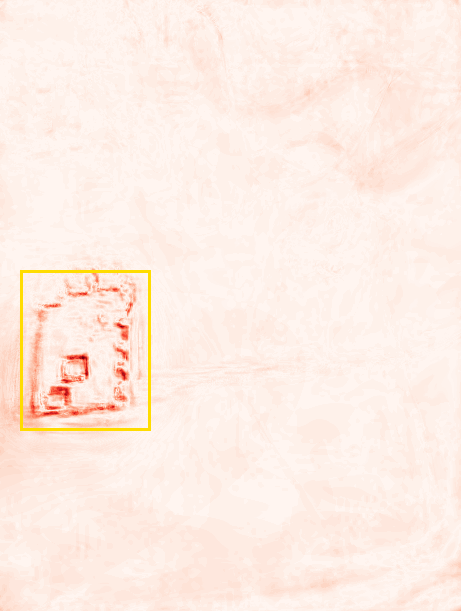}
&
\includegraphics[width=\linewidth]
{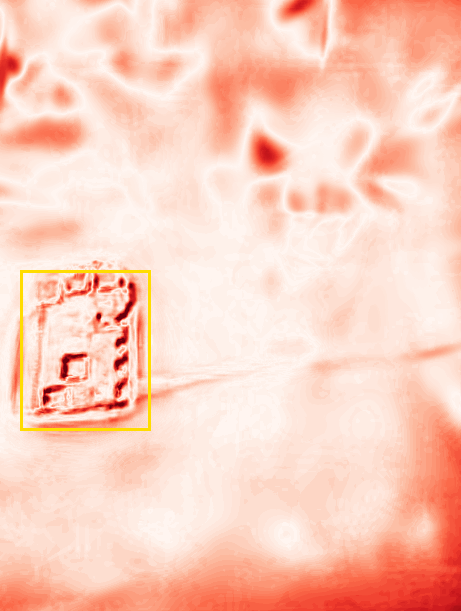}
&
\includegraphics[width=\linewidth]
{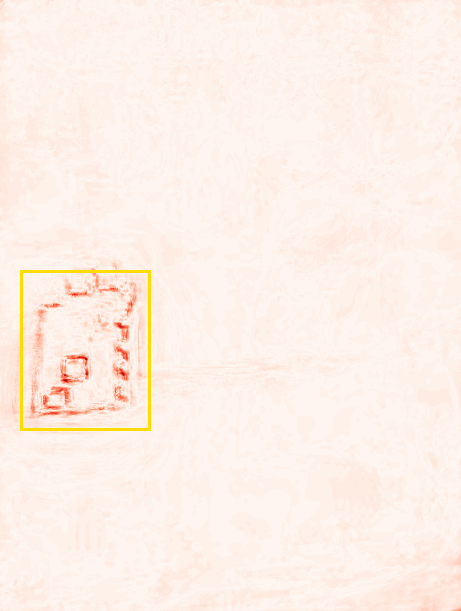}
&
\includegraphics[width=\linewidth]
{images/Compare/Thermoscnes/raspberrypi/GT_thermal.png}
\\[0.5mm]

\rotatebox[origin=c]{90}{\footnotesize Depth}
&
\includegraphics[width=\linewidth]
{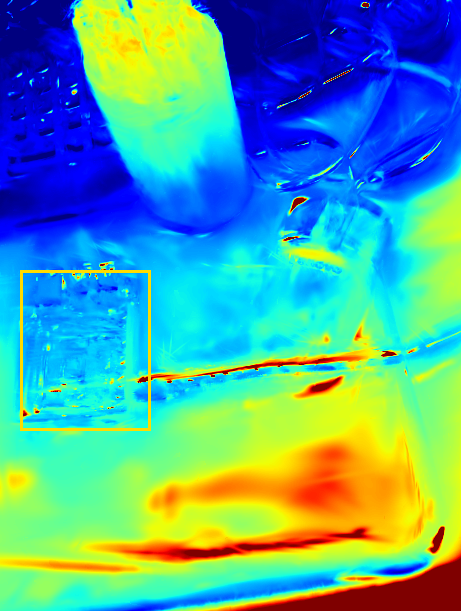}
&
\includegraphics[width=\linewidth]
{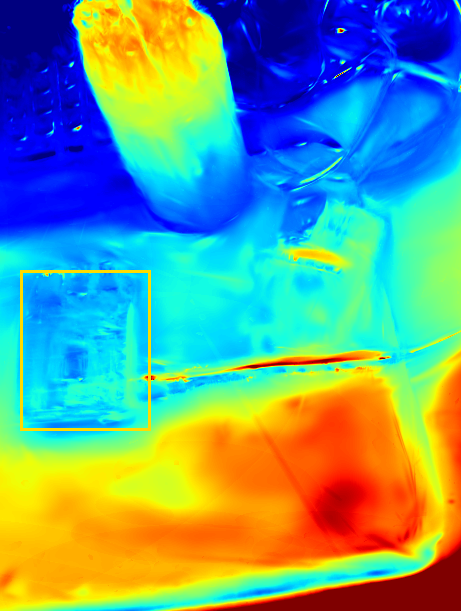}
&
\includegraphics[width=\linewidth]
{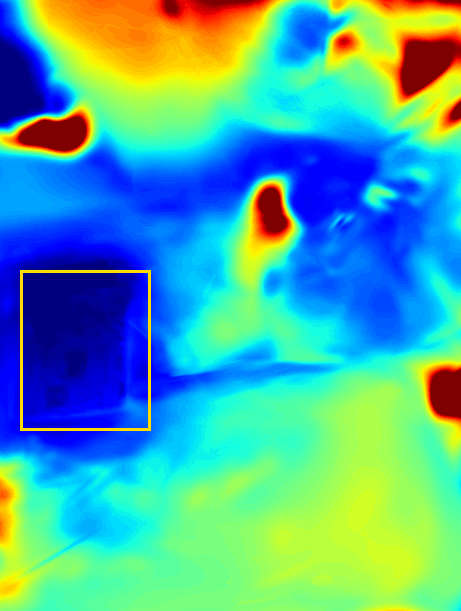}
&
\includegraphics[width=\linewidth]
{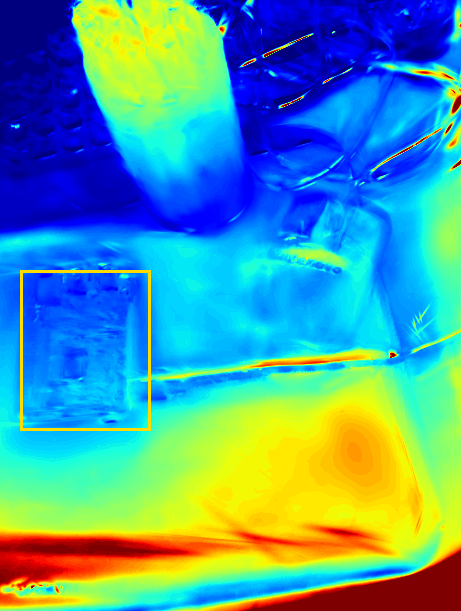}
&
\includegraphics[width=\linewidth]
{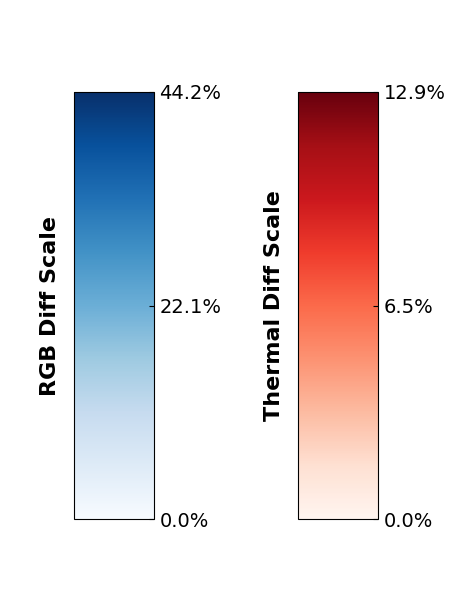}
\\[0.5mm]

\end{tabular}
\caption{
\textbf{Qualitative comparison on the Raspberrypi (RasPi) scene of the ThermoScenes dataset.}
Yellow boxes mark the regions discussed in the text. In the Diff rows, darker blue (RGB) or darker red (thermal) indicates larger error.
}
\label{fig:Qualitative_results_raspberrypi}
\end{figure*}

\begin{figure*}[ht!]
\centering
\setlength{\tabcolsep}{0.7pt}
\renewcommand{\arraystretch}{0.1}

\begin{tabular}{
@{}
>{\centering\arraybackslash}m{0.022\textwidth}
>{\centering\arraybackslash}m{0.19\textwidth}
>{\centering\arraybackslash}m{0.19\textwidth}
>{\centering\arraybackslash}m{0.19\textwidth}
>{\centering\arraybackslash}m{0.19\textwidth}
>{\centering\arraybackslash}m{0.19\textwidth}
@{}
}
&
\footnotesize 3DGS &
\footnotesize ThermalGaussian &
\footnotesize PhysIR-Splat &
\footnotesize 3D-GIFs (Ours) &
\footnotesize Ground Truth
\\[1mm]

\rotatebox[origin=c]{90}{\footnotesize RGB}
&
\includegraphics[width=\linewidth]
{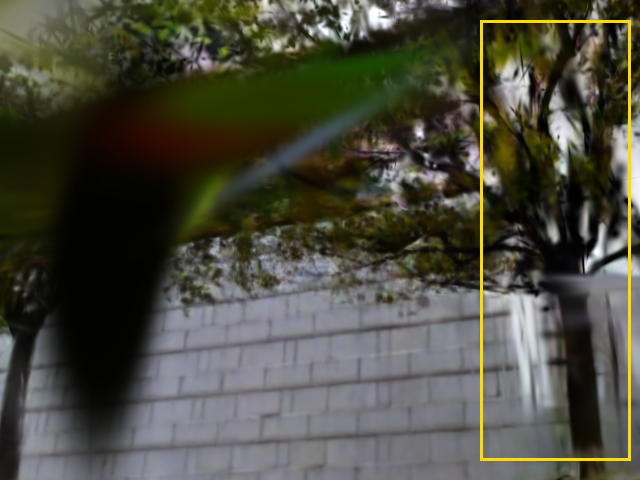}
&
\includegraphics[width=\linewidth]
{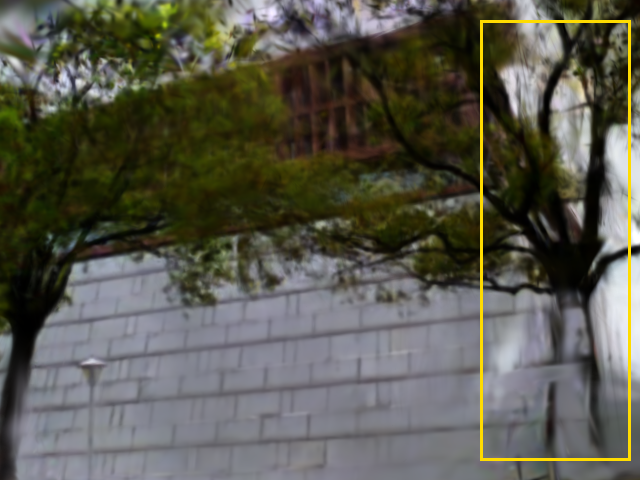}
&
\includegraphics[width=\linewidth]
{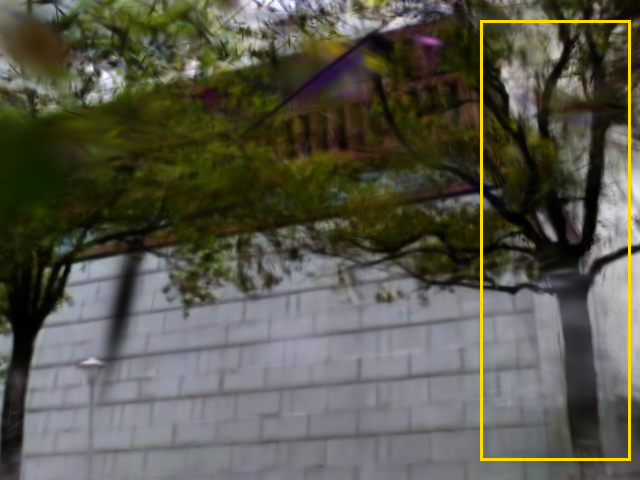}
&
\includegraphics[width=\linewidth]
{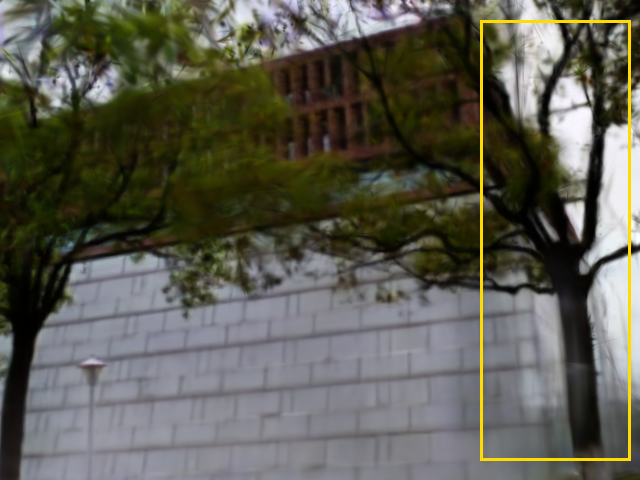}
&
\includegraphics[width=\linewidth]
{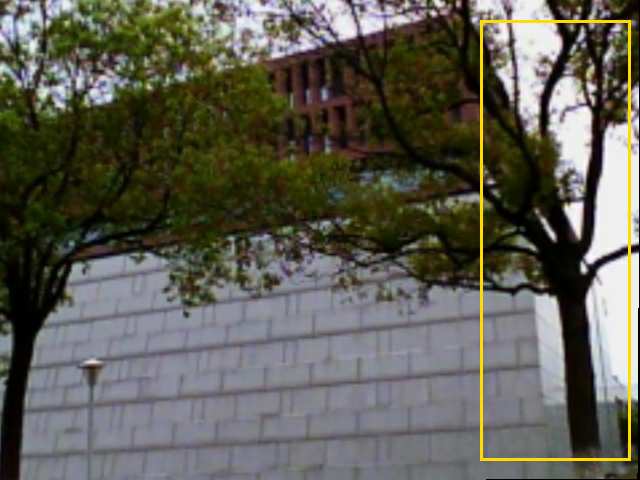}
\\[0.5mm]

\rotatebox[origin=c]{90}{\footnotesize RGB Diff}
&
\includegraphics[width=\linewidth]
{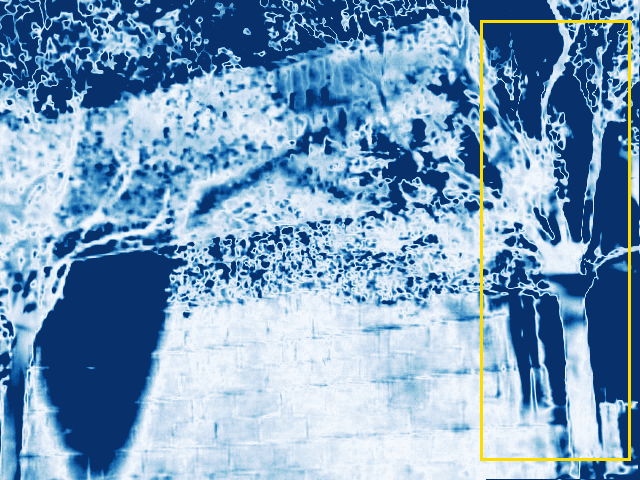}
&
\includegraphics[width=\linewidth]
{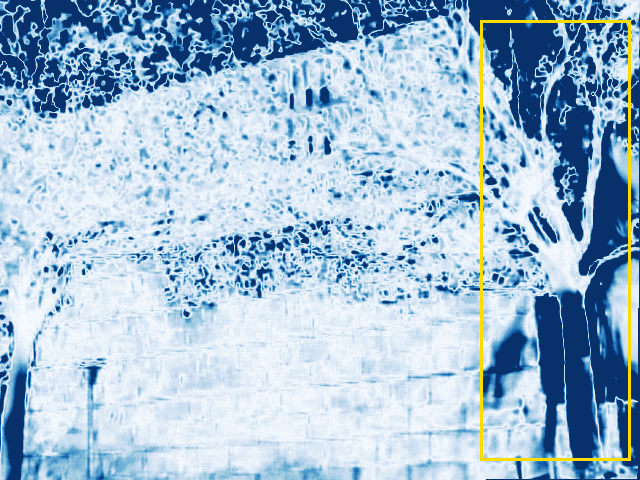}
&
\includegraphics[width=\linewidth]
{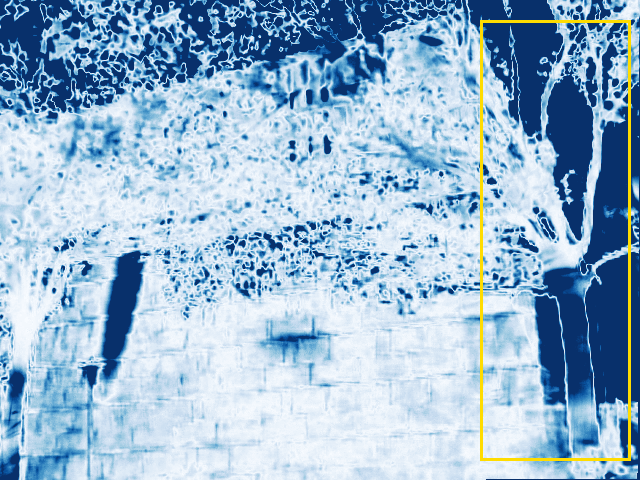}
&
\includegraphics[width=\linewidth]
{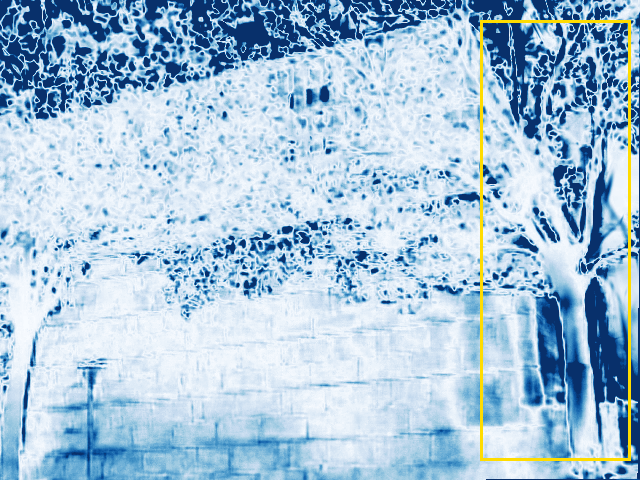}
&
\includegraphics[width=\linewidth]
{images/Compare/TG/building/GT_rgb.png}
\\[0.5mm]

\rotatebox[origin=c]{90}{\footnotesize Thermal}
&
\includegraphics[width=\linewidth]
{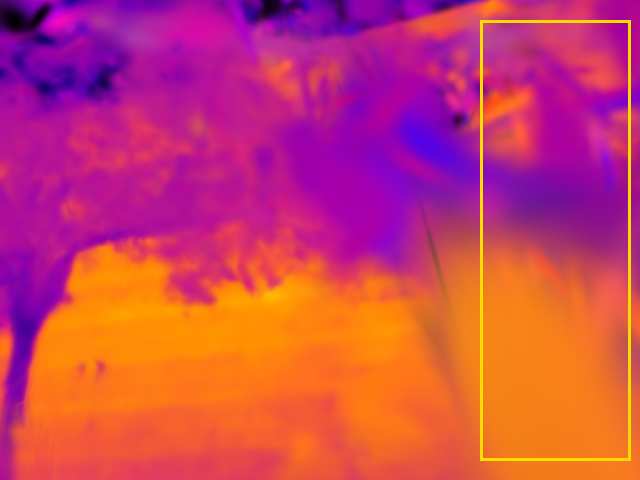}
&
\includegraphics[width=\linewidth]
{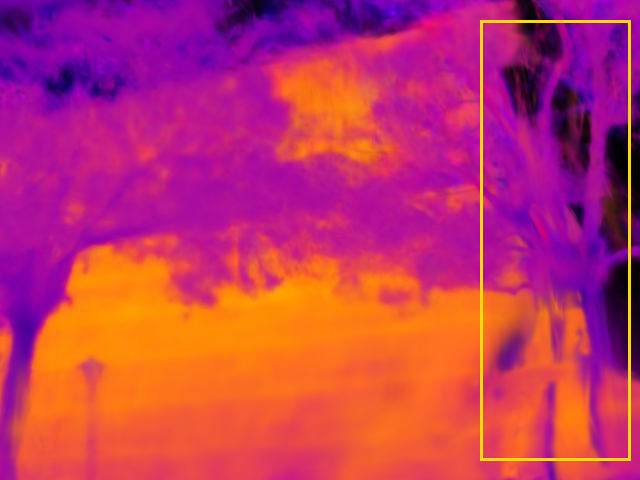}
&
\includegraphics[width=\linewidth]
{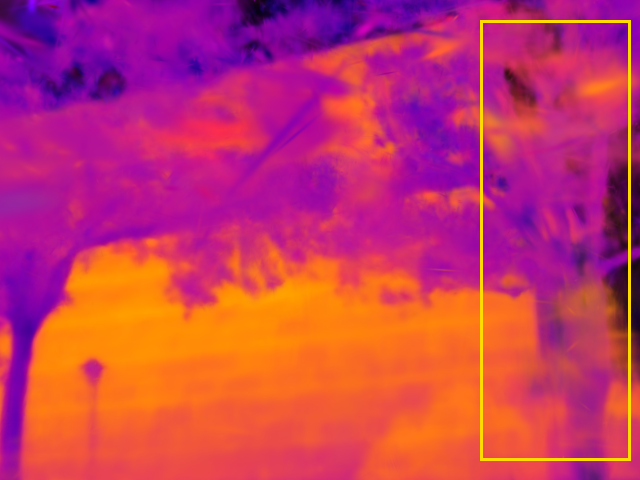}
&
\includegraphics[width=\linewidth]
{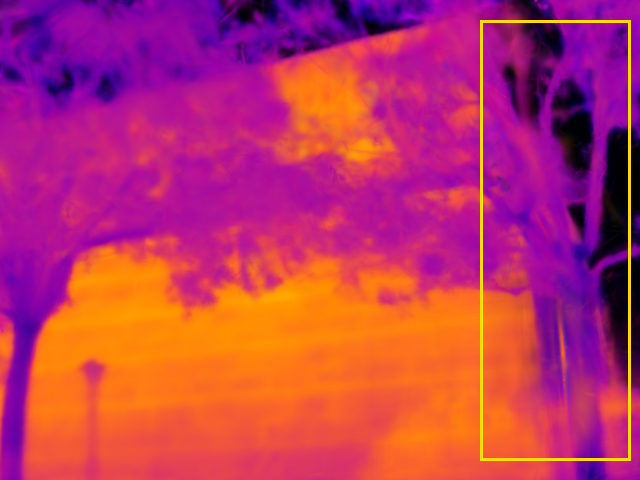}
&
\includegraphics[width=\linewidth]
{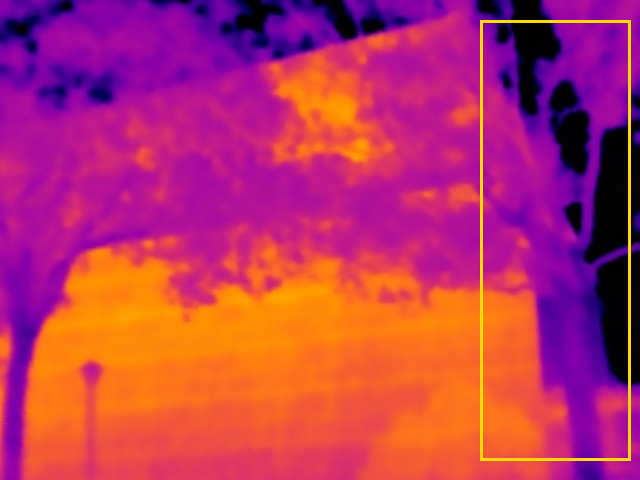}
\\[0.5mm]

\rotatebox[origin=c]{90}{\footnotesize Thermal Diff}
&
\includegraphics[width=\linewidth]
{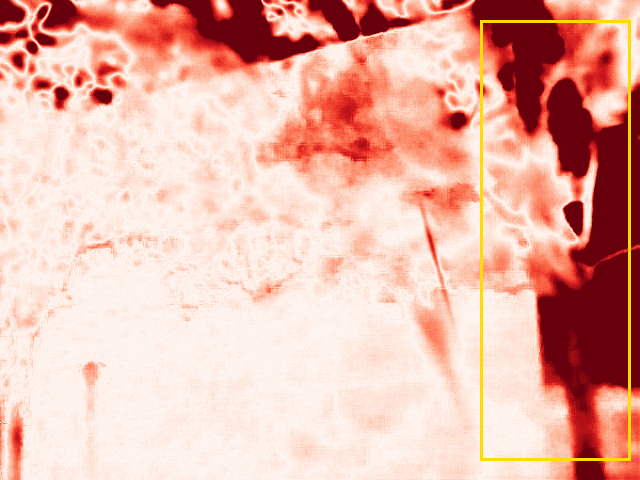}
&
\includegraphics[width=\linewidth]
{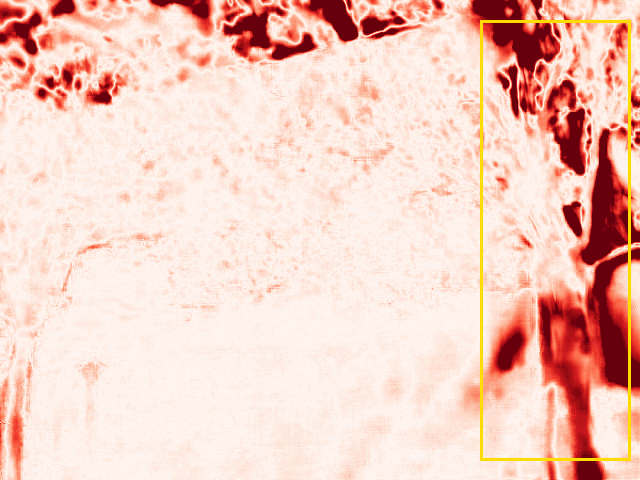}
&
\includegraphics[width=\linewidth]
{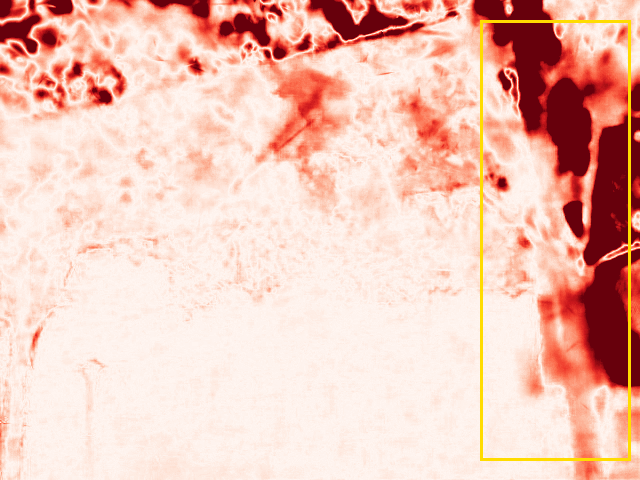}
&
\includegraphics[width=\linewidth]
{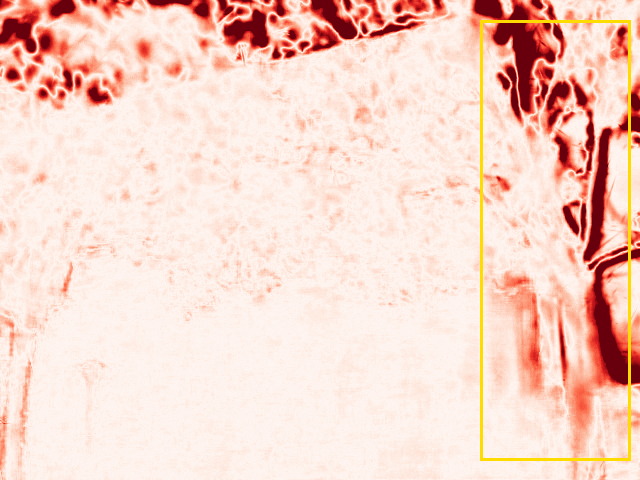}
&
\includegraphics[width=\linewidth]
{images/Compare/TG/building/GT_thermal.png}
\\[0.5mm]

\rotatebox[origin=c]{90}{\footnotesize Depth}
&
\includegraphics[width=\linewidth]
{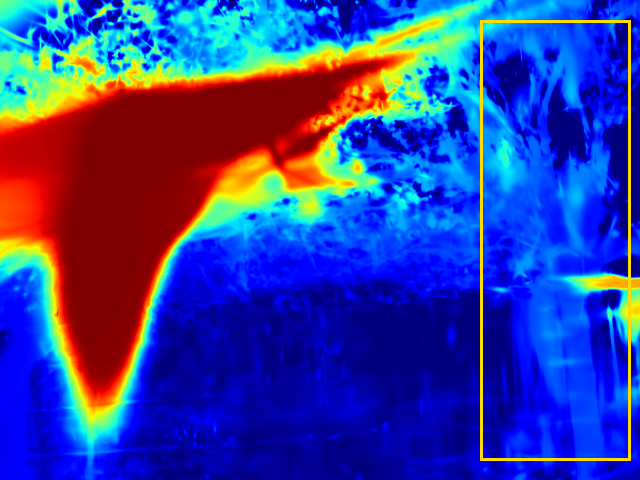}
&
\includegraphics[width=\linewidth]
{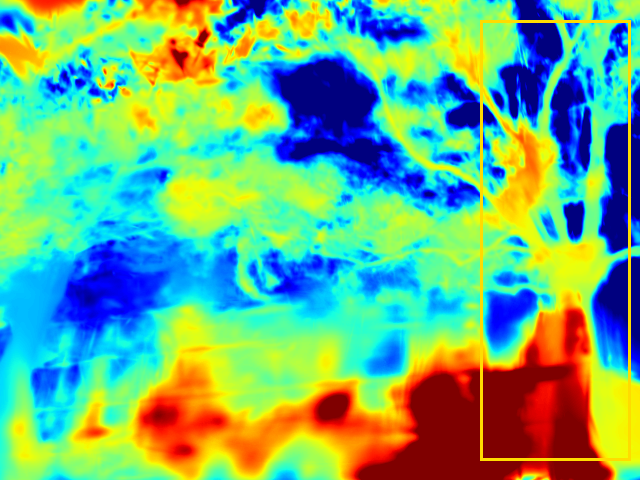}
&
\includegraphics[width=\linewidth]
{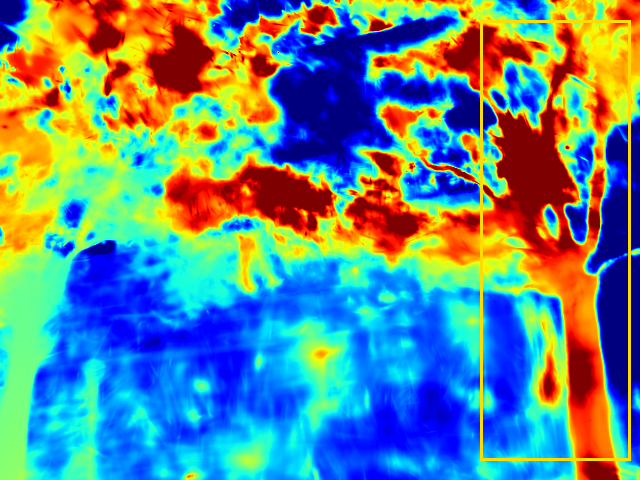}
&
\includegraphics[width=\linewidth]
{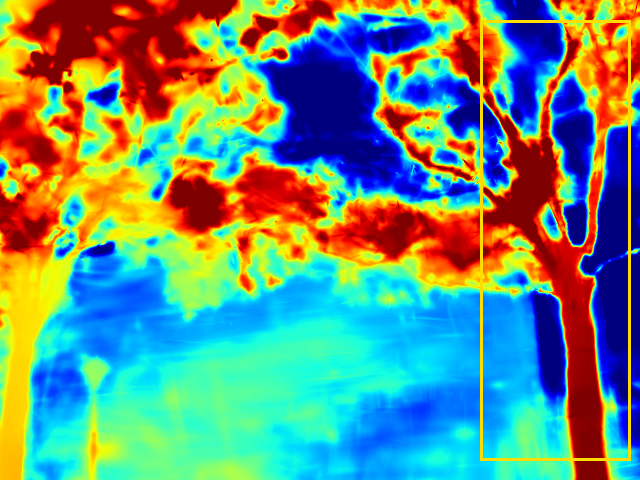}
&
\includegraphics[width=\linewidth]
{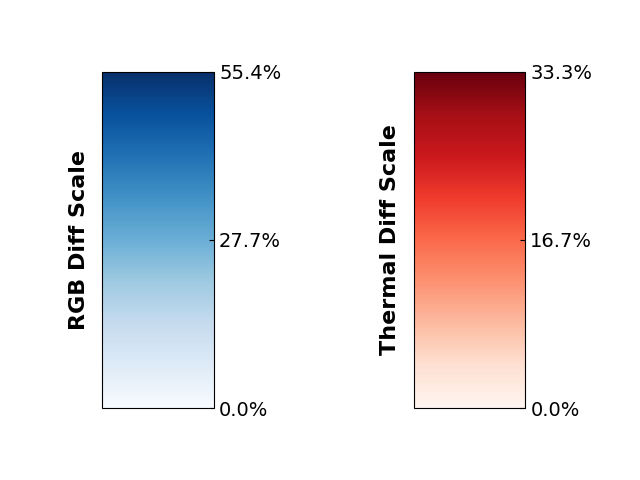}
\\[0.5mm]

\end{tabular}
\caption{
\textbf{Qualitative comparison on the Building scene of the ThermalGaussian dataset.}
Yellow boxes mark the regions discussed in the text. In the Diff rows, darker blue (RGB) or darker red (thermal) indicates larger error.
}
\label{fig:Qualitative_results_building}
\end{figure*}

\begin{figure*}[ht!]
\centering
\setlength{\tabcolsep}{0.7pt}
\renewcommand{\arraystretch}{0.1}

\begin{tabular}{
@{}
>{\centering\arraybackslash}m{0.022\textwidth}
>{\centering\arraybackslash}m{0.19\textwidth}
>{\centering\arraybackslash}m{0.19\textwidth}
>{\centering\arraybackslash}m{0.19\textwidth}
>{\centering\arraybackslash}m{0.19\textwidth}
>{\centering\arraybackslash}m{0.19\textwidth}
@{}
}
&
\footnotesize 3DGS &
\footnotesize ThermalGaussian &
\footnotesize PhysIR-Splat &
\footnotesize 3D-GIFs (Ours) &
\footnotesize Ground Truth
\\[1mm]

\rotatebox[origin=c]{90}{\footnotesize RGB}
&
\includegraphics[width=\linewidth]
{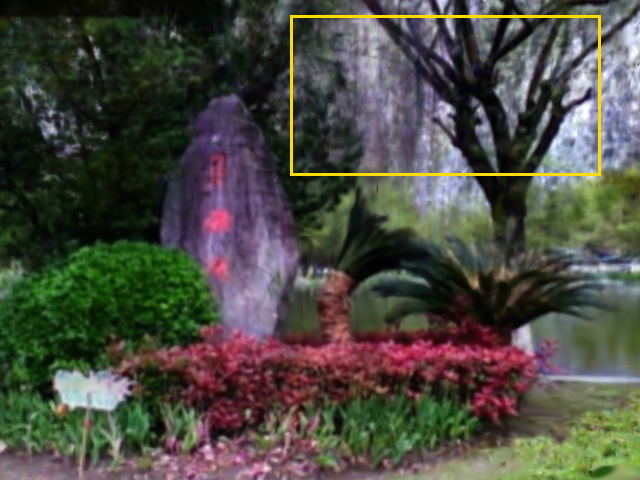}
&
\includegraphics[width=\linewidth]
{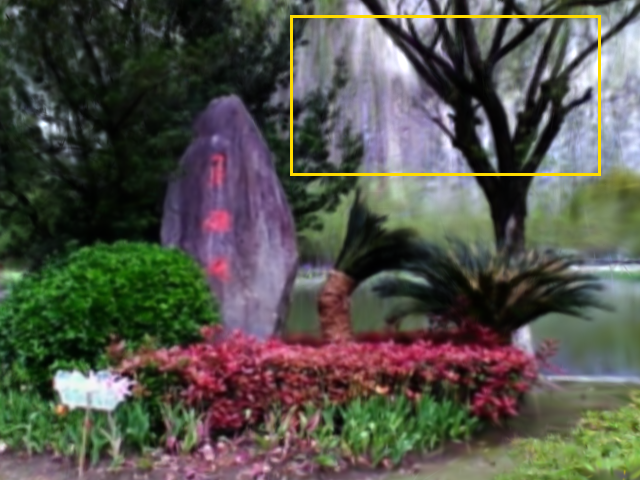}
&
\includegraphics[width=\linewidth]
{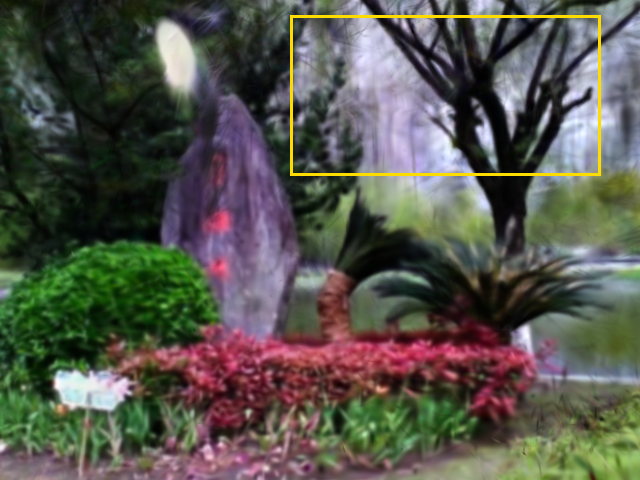}
&
\includegraphics[width=\linewidth]
{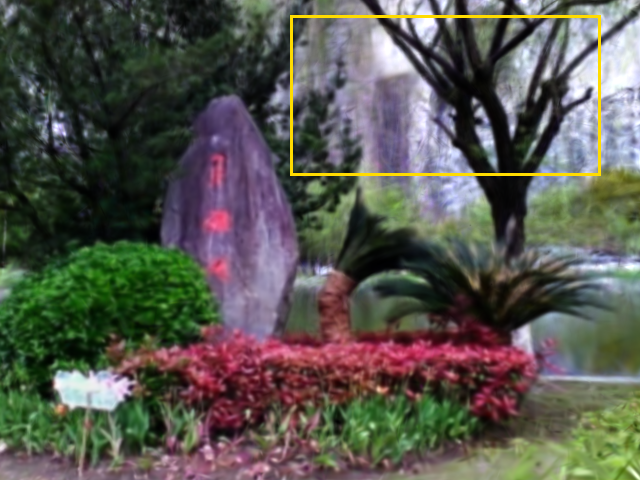}
&
\includegraphics[width=\linewidth]
{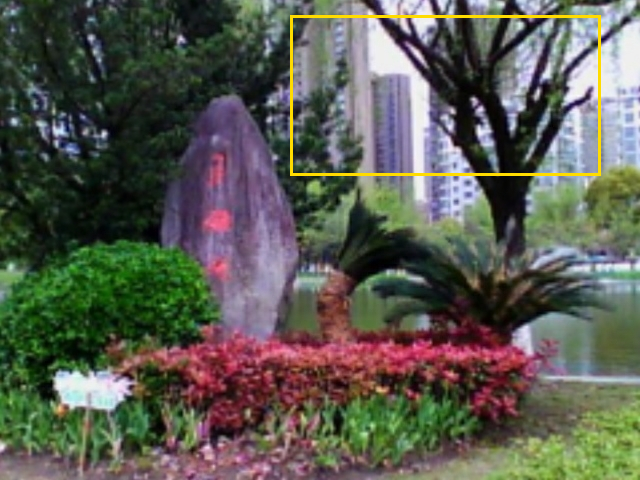}
\\[0.5mm]

\rotatebox[origin=c]{90}{\footnotesize RGB Diff}
&
\includegraphics[width=\linewidth]
{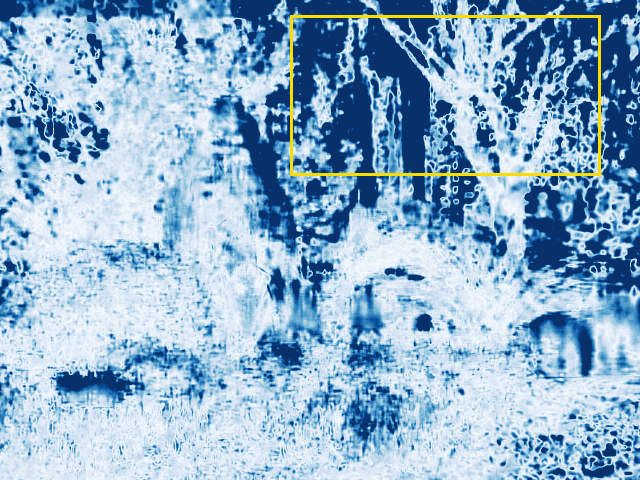}
&
\includegraphics[width=\linewidth]
{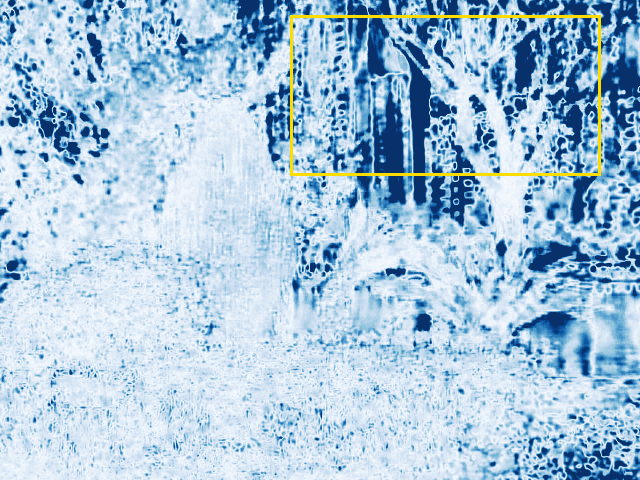}
&
\includegraphics[width=\linewidth]
{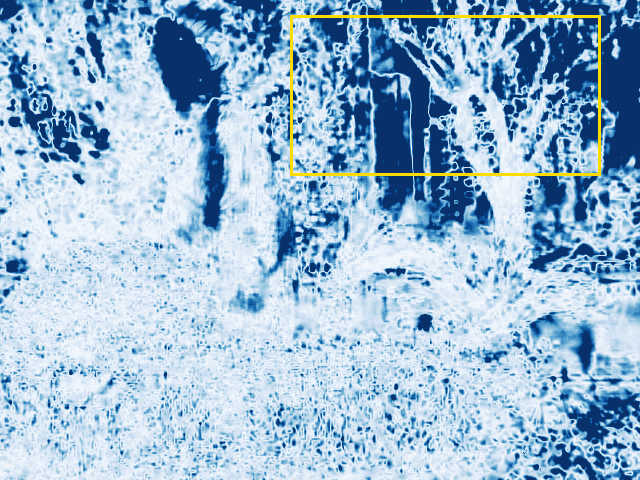}
&
\includegraphics[width=\linewidth]
{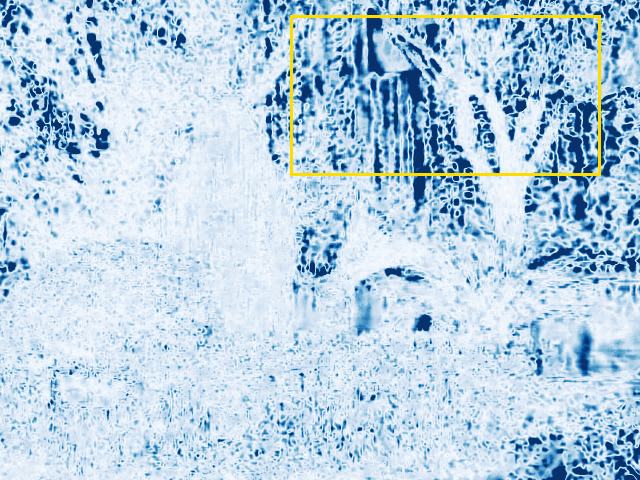}
&
\includegraphics[width=\linewidth]
{images/Compare/TG/landscape/GT_rgb.png}
\\[0.5mm]

\rotatebox[origin=c]{90}{\footnotesize Thermal}
&
\includegraphics[width=\linewidth]
{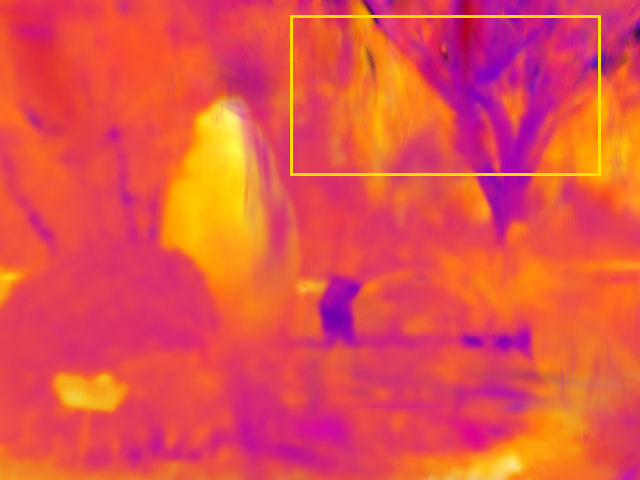}
&
\includegraphics[width=\linewidth]
{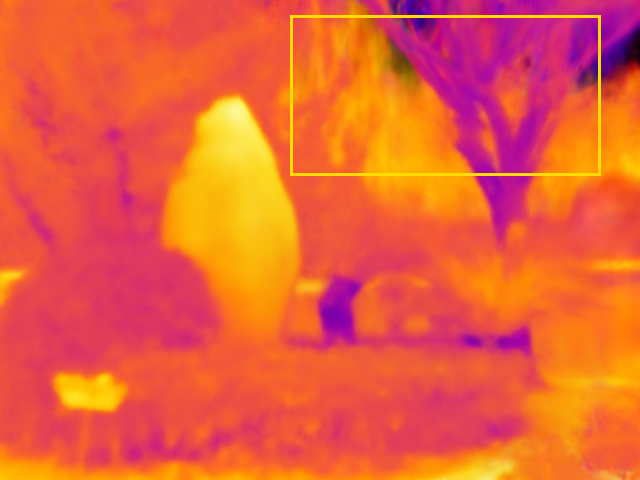}
&
\includegraphics[width=\linewidth]
{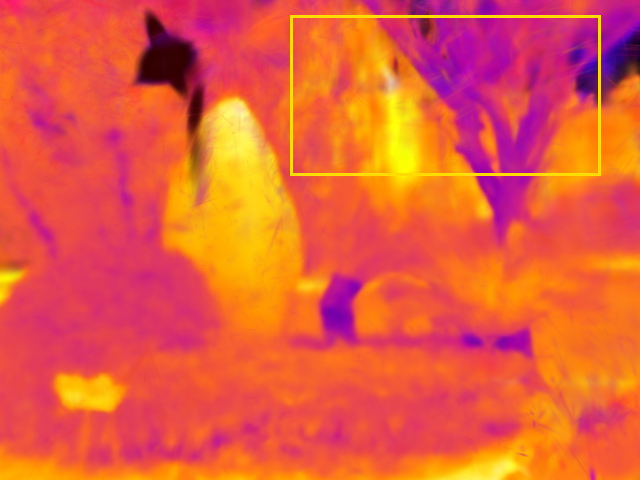}
&
\includegraphics[width=\linewidth]
{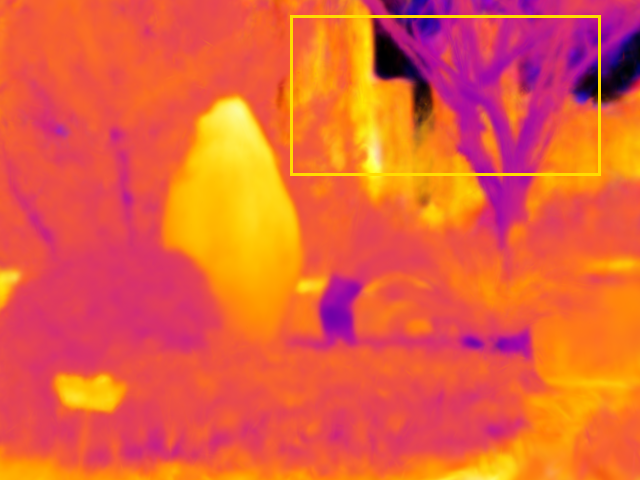}
&
\includegraphics[width=\linewidth]
{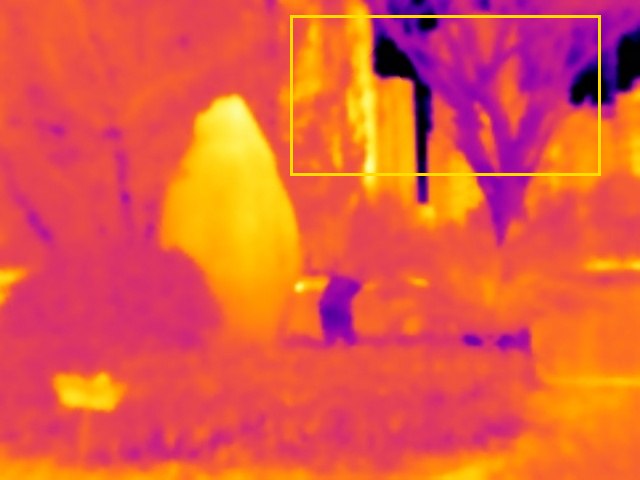}
\\[0.5mm]

\rotatebox[origin=c]{90}{\footnotesize Thermal Diff}
&
\includegraphics[width=\linewidth]
{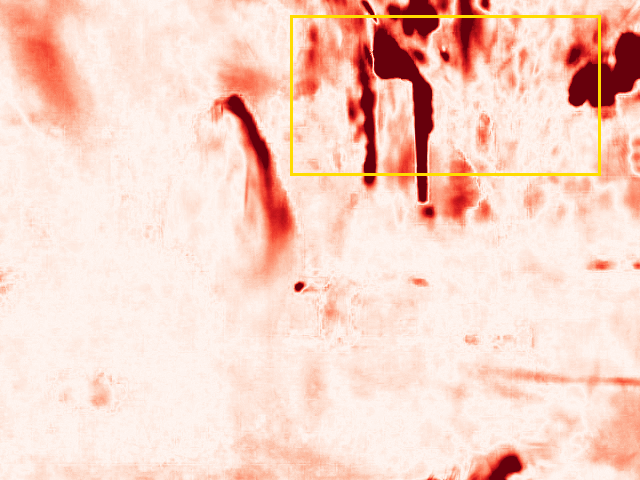}
&
\includegraphics[width=\linewidth]
{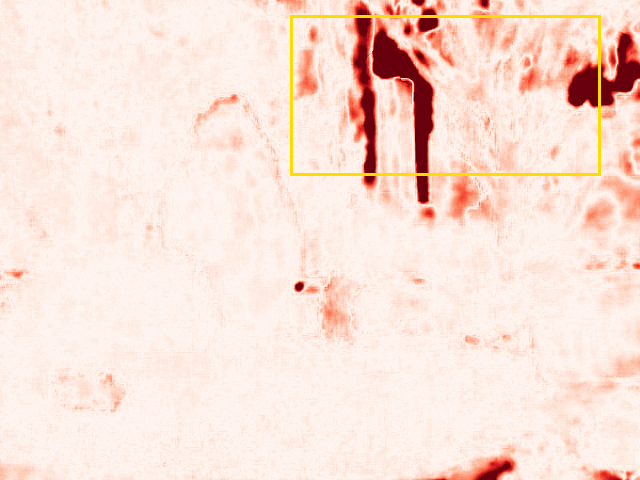}
&
\includegraphics[width=\linewidth]
{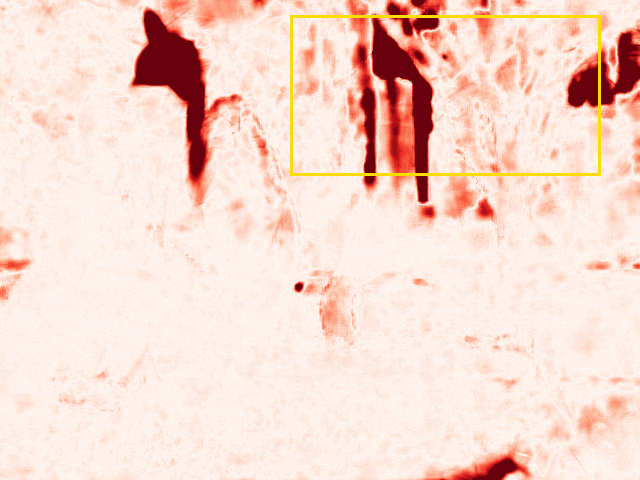}
&
\includegraphics[width=\linewidth]
{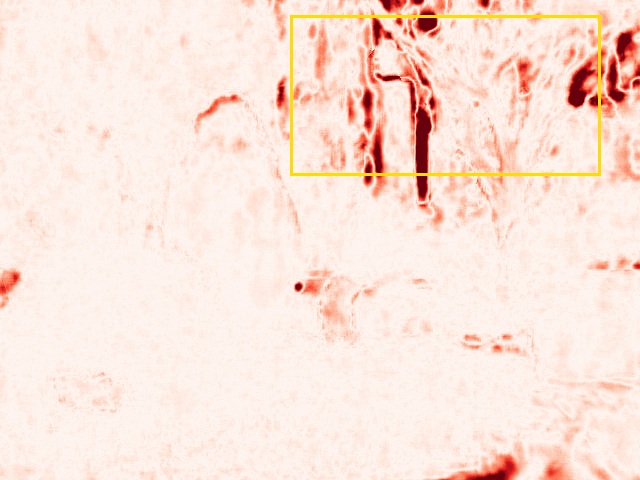}
&
\includegraphics[width=\linewidth]
{images/Compare/TG/landscape/GT_thermal.png}
\\[0.5mm]

\rotatebox[origin=c]{90}{\footnotesize Depth}
&
\includegraphics[width=\linewidth]
{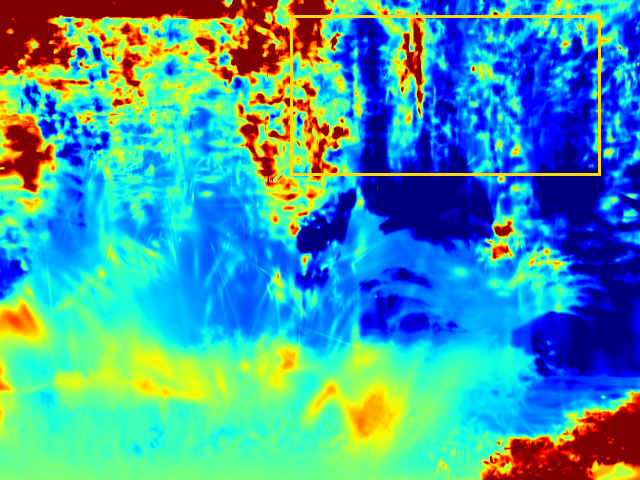}
&
\includegraphics[width=\linewidth]
{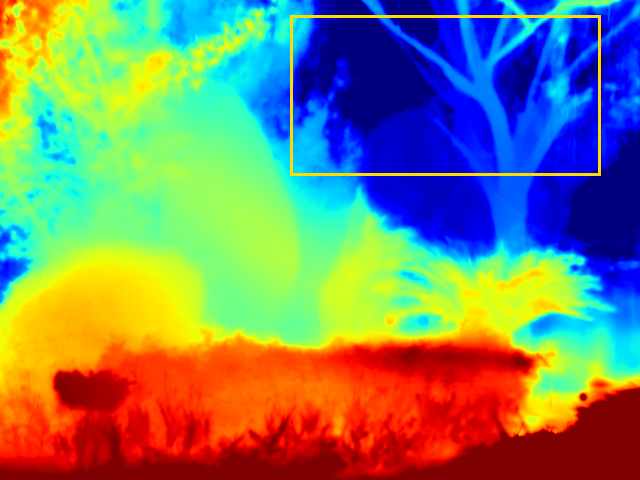}
&
\includegraphics[width=\linewidth]
{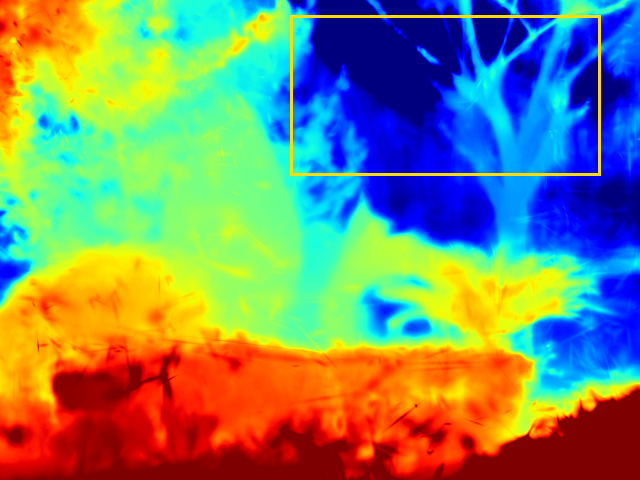}
&
\includegraphics[width=\linewidth]
{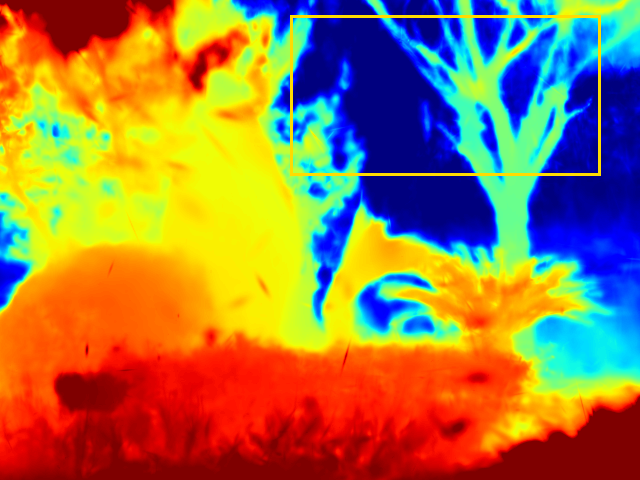}
&
\includegraphics[width=\linewidth]
{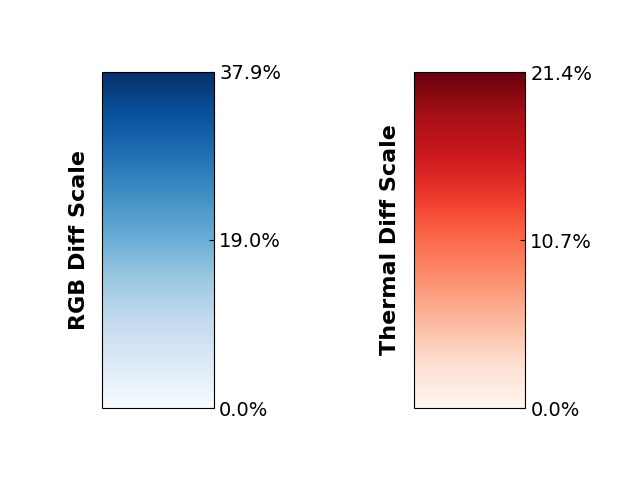}
\\[0.5mm]

\end{tabular}
\caption{
\textbf{Qualitative comparison on the LandScape scene of the ThermalGaussian dataset.}
Yellow boxes mark the regions discussed in the text. In the Diff rows, darker blue (RGB) or darker red (thermal) indicates larger error.
}
\label{fig:Qualitative_results_landscape}
\end{figure*}

\begin{figure*}[ht!]
\centering
\setlength{\tabcolsep}{0.7pt}
\renewcommand{\arraystretch}{0.1}

\begin{tabular}{
@{}
>{\centering\arraybackslash}m{0.022\textwidth}
>{\centering\arraybackslash}m{0.19\textwidth}
>{\centering\arraybackslash}m{0.19\textwidth}
>{\centering\arraybackslash}m{0.19\textwidth}
>{\centering\arraybackslash}m{0.19\textwidth}
>{\centering\arraybackslash}m{0.19\textwidth}
@{}
}
&
\footnotesize 3DGS &
\footnotesize ThermalGaussian &
\footnotesize PhysIR-Splat &
\footnotesize 3D-GIFs (Ours) &
\footnotesize Ground Truth
\\[1mm]

\rotatebox[origin=c]{90}{\footnotesize RGB}
&
\includegraphics[width=\linewidth]
{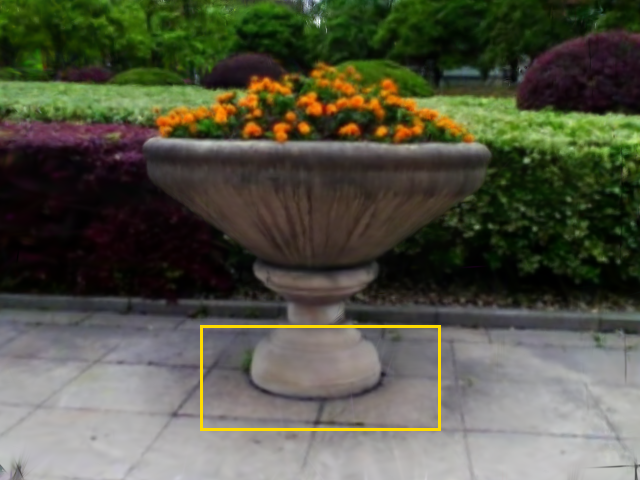}
&
\includegraphics[width=\linewidth]
{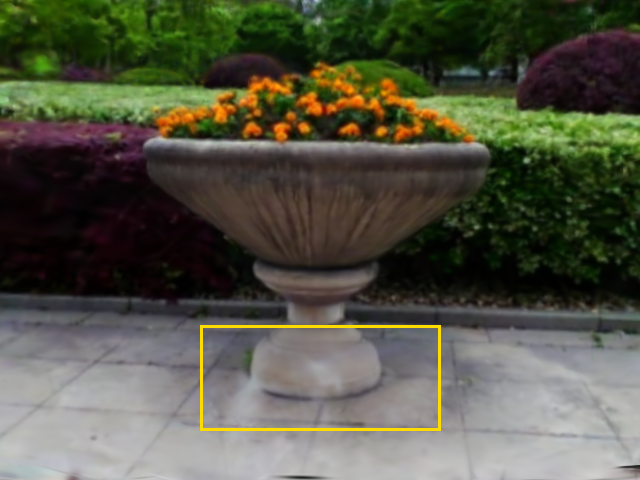}
&
\includegraphics[width=\linewidth]
{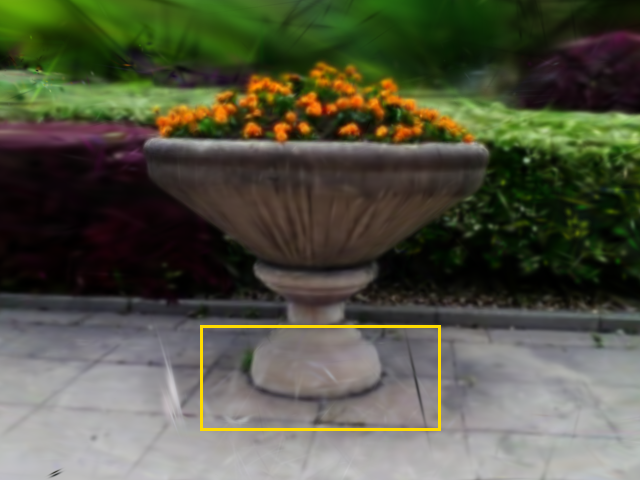}
&
\includegraphics[width=\linewidth]
{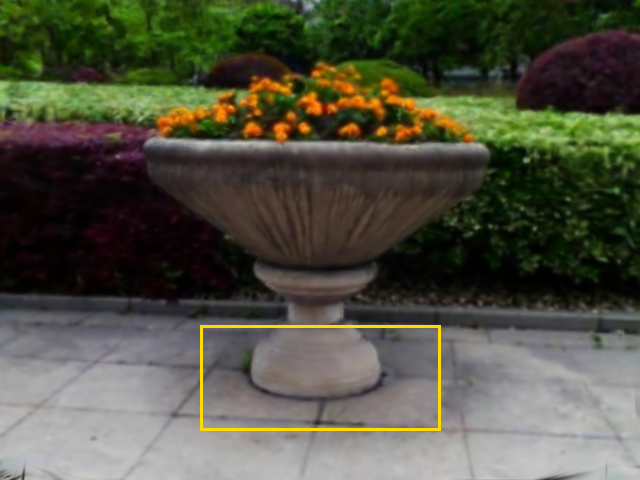}
&
\includegraphics[width=\linewidth]
{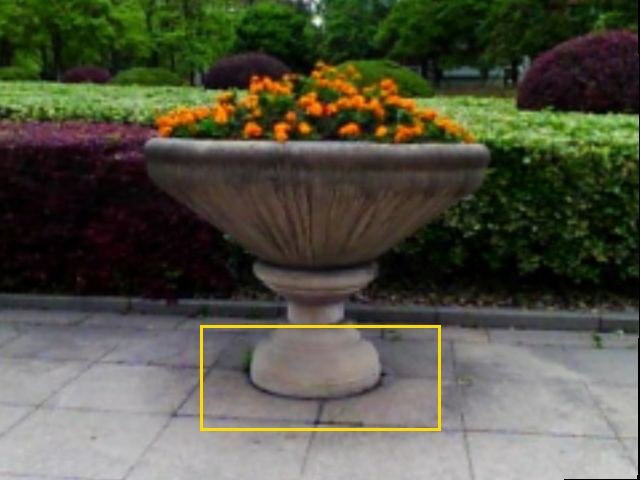}
\\[0.5mm]

\rotatebox[origin=c]{90}{\footnotesize RGB Diff}
&
\includegraphics[width=\linewidth]
{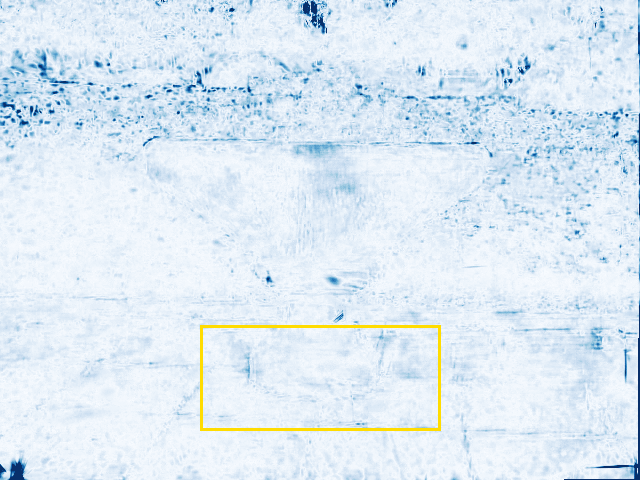}
&
\includegraphics[width=\linewidth]
{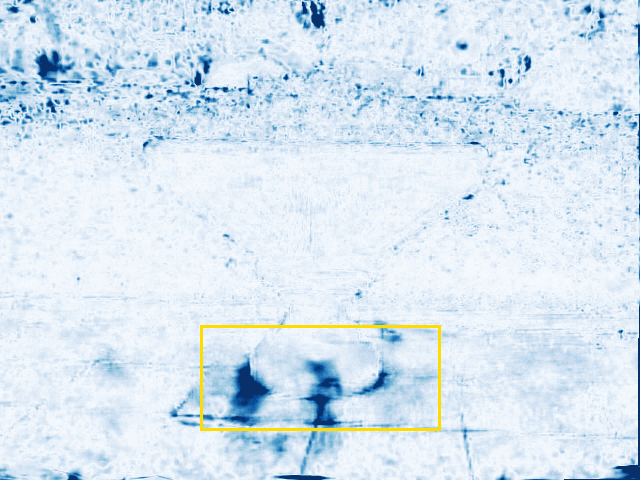}
&
\includegraphics[width=\linewidth]
{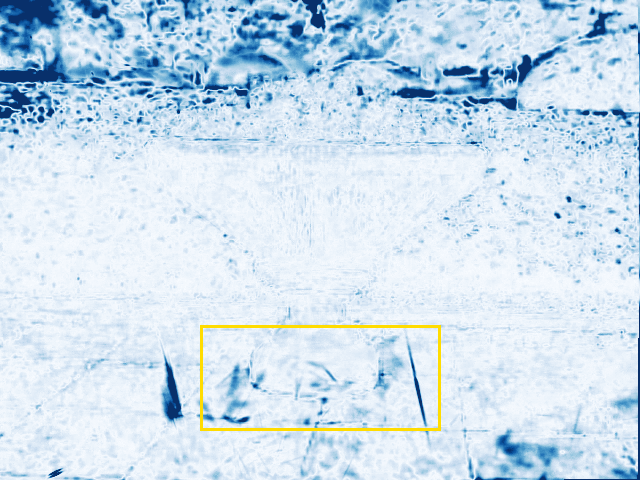}
&
\includegraphics[width=\linewidth]
{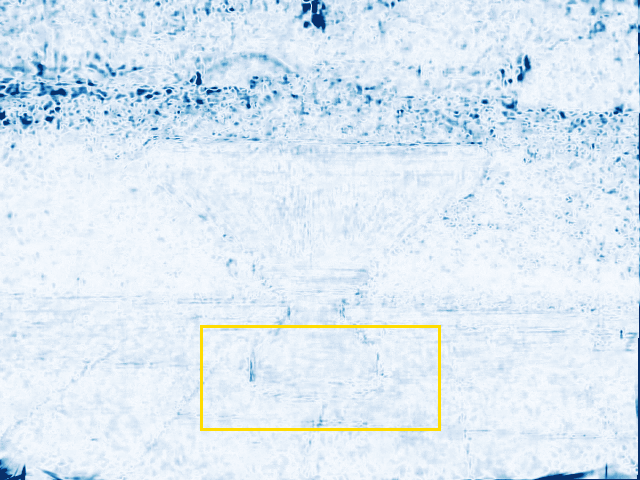}
&
\includegraphics[width=\linewidth]
{images/Compare/TG/parterre/GT_rgb.png}
\\[0.5mm]

\rotatebox[origin=c]{90}{\footnotesize Thermal}
&
\includegraphics[width=\linewidth]
{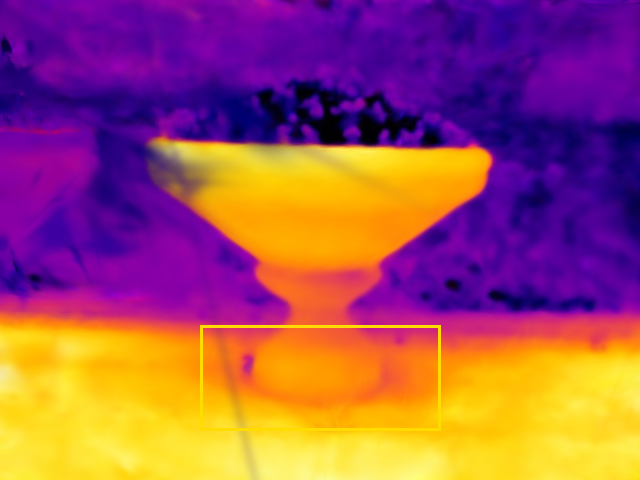}
&
\includegraphics[width=\linewidth]
{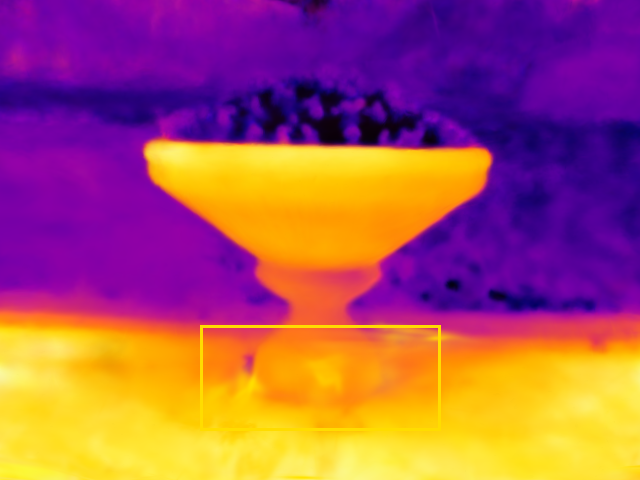}
&
\includegraphics[width=\linewidth]
{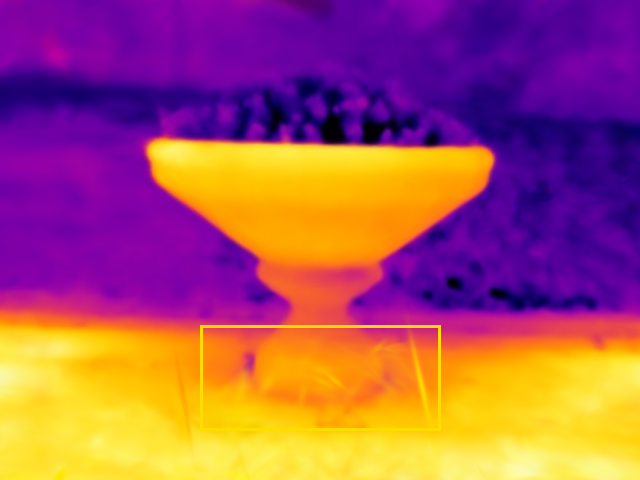}
&
\includegraphics[width=\linewidth]
{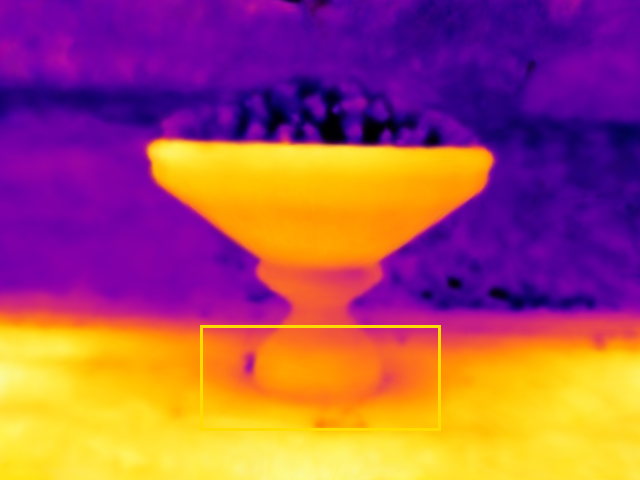}
&
\includegraphics[width=\linewidth]
{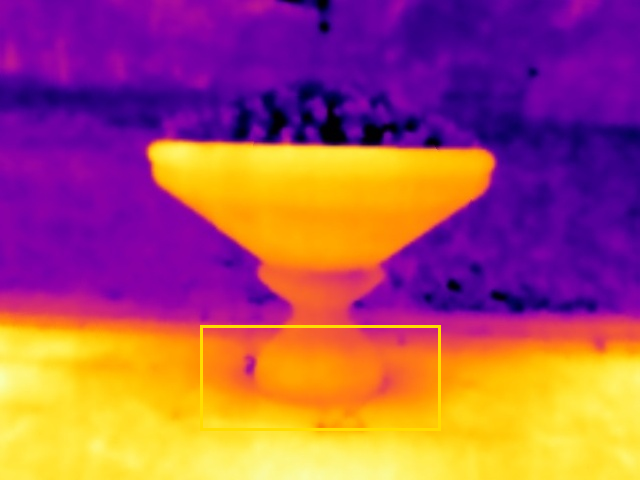}
\\[0.5mm]

\rotatebox[origin=c]{90}{\footnotesize Thermal Diff}
&
\includegraphics[width=\linewidth]
{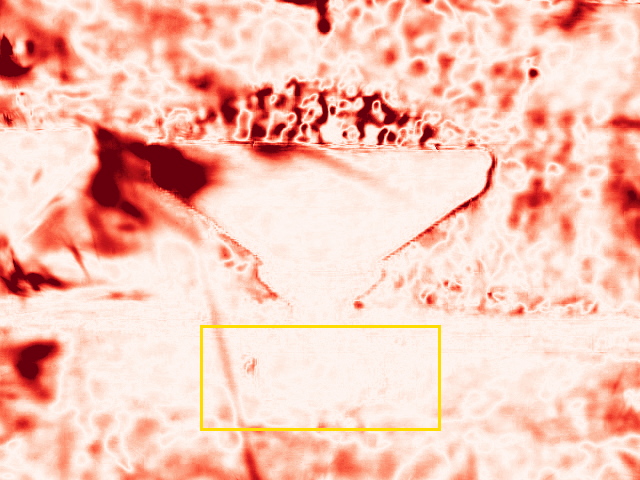}
&
\includegraphics[width=\linewidth]
{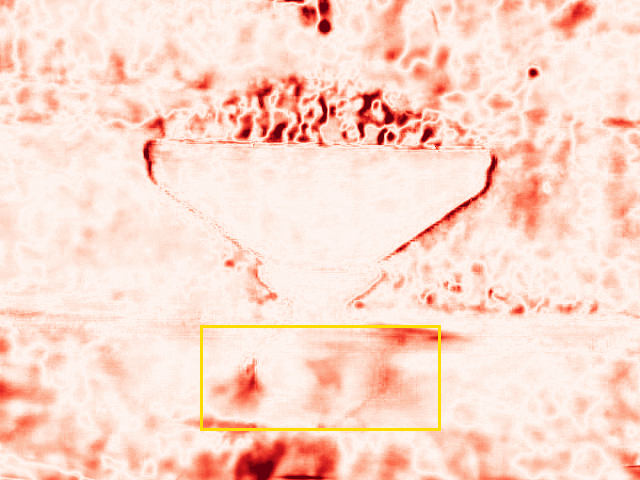}
&
\includegraphics[width=\linewidth]
{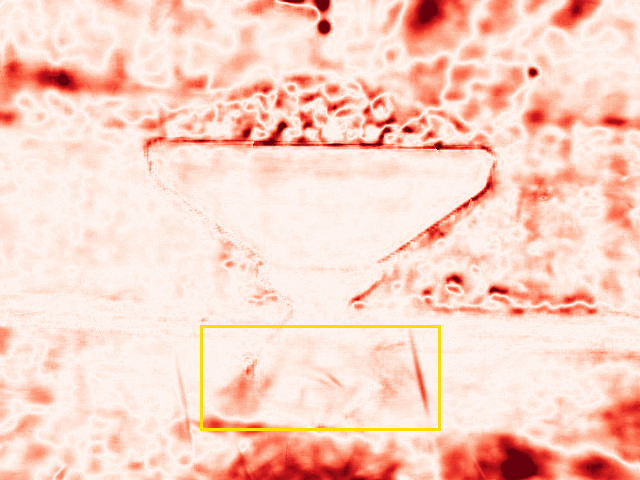}
&
\includegraphics[width=\linewidth]
{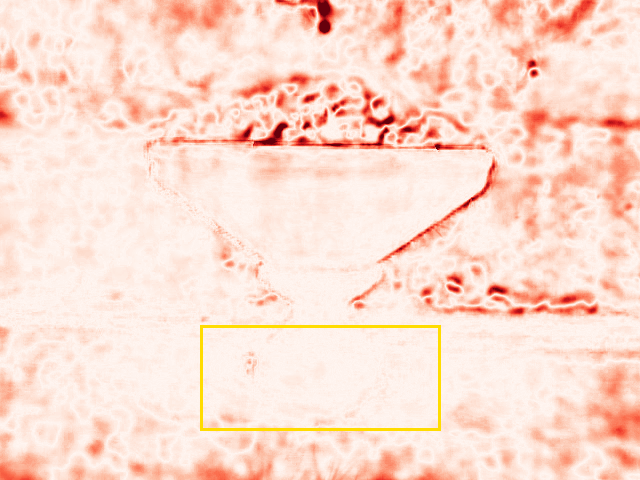}
&
\includegraphics[width=\linewidth]
{images/Compare/TG/parterre/GT_thermal.png}
\\[0.5mm]

\rotatebox[origin=c]{90}{\footnotesize Depth}
&
\includegraphics[width=\linewidth]
{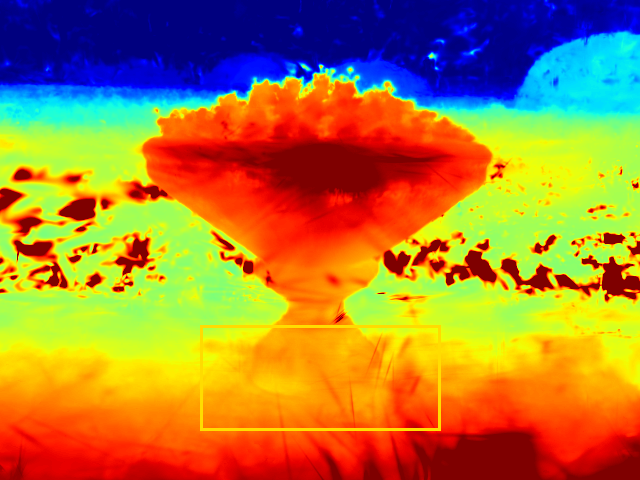}
&
\includegraphics[width=\linewidth]
{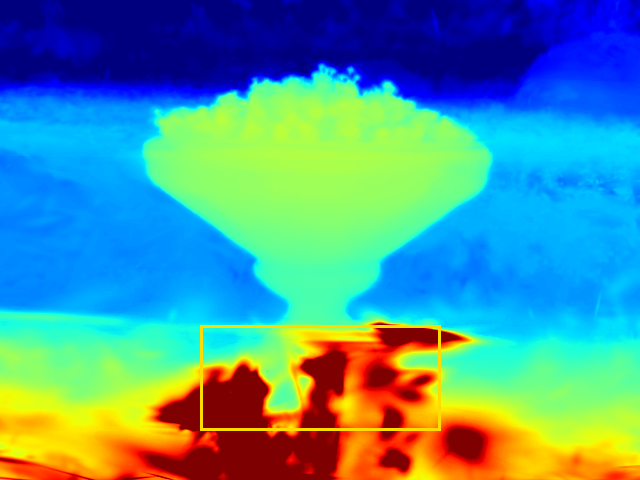}
&
\includegraphics[width=\linewidth]
{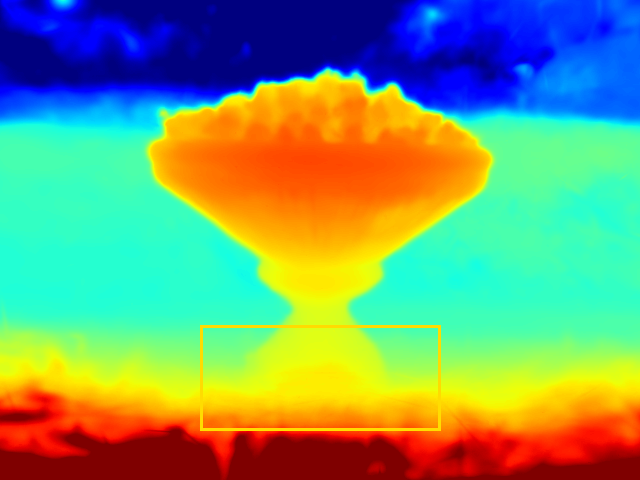}
&
\includegraphics[width=\linewidth]
{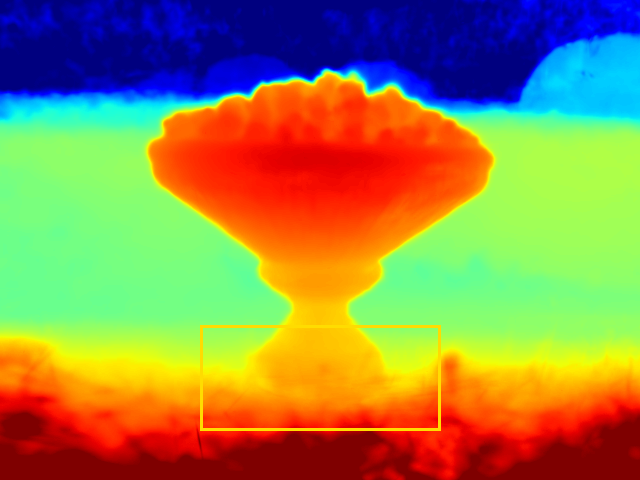}
&
\includegraphics[width=\linewidth]
{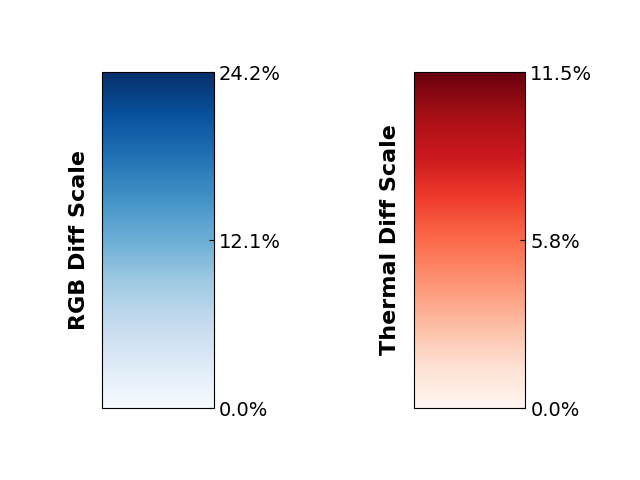}
\\[0.5mm]

\end{tabular}
\caption{
\textbf{Qualitative comparison on the Parterre scene of the ThermalGaussian dataset.}
Yellow boxes mark the regions discussed in the text. In the Diff rows, darker blue (RGB) or darker red (thermal) indicates larger error.
}
\label{fig:Qualitative_results_parterre}
\end{figure*}

\end{document}